# QuadML: A General-Purpose, Open-Source Executable Machine Learning Framework for Tabular Data

Hamed Mirzakhani[1,2], Giovanni Baj[1,2], Pooya Mohammadi Kazaj[1,2,3], Chaimae Bahou[4,5], Ali Hashemi Gheinani[2,4,5,6,7], Christoph Gräni[1,2], and Isaac Shiri[1,2*]

*1- Department of Cardiology, Inselspital, Bern University Hospital, University of Bern, Bern, Switzerland*
*2- Department of Digital Medicine, University of Bern, Bern, Switzerland*
*3- Graduate School for Cellular and Biomedical Sciences, University of Bern, Bern, Switzerland*
*4- Functional Urology Research Group, Department for Biomedical Research, University of Bern, Bern, Switzerland*
*5- Functional Urology, Department of Urology, Inselspital, Bern University Hospital, University of Bern, Bern, Switzerland*
*6- Urological Diseases Research Center, Boston Children’s Hospital, Boston, MA, USA*
*7- Department of Surgery, Harvard Medical School, Boston, MA, USA*

**** Corresponding Author:*** *Isaac Shiri (isaac.shirilord@insel.ch)*

**Applying machine learning (ML) correctly requires many interdependent decisions, and subtle errors such as data leakage can silently inflate reported performance, placing rigorous ML beyond many domain researchers and burdening experienced practitioners. Code-based resources require programming, most graphical tools support few tasks and algorithms, and commercial cloud platforms are costly, opaque, and often incompatible with data-privacy constraints. Here we present QuadML, an open-source, no-code desktop application for classification, regression, survival (time-to-event) analysis, and clustering of tabular data in one guided graphical workflow, from automated quality screening and cleaning through preprocessing, training, and tuning to evaluation, interpretation, and reporting. A task-aware combinatorial search covers up to 36,000 pipeline configurations per run for classification, 28,800 for regression, 10,080 for survival analysis, and 4,590 for clustering, each tuned over its own parameters and hyperparameter space. In supervised tasks, every in-pipeline preprocessing step is fitted within cross-validation, and each configuration's best candidate is refit on the training partition and evaluated, without refitting, on held-out test and, optionally, external data. QuadML reports task-appropriate metrics and publication-ready figures, exposes the full results table rather than a single winner, leaves model choice to the analyst, and explains supervised models with different interpretability methods designed for each task. Every configuration is saved with its settings, hyperparameters, metrics, plot data, and, for supervised tasks, fitted pipeline. Of the 28 comparable tools, only four support survival analysis, and none offer all four tasks in one no-code workflow. We illustrate QuadML performance with 25 case studies per task (100 different datasets from different data sources). Running locally on different desktop systems, it keeps sensitive data on-site and lets researchers focus on the scientific question rather than the mechanics of ML.**

# Introduction

Advances in data-generating technologies have produced data of unprecedented volume and complexity across nearly every domain of science and industry, including healthcare, biology, biomaterials, genomics, chemistry, engineering, ecology, finance, and the social sciences[1–4]. Extracting knowledge from such heterogeneous data increasingly exceeds the reach of traditional statistical approaches, and machine learning (ML) has become central to knowledge discovery, uncovering patterns, relationships, and predictive signals[5]. Different questions call for different learning tasks[6]: supervised learning, which trains models against known targets (e.g., classification, regression, and survival analysis of time-to-event data), and unsupervised learning, which finds structure without labeled outcomes (e.g., clustering)[7]. Selecting the appropriate task and algorithm, and applying them correctly, is therefore key to reliable insight[8].

Developing an ML model is typically a multidisciplinary effort with iterative feedback between domain experts and data scientists[1,2]. Its interdependent stages, from data preparation and cleaning through feature engineering and selection, training, parameter and hyperparameter tuning, evaluation, and visualization, must each be done correctly for the model to generalize rather than merely fit the data at hand[5], and the model and its outputs must be interpreted and translated into trustworthy conclusions[1,2]. This requires domain knowledge, programming skill, familiarity with many libraries, and a grasp of the ML principles that keep an analysis unbiased and transparent[1,2,6]. Even experienced practitioners can apply these steps incorrectly, for example by fitting imputation, scaling, or feature selection on the full dataset before splitting, so that information from the evaluation data leaks into training (data leakage), silently inflating apparent performance and yielding overoptimistic, irreproducible models[8,9]. Reporting guidelines and best-practice statements, particularly in healthcare, address such common pitfalls[8,10–13] but are hard to implement consistently for non-experts and specialists alike, motivating tools that embed sound methodology in the workflow[1,2].

Many open-source and commercial tools, mostly in R and Python, support these stages[14,15]. Code libraries such as scikit-learn[14] (Python) and caret[15] and mlr3[16] (R) are comprehensive and flexible but require the analyst to implement the full pipeline correctly in code, within each library's ecosystem and syntax[1,2,6], placing them beyond many domain researchers. Graphical no-code environments and automated pipelines lower this barrier, from general-purpose workbenches such as WEKA[17], Orange[18], and KNIME[19] to biomedical platforms such as SIMON[2], MLme[20], Helix[1], and STREAMLINE[6]. However, they typically support few tasks, cover only part of the pipeline, and often still require considerable training[1,2]: most offer classification and regression and some clustering; survival analysis is rarely a first-class no-code task, and preprocessing, evaluation, and interpretability are often basic. Thus, to our knowledge, none combines all four tasks in one guided workflow spanning preprocessing, tuning, evaluation, and modern interpretation, and the libraries with the broadest coverage presuppose programming skill.

These gaps call for a tool that makes ML accessible without compromising methodological soundness[1,2,6]: it should require no programming, cover the workflow from data handling to model construction, evaluation, and interpretation[1,2,9], support many tasks and algorithms, and build pipelines by best practice, automatically safeguarding against errors such as data leakage so that its defaults do not introduce them[9,21]. It should ingest and clean real-world data with missing values and other irregularities, support external validation, report a flexible set of metrics for each task and model, and provide post hoc interpretability and publication-ready figures[22,23]. For reproducibility, it should persist each run's complete specification, selected hyperparameters, and preprocessing and modeling steps so results can be reloaded, shared, audited, and reproduced[22,23]. Unlike fully automated ML (AutoML) systems, which typically return a single optimized model, it should remain transparent and under user control, constraining choices to prevent errors while permitting deliberate adjustment[22–24]. Finally, its source code should be openly available so the community can use and extend it, and it should run locally on standard desktop hardware across operating systems, since data-privacy and security constraints often preclude uploading sensitive data to cloud services[25–27].

Here we present QuadML, an open-source, no-code desktop application that integrates classification, regression, survival analysis, and clustering, the four principal task families in tabular data analysis, within a single workflow encompassing data screening and cleaning, model evaluation, interpretation, and reporting. Under user-defined data preparation settings, QuadML constructs candidate pipelines by combining outlier handling, imputation, scaling, feature selection, and dimensionality reduction with learning algorithms, and optimizes each pipeline over its own hyperparameter space. For supervised tasks, all preprocessing steps are fitted within cross-validation, configurations are evaluated on held-out and external data with frozen pipelines, and all configurations are retained and reported as complete ranked results rather than a single optimized model, leaving the final selection to the investigator as an explicit, documented decision. Post hoc explanation methods attribute supervised predictions to the contributing features, and customizable figures, each accompanied by an exportable plain-language interpretation, compare configurations across training, test, and external partitions. We evaluate QuadML on 100 datasets (25 per task) and report its predictive and computational performance.

## Results

**Supplementary Table S1** summarizes the task-dependent capabilities of QuadML's four modules; Sections 2.1–2.4 present case studies for each module (25 datasets per task; Supplementary Tables S2–S6), Section 2.5 presents computational performance, and Section 2.6 compares QuadML with existing tools.

### 2.1. Case study 1: Classification

The classification benchmark comprised 25 datasets, 21 biomedical and four from other domains (census income, credit scoring, bank marketing, and spam detection; **Supplementary Table S2**). They ranged from 155 to 99,343 samples (median 780) and from 6 to 239 features (median 20), and five were multiclass, with three to six classes. Eighteen datasets contained missing values, up to 30.0% of cells in Pediatric Appendicitis.

**Table 1** reports the area under the receiver operating characteristic curve (ROC-AUC) of 11 models on the test set of each dataset. The median ROC-AUC of the best model per dataset was 0.92 (range 0.64 to 1.00), and five datasets (Breast Cancer Wisconsin, Chronic Kidney Disease, Dermatology, Thyroid Sick and HCV) reached 0.995 or more (1.00 in **Table 1**) with at least one model. On four datasets, no model reached a ROC-AUC of 0.70: Thoracic Surgery (best 0.64), Diabetes 130 US Hospitals (0.65), Breast Cancer Ljubljana (0.69), and Cervical Cancer Risk Factors (0.69). The median ROC-AUC per model ranged from 0.85 (logistic regression, naive Bayes, and k-nearest neighbors) to 0.92 (XGBoost), which achieved the highest or tied highest value on 15 datasets. Simpler models remained competitive on some datasets, for example, logistic regression on Diabetic Retinopathy Debrecen (0.83).

**Figure 1** gives an overview of the classification outputs on the Glioma Grading dataset, which distinguishes lower-grade glioma from glioblastoma in 839 patients using three demographic variables (age at diagnosis, sex, race) and the mutation status of 20 genes from the TCGA-LGG and TCGA-GBM projects. For XGBoost, predicted probabilities separated the two classes with limited overlap (**Figure 1A**), and the calibration curve closely followed the diagonal (**Figure 1H**). On the test set, sensitivity was 94.3% and specificity 77.6% (**Figure 1B**), and the ROC-AUC of 0.936 was close to the 0.949 on the training set, indicating limited overfitting (**Figure 1C**). The five models with Boruta feature selection reached similar ROC-AUC values (0.918 to 0.936; **Figures 1D and 1E**). For the multilayer perceptron, Boruta outperformed the other feature selection methods and no selection (0.915 versus 0.880 to 0.897; **Figure 1F**). In decision curve analysis, logistic regression and XGBoost provided a higher net benefit than the treat-all and treat-none strategies over almost the whole range of threshold probabilities (**Figure 1G**). The SHapley Additive exPlanations (SHAP) summary plot showed that IDH1 mutation was the most influential feature and lowered the predicted probability of glioblastoma, while older age at diagnosis increased it, consistent with established glioma biology: IDH mutation characterizes lower-grade gliomas, and under the 2021 WHO classification of CNS tumors, glioblastoma is defined as IDH-wildtype, so this finding is expected rather than novel[28] (**Figure 1I**).

**Table 1 | ROC-AUC for classification datasets with Boruta feature selection.** ROC-AUC on the test set of each dataset, as the one-vs-rest macro average for the five multiclass datasets (Cardiotocography, Dermatology, Diabetes 130 US Hospitals, Vertebral Column, Maternal Health Risk). Breast Cancer Ljubljana, Cervical Cancer Risk Factors and Thoracic Surgery were run without feature selection, because Boruta confirmed no feature. Values are rounded to two decimals; 1.00 indicates at least 0.995. LR, logistic regression; NB, naive Bayes; KNN, k-nearest neighbors; SVC, support vector classifier; DT, decision tree; RF, random forest; ExTr, extra trees; AdaB, AdaBoost; GB, gradient boosting; XGB, XGBoost; MLP, multilayer perceptron.

| Dataset | LR | NB | KNN | SVC | DT | RF | ExTr | AdaB | GB | XGB | MLP |
|---|---|---|---|---|---|---|---|---|---|---|---|
| **Breast Cancer Wisconsin** | 1.00 | 0.99 | 1.00 | 0.99 | 0.95 | 1.00 | 1.00 | 1.00 | 1.00 | 0.99 | 0.99 |
| **Heart Disease Cleveland** | 0.94 | 0.94 | 0.90 | 0.94 | 0.88 | 0.93 | 0.92 | 0.95 | 0.94 | 0.94 | 0.94 |
| **Pima Indians Diabetes** | 0.79 | 0.76 | 0.84 | 0.82 | 0.80 | 0.82 | 0.81 | 0.83 | 0.82 | 0.82 | 0.81 |
| **Chronic Kidney Disease** | 1.00 | 1.00 | 1.00 | 1.00 | 1.00 | 1.00 | 1.00 | 1.00 | 1.00 | 1.00 | 1.00 |
| **Indian Liver Patient** | 0.83 | 0.80 | 0.82 | 0.77 | 0.70 | 0.79 | 0.83 | 0.80 | 0.80 | 0.77 | 0.83 |
| **Hepatitis** | 0.85 | 0.88 | 0.77 | 0.87 | 0.74 | 0.80 | 0.87 | 0.88 | 0.76 | 0.78 | 0.87 |
| **Cardiotocography** | 0.96 | 0.88 | 0.97 | 0.97 | 0.95 | 0.98 | 0.98 | 0.91 | 0.97 | 0.98 | 0.97 |
| **Dermatology** | 1.00 | 0.97 | 1.00 | 1.00 | 0.95 | 1.00 | 1.00 | 0.99 | 1.00 | 1.00 | 1.00 |
| **Diabetes 130 US Hospitals** | 0.64 | 0.62 | 0.62 | 0.65 | 0.64 | 0.65 | 0.65 | 0.64 | 0.65 | 0.65 | 0.64 |
| **Thyroid Sick** | 0.96 | 0.92 | 0.99 | 0.99 | 0.98 | 1.00 | 1.00 | 0.98 | 1.00 | 1.00 | 1.00 |
| **Diabetic Retinopathy Debrecen** | 0.83 | 0.70 | 0.72 | 0.81 | 0.67 | 0.75 | 0.79 | 0.72 | 0.76 | 0.77 | 0.82 |
| **Vertebral Column** | 0.95 | 0.94 | 0.92 | 0.93 | 0.92 | 0.95 | 0.94 | 0.96 | 0.94 | 0.93 | 0.95 |
| **Arrhythmia** | 0.80 | 0.84 | 0.85 | 0.84 | 0.81 | 0.90 | 0.88 | 0.89 | 0.90 | 0.90 | 0.79 |
| **Cervical Cancer Risk Factors** | 0.55 | 0.66 | 0.56 | 0.62 | 0.59 | 0.64 | 0.63 | 0.63 | 0.61 | 0.69 | 0.69 |
| **Maternal Health Risk** | 0.78 | 0.79 | 0.82 | 0.83 | 0.90 | 0.89 | 0.89 | 0.83 | 0.91 | 0.92 | 0.83 |
| **Breast Cancer Ljubljana** | 0.64 | 0.58 | 0.66 | 0.59 | 0.54 | 0.65 | 0.63 | 0.69 | 0.66 | 0.66 | 0.68 |
| **HCV** | 0.97 | 0.93 | 0.96 | 0.98 | 0.96 | 1.00 | 0.99 | 0.95 | 1.00 | 1.00 | 0.97 |
| **Thoracic Surgery** | 0.64 | 0.63 | 0.47 | 0.51 | 0.55 | 0.60 | 0.57 | 0.60 | 0.62 | 0.60 | 0.50 |
| **Adult Income** | 0.90 | 0.88 | 0.89 | 0.91 | 0.91 | 0.92 | 0.91 | 0.93 | 0.93 | 0.93 | 0.91 |
| **German Credit** | 0.75 | 0.76 | 0.76 | 0.75 | 0.71 | 0.78 | 0.78 | 0.76 | 0.78 | 0.76 | 0.75 |
| **Bank Marketing** | 0.71 | 0.70 | 0.74 | 0.75 | 0.73 | 0.77 | 0.76 | 0.76 | 0.76 | 0.77 | 0.76 |
| **Spambase** | 0.97 | 0.95 | 0.97 | 0.97 | 0.96 | 0.98 | 0.98 | 0.98 | 0.98 | 0.99 | 0.98 |
| **Myocardial Infarction Complications** | 0.72 | 0.76 | 0.76 | 0.67 | 0.74 | 0.79 | 0.78 | 0.80 | 0.80 | 0.81 | 0.77 |
| **Glioma Grading** | 0.92 | 0.90 | 0.92 | 0.92 | 0.92 | 0.92 | 0.92 | 0.92 | 0.93 | 0.94 | 0.91 |
| **Pediatric Appendicitis** | 0.96 | 0.85 | 0.94 | 0.96 | 0.94 | 0.97 | 0.96 | 0.96 | 0.97 | 0.97 | 0.96 |

**Figure 1 | Classification outputs of QuadML on the Glioma Grading dataset.** Panels show XGBoost unless other models are named and refer to the test set except panel C. Threshold-dependent metrics use the threshold maximizing Youden's J on out-of-fold training predictions. (A) Distribution of the predicted probability of glioblastoma by true class, with its quartiles. (B) Confusion matrix. (C) ROC curves on the training and test sets. (D) Performance metrics of three models. (E) Performance metrics of five models with Boruta feature selection. (F) Performance metrics of the multilayer perceptron with different feature selection methods. (G) Decision curve analysis of two models. (H) Calibration of the predicted probability against the observed frequency. (I) SHAP summary plot of each feature's contribution to the model output.

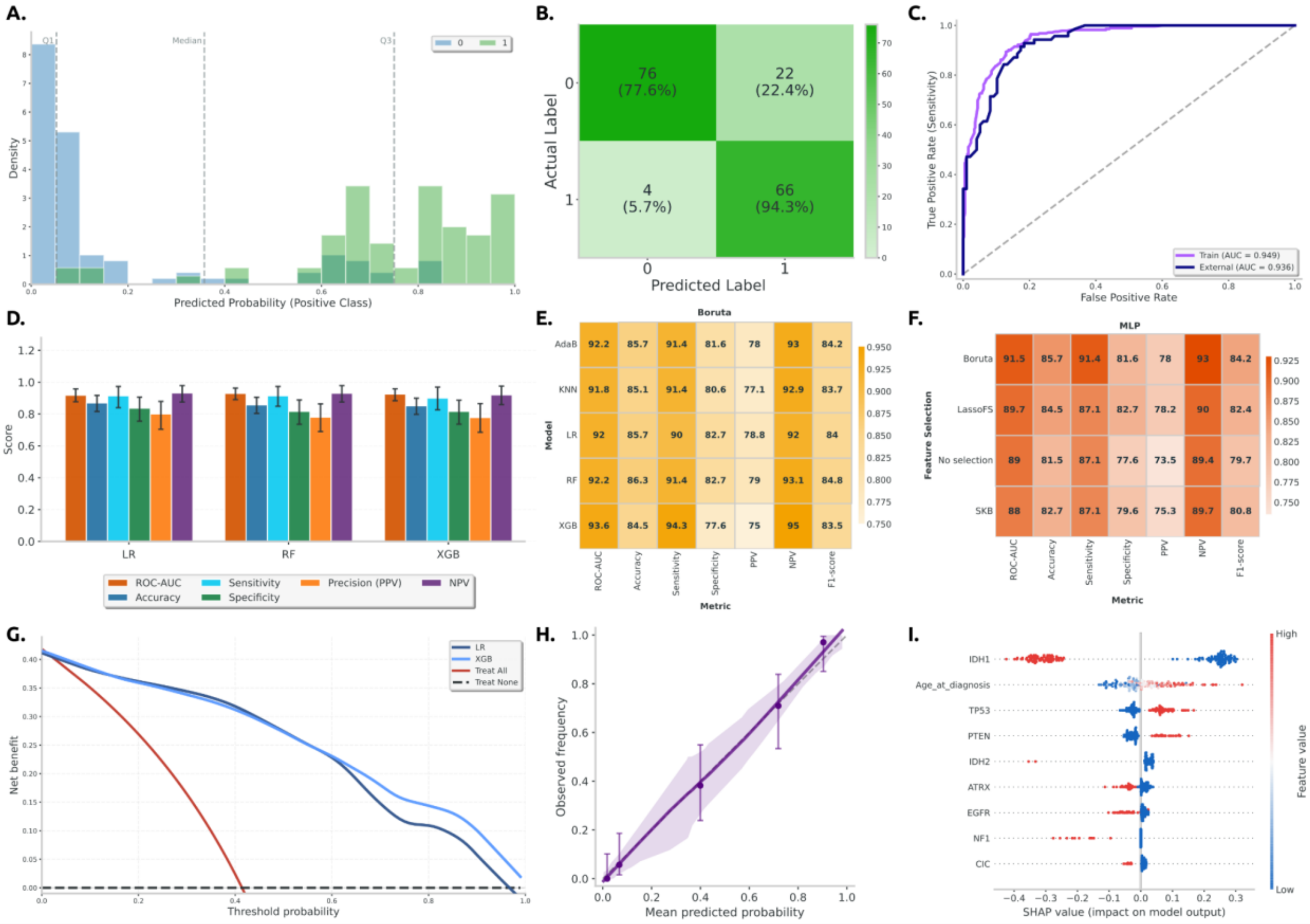

## 2.2. Case study 2: Regression

The regression benchmark comprised 25 datasets from health and life sciences, engineering and physical sciences, and economics and social sciences (**Supplementary Table S3**). They ranged from 251 to 72,000 samples (median 5,875) and from 5 to 116 features (median 12). Two datasets contained missing values, King County House Sales (4.6% of cells) and FPS Benchmark (2.6%).

**Table 2** reports the root mean square error (RMSE) of 10 models on the test set of each dataset. Because RMSE depends on the scale of each target, models were compared across datasets by their rank and by their RMSE relative to the best model on each dataset. Tree ensembles ranked best overall, with mean ranks of 3.3 (extra trees), 3.7 (gradient boosting), 4.0 (XGBoost), and 4.2 (random forest), and their median RMSE was within 5% of the best model. Linear regression, decision trees, and AdaBoost ranked last (mean ranks 8.1 to 8.3), and the best model reduced the RMSE of linear regression by a median of 29% (range 0% to 91%). The best model varied more than in classification: XGBoost had the lowest or tied lowest RMSE on seven datasets, extra trees on six, gradient boosting and the multilayer perceptron on five each, and support vector regression and k-nearest neighbors on three each.

**Figure 2** gives an overview of the regression outputs on the Physicochemical Properties of Protein Tertiary Structure dataset, in which the root mean square deviation (RMSD) of predicted protein structures is predicted from nine physicochemical features. For Extra Trees with Boruta feature selection, predicted and true values agreed with an $R^2$ of 0.68 on the test set (**Figure 2A**). The residuals had a mean close to zero (0.14 Å; ångström, $10^{-10}$ m) but were not normally distributed (D'Agostino-Pearson $p < 0.001$), with a sharp peak near zero and both tails departing from the normal reference line (**Figures 2B and 2H**). The scale-location plot showed that the residual spread increased with the predicted value up to about 10 Å and decreased for higher values (**Figures 2D and 2G**). The absolute errors had a median of 1.54 Å and a mean of 2.40 Å (**Figure 2E**). Comparing seven models with four feature selection methods showed that k-nearest neighbors with Boruta reached the lowest mean absolute error (2.27 Å), whereas AdaBoost and ridge regression performed worst with every method (**Figure 2C**). The SHAP dependence and partial dependence plots showed that the predicted RMSD decreased as F4 increased, with little interaction with F1 and F6 (**Figures 2F and 2I**).

**Table 2 | Root mean square error of 10 regression models on 25 benchmark datasets**. RMSE was computed on each dataset's test set. Lower values indicate better performance. To obtain the RMSE, multiply each value by the factor in the Scale column. All pipelines used median imputation, standard scaling, and Boruta feature selection, with hyperparameters tuned by random search (100 iterations, 5-fold cross-validation). Forest Fires was run without feature selection, because Boruta confirmed no features. LinReg, Linear Regression; KNN, K-Nearest Neighbors; RMSE, Root mean square error; SVR, Support Vector Regressor; DT, Decision Tree; RF, Random Forest; ExTr, Extra Trees; AdaB, AdaBoost; GB, Gradient Boosting; XGB, XGBoost; MLP, Multi-Layer Perceptron.

| Dataset | LinReg | KNN | SVR | DT | RF | ExTr | AdaB | GB | XGB | MLP | Scale |
|---|---|---|---|---|---|---|---|---|---|---|---|
| **Diabetes Progression** | 5.38 | 5.15 | 5.27 | 5.97 | 5.21 | 5.30 | 5.36 | 5.33 | 5.43 | 5.27 | $\times 10^{1}$ |
| **Parkinsons Telemonitoring** | 1.13 | 1.16 | 1.34 | 1.35 | 1.35 | 1.02 | 1.15 | 1.22 | 1.41 | 1.47 | $\times 10^{1}$ |
| **Body Fat** | 4.92 | 4.32 | 4.56 | 5.20 | 4.41 | 4.18 | 4.34 | 4.54 | 4.49 | 5.11 | $\times 10^{0}$ |
| **California Housing** | 7.01 | 5.93 | 5.55 | 6.05 | 4.97 | 5.21 | 8.08 | 4.82 | 4.65 | 6.49 | $\times 10^{4}$ |
| **Superconductivity** | 1.75 | 0.98 | 1.06 | 1.11 | 0.90 | 0.88 | 1.75 | 0.97 | 0.91 | 1.02 | $\times 10^{1}$ |
| **Physicochemical Protein** | 5.25 | 3.69 | 4.58 | 4.45 | 3.54 | 3.48 | 5.49 | 4.00 | 3.79 | 3.87 | $\times 10^{0}$ |
| **Concrete Compressive Strength** | 9.73 | 7.77 | 5.66 | 7.05 | 5.63 | 5.14 | 7.58 | 4.23 | 4.31 | 6.08 | $\times 10^{0}$ |
| **Red Wine Quality** | 6.28 | 5.54 | 6.21 | 6.69 | 5.90 | 5.87 | 6.46 | 6.15 | 6.16 | 5.94 | $\times 10^{-1}$ |
| **Moneyball** | 2.58 | 2.72 | 2.60 | 2.99 | 2.69 | 2.59 | 2.76 | 2.65 | 2.63 | 2.64 | $\times 10^{1}$ |
| **Auction Verification** | 8.15 | 0.98 | 4.41 | 0.78 | 0.79 | 1.04 | 2.77 | 0.73 | 0.72 | 7.45 | $\times 10^{3}$ |
| **Forest Fires** | 1.09 | 1.08 | 1.10 | 1.11 | 1.08 | 1.09 | 1.08 | 1.06 | 1.08 | 1.08 | $\times 10^{2}$ |
| **Geographical Origin of Music** | 1.55 | 1.48 | 1.50 | 1.81 | 1.52 | 1.50 | 1.70 | 1.56 | 1.59 | 1.51 | $\times 10^{1}$ |
| **Abalone** | 2.24 | 2.23 | 2.18 | 2.30 | 2.22 | 2.23 | 2.50 | 2.24 | 2.25 | 2.16 | $\times 10^{0}$ |
| **Grid Stability** | 2.19 | 1.21 | 0.64 | 1.76 | 1.15 | 1.04 | 1.57 | 0.86 | 0.82 | 1.50 | $\times 10^{-2}$ |
| **Video Transcoding** | 1.10 | 0.31 | 0.42 | 0.23 | 0.16 | 0.15 | 0.75 | 0.18 | 0.13 | 0.20 | $\times 10^{1}$ |
| **Wave Energy** | 1.03 | 0.63 | 0.54 | 0.77 | 0.60 | 0.60 | 0.91 | 0.52 | 0.50 | 0.58 | $\times 10^{5}$ |
| **SARCOS** | 5.59 | 3.12 | 3.14 | 5.01 | 3.32 | 2.88 | 7.60 | 3.24 | 2.94 | 2.25 | $\times 10^{0}$ |
| **Pumadyn32nh** | 3.30 | 2.16 | 2.12 | 2.23 | 2.14 | 2.12 | 2.39 | 2.13 | 2.17 | 2.23 | $\times 10^{-2}$ |
| **Socmob** | 1.91 | 2.00 | 1.60 | 2.18 | 1.84 | 1.64 | 2.14 | 1.72 | 2.10 | 2.39 | $\times 10^{1}$ |
| **King County House Sales** | 2.15 | 1.63 | 1.56 | 1.85 | 1.48 | 1.52 | 2.30 | 1.44 | 1.42 | 1.82 | $\times 10^{5}$ |
| **FPS Benchmark** | 2.05 | 2.01 | 1.79 | 1.81 | 1.77 | 1.76 | 3.20 | 1.73 | 1.73 | 1.76 | $\times 10^{1}$ |
| **Health Insurance** | 1.52 | 1.47 | 1.49 | 1.50 | 1.47 | 1.48 | 1.55 | 1.46 | 1.46 | 1.46 | $\times 10^{1}$ |
| **Cars** | 3.26 | 2.51 | 2.37 | 2.50 | 2.42 | 2.38 | 2.96 | 2.32 | 2.35 | 2.52 | $\times 10^{3}$ |
| **FIFA** | 1.53 | 0.99 | 0.98 | 1.00 | 0.93 | 0.93 | 1.00 | 0.94 | 0.94 | 0.93 | $\times 10^{4}$ |
| **Space GA** | 1.38 | 1.24 | 1.11 | 1.33 | 1.21 | 1.17 | 1.44 | 1.11 | 1.14 | 1.05 | $\times 10^{-1}$ |

**Figure 2 | Example of QuadML regression output on the Physicochemical Properties of Protein Tertiary Structure dataset.** The target is the root mean square deviation (RMSD, Å) of predicted protein structures from CASP5–9, and it is predicted from nine physicochemical features (F1–F9). All panels except C show the best pipeline (Boruta feature selection, Extra Trees), evaluated on the test set (n = 9,146). (A) True versus predicted values. (B) Normal Q-Q plot of the residuals. (C) Test set mean absolute error (MAE) for seven models combined with four feature selection methods. (D) Residuals versus predicted values. (E) Distribution of absolute errors. (F) SHAP dependence plot for F4, colored by F1. (G) Scale-location plot (square root of the absolute standardized residuals versus predicted values) with a LOWESS trend line. (H) Distribution of residuals with a fitted normal curve and the D'Agostino-Pearson normality test p-value. (I) Two-feature partial dependence of the predicted RMSD on F4 and F6, computed on a random subset of 1,000 test samples. AdaB, AdaBoost; DT, Decision Tree; KNN, K-Nearest Neighbors; LassoFS, LASSO feature selection; MI, Mutual Information; MLP, Multi-Layer Perceptron; RF, Random Forest; Ridge, Ridge Regression; SKB, Select K Best; XGB, XGBoost.

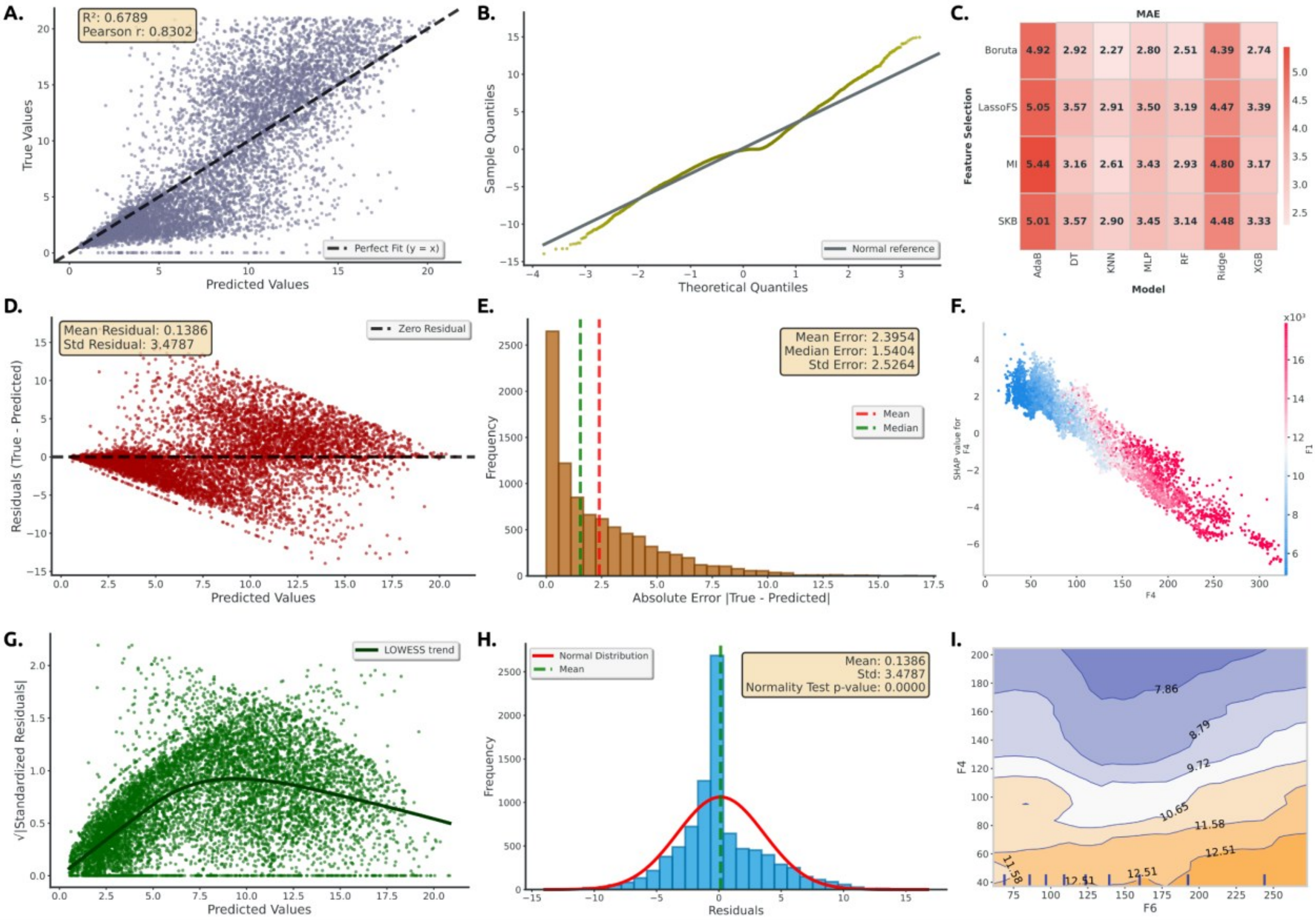

## 2.3. Case study 3: Survival analysis

The survival benchmark comprised 25 datasets (**Supplementary Table S4**), 23 clinical and two transcriptomic (DLBCL and CHOP/R-CHOP), with 137 to 8,873 samples (median 1,000) and 4 to 7,400 features (median 9). The proportion of samples with an observed event ranged from 8.3% to 93.4% (median 51.7%), and the median follow-up ranged from 44 days in VLBW to 12,349 days in MGUS (median 2,162 days across the 24 datasets where it could be estimated). Nine datasets contained missing values, up to 6.2% of cells in VLBW.

**Table 3** reports Harrell's C-index of seven models on the test set of each dataset. Across the 25 datasets, the best-performing model reached a median C-index of 0.71 (range 0.57 to 0.90). Model choice mattered less than in classification and regression: the median C-index per model ranged only from 0.69 to 0.70, and the difference between the best and worst model on each dataset had a median of 0.03. The largest difference occurred on DLBCL (0.12), where DeepSurv reached 0.51, consistent with overfitting of the neural model with about 190 training patients. Survival gradient boosting achieved the highest or tied highest C-index on 17 datasets, but the Cox proportional hazards (CoxPH) model remained competitive and was best or tied best on nine, including ACTG 320 (0.81) and MGUS (0.72).

**Figure 3** gives an overview of the survival analysis outputs on the FLCHAIN dataset, which relates serum free light chain levels to all-cause mortality in 6,524 participants. CoxPH, DeepSurv, and the random survival forest achieved similar C-index values on the test set (0.788 to 0.792; Figure 3A), and the time-dependent AUC ranged from about 0.80 to 0.84 across all five evaluation horizons (**Figure 3B**). At 4,029 days, most predicted event risks were below 0.3 (**Figure 3C**), the predictions agreed closely with the observed Kaplan-Meier incidence (**Figure 3E**), and decision curve analysis showed a higher net benefit than the treat-all and treat-none strategies over almost the whole range of threshold probabilities (**Figure 3D**). Splitting patients at the median predicted risk of the training set separated two groups with clearly different survival (**Figure 3F**). The SurvSHAP(t) analyses identified age as the most influential feature, followed by the kappa and lambda free light chains and creatinine, with higher values increasing the predicted risk (**Figures 3G, 3H and 3I)**.

**Table 3 | Harrell's C-index for survival datasets.** C-index on the test set of each dataset. For DLBCL and CHOP/R-CHOP, where features outnumber patients, features were reduced with principal component analysis. CoxPH, Cox proportional hazards; WbAFT, Weibull accelerated failure time; SSVM, survival support vector machine; RSF, random survival forest; EST, extra survival trees; SGBM, survival gradient boosting machine.

| Dataset | CoxPH | WbAFT | SSVM | RSF | EST | SGBM | DeepSurv |
|---|---|---|---|---|---|---|---|
| **SUPPORT** | 0.60 | 0.60 | 0.61 | 0.62 | 0.61 | 0.62 | 0.61 |
| **METABRIC** | 0.63 | 0.63 | 0.64 | 0.64 | 0.64 | 0.65 | 0.64 |
| **GBSG** | 0.66 | 0.66 | 0.66 | 0.69 | 0.67 | 0.68 | 0.68 |
| **WHAS500** | 0.83 | 0.83 | 0.84 | 0.79 | 0.78 | 0.81 | 0.80 |
| **FLCHAIN** | 0.79 | 0.79 | 0.79 | 0.79 | 0.79 | 0.79 | 0.79 |
| **NWTCO** | 0.72 | 0.72 | 0.72 | 0.71 | 0.72 | 0.72 | 0.71 |
| **Veterans Lung Cancer** | 0.74 | 0.75 | 0.76 | 0.78 | 0.76 | 0.78 | 0.77 |
| **PBC** | 0.87 | 0.87 | 0.88 | 0.88 | 0.88 | 0.90 | 0.88 |
| **COST** | 0.68 | 0.68 | 0.71 | 0.68 | 0.71 | 0.67 | 0.70 |
| **NCCTG Lung Cancer** | 0.58 | 0.57 | 0.60 | 0.58 | 0.61 | 0.56 | 0.60 |
| **Colon Cancer** | 0.63 | 0.63 | 0.63 | 0.63 | 0.62 | 0.64 | 0.63 |
| **MGUS** | 0.72 | 0.71 | 0.71 | 0.71 | 0.71 | 0.69 | 0.71 |
| **Prostate Cancer** | 0.61 | 0.60 | 0.60 | 0.62 | 0.58 | 0.62 | 0.59 |
| **Framingham** | 0.73 | 0.73 | 0.73 | 0.72 | 0.72 | 0.73 | 0.73 |
| **RHC** | 0.70 | 0.70 | 0.70 | 0.70 | 0.69 | 0.71 | 0.71 |
| **AIDS2** | 0.57 | 0.57 | 0.57 | 0.57 | 0.56 | 0.57 | 0.57 |
| **VLBW** | 0.86 | 0.86 | 0.84 | 0.88 | 0.86 | 0.86 | 0.86 |
| **ACTG 320** | 0.81 | 0.79 | 0.78 | 0.80 | 0.77 | 0.75 | 0.74 |
| **Dialysis** | 0.66 | 0.65 | 0.66 | 0.66 | 0.66 | 0.66 | 0.66 |
| **TRACE** | 0.74 | 0.74 | 0.74 | 0.74 | 0.74 | 0.74 | 0.74 |
| **GRACE** | 0.69 | 0.69 | 0.70 | 0.69 | 0.68 | 0.70 | 0.69 |
| **Leukemia Survival** | 0.68 | 0.67 | 0.68 | 0.68 | 0.68 | 0.68 | 0.66 |
| **Heart Failure** | 0.73 | 0.74 | 0.71 | 0.75 | 0.69 | 0.75 | 0.68 |
| **DLBCL** | 0.62 | 0.62 | 0.63 | 0.57 | 0.60 | 0.56 | 0.51 |
| **CHOP/R-CHOP** | 0.61 | 0.60 | 0.60 | 0.60 | 0.60 | 0.62 | 0.57 |

**Figure 3 | Survival analysis outputs of QuadML on the FLCHAIN dataset.** Panels show the Random Survival Forest unless other models are named, and refer to the test set except panel A. (A) Harrell's C-index on the training and test sets. (B) Time-dependent AUC at five evaluation horizons. (C to E) Predicted event risk at 4,029 days: (C) distribution, (D) decision curve analysis, (E) calibration against the Kaplan-Meier observed incidence. (F) Kaplan-Meier curves of low- and high-risk patients, split at the median predicted risk of the training set. (G) SurvSHAP(t) summary of each feature's time-weighted contribution to the predicted event probability. (H) SurvSHAP(t) waterfall plot of a single patient's predicted event probability at 2,146 days. (I) SurvSHAP(t) of a single patient: each feature's contribution to the predicted event probability over time.

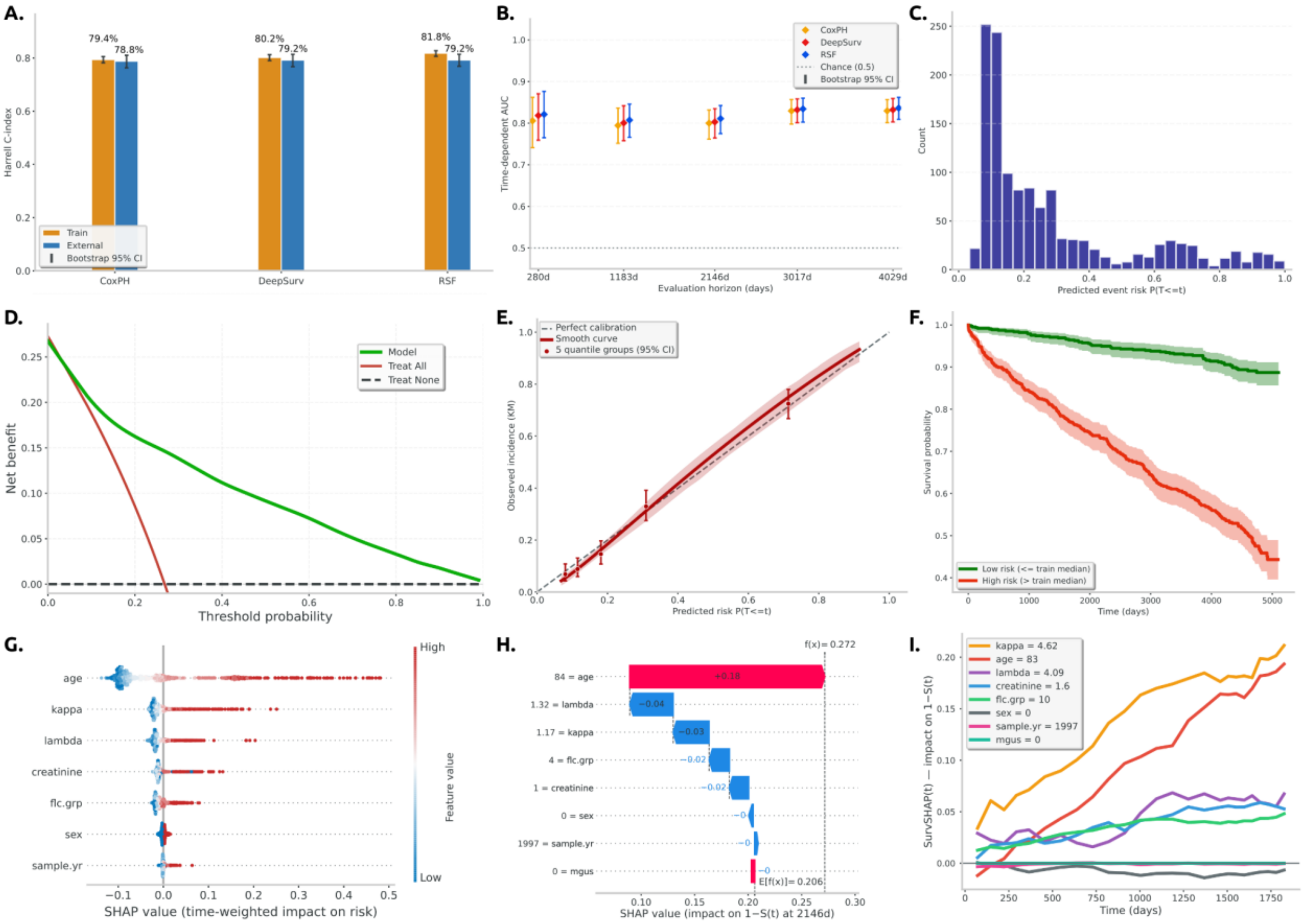

## 2.4. Case study 4: Clustering

The clustering benchmark comprised 25 datasets with known ground-truth labels (**Supplementary Table S5**). Twenty are synthetic, including 16 two-dimensional shape datasets from the clustering benchmark suite, and five are real (Iris, Iris5, Wine, Statlog Image Segmentation and Digits). They ranged from 105 to 7,500 samples (median 2,048), from 2 to 784 features (18 datasets with two features), and from 2 to 50 clusters (median 7).

**Table 4** compares the partitions found by nine clustering models with the ground-truth labels, using the adjusted Rand index (ARI). On 16 of the 25 datasets, at least one model reached an ARI of 0.90 or higher, and the highest ARI per dataset had a median of 0.95 (range 0.25 to 1.00). The lowest values were on G2-2-100 (0.25), whose two Gaussian clusters strongly overlap, and Digits 2k Pixels (0.44). The best model depended largely on the shape of the clusters. On compact, well-separated clusters (A1 to A3, D31, R15, S1 and S2), K-Means, Gaussian Mixture Model (GMM), spectral clustering and the hierarchical methods (agglomerative clustering, Genie and BIRCH) all reached ARI values of 0.89 to 0.99. On the non-convex shapes of Flame, Jain and Spiral, K-Means, GMM and spectral clustering performed poorly, while Genie and, in most cases, the density-based models performed well. Genie had the highest median ARI across datasets (0.92). The density-based models, which selected their own hyperparameters with the DISCO index, were less reliable overall (median ARI 0.55 to 0.64).

**Figure 4** gives an overview of the clustering visualizations on three benchmark datasets. On R15, K-Means recovered the 15 clusters (ARI 0.99; **Figure 4A**), the elbow plot flattened at the chosen $k = 15$ (**Figure 4B**), and the silhouette plot showed higher coefficients for the outer, well-separated clusters than for the inner ones (**Figure 4C**). On the HDBSCAN demonstration dataset, HDBSCAN separated six clusters of different shapes and densities from background noise (ARI 0.82; **Figure 4D**), and the condensed tree showed how these clusters emerge as density increases (**Figure 4E**). The OPTICS reachability plot showed six density valleys, but its cluster extraction merged the two smallest clusters (ARI 0.74; **Figure 4F**). On Wine, spectral clustering after kernel PCA recovered the three cultivars (ARI 0.95; **Figure 4G**), and the per-cluster distributions and the clustered heatmap showed which features characterize each cluster, such as the high flavanoid and proline levels of cluster C2 (**Figures 4H and 4I**).

**Table 4 | Adjusted Rand index of the nine clustering models on the 25 benchmark datasets.** ARI was computed against the ground-truth labels. Models that require the number of clusters were given the true number. Density-based models (DBSCAN, OPTICS, HDBSCAN) selected their own hyperparameters with the DISCO index. Features were used as provided, except for Wine and Statlog, which were standardized because their features are measured in different units. Datasets with more than two features were reduced with RBF kernel PCA. - indicates that no valid partition was found (fewer than two clusters, a cluster of fewer than three points, or more than 50% of points labeled as noise). AggClust, agglomerative clustering; ARI, adjusted Rand index; DBSCAN, density-based spatial clustering of applications with noise; GMM, Gaussian mixture model; HDBSCAN, hierarchical DBSCAN; OPTICS, ordering points to identify the clustering structure; PCA, principal component analysis; RBF, radial basis function; SpClust, spectral clustering.

| Dataset | K-Means | GMM | AggClust | Genie | BIRCH | SpClust | DBSCAN | OPTICS | HDBSCAN |
|---|---|---|---|---|---|---|---|---|---|
| **A1** | 0.97 | 0.97 | 0.93 | 0.94 | 0.93 | 0.97 | 0.59 | 0.82 | 0.71 |
| **A2** | 0.97 | 0.97 | 0.93 | 0.95 | 0.94 | 0.96 | 0.58 | 0.49 | 0.58 |
| **A3** | 0.95 | 0.94 | 0.94 | 0.96 | 0.95 | 0.97 | 0.60 | 0.70 | 0.61 |
| **Aggregation** | 0.76 | 0.93 | 1.00 | 0.82 | 0.79 | 0.99 | 0.80 | 0.82 | 0.81 |
| **Compound** | 0.54 | 0.68 | 0.80 | 0.54 | 0.82 | 0.52 | 0.87 | 0.85 | 0.76 |
| **D31** | 0.95 | 0.95 | 0.92 | 0.94 | 0.93 | 0.95 | 0.35 | 0.14 | 0.30 |
| **Flame** | 0.45 | 0.43 | 0.44 | 1.00 | 0.79 | 0.64 | 0.90 | 0.28 | 0.60 |
| **Jain** | 0.32 | 0.00 | 0.51 | 1.00 | 0.51 | 0.29 | 0.92 | 0.30 | 0.92 |
| **Pathbased** | 0.46 | 0.44 | 0.44 | 0.61 | 0.45 | 0.46 | 0.64 | 0.50 | 0.60 |
| **R15** | 0.99 | 0.99 | 0.99 | 0.99 | 0.98 | 0.99 | 0.89 | 0.97 | 0.26 |
| **S1** | 0.99 | 0.99 | 0.98 | 0.99 | 0.98 | 0.99 | 0.89 | 0.53 | 0.93 |
| **S2** | 0.94 | 0.94 | 0.91 | 0.92 | 0.89 | 0.94 | 0.64 | 0.53 | 0.66 |
| **S3** | 0.73 | 0.73 | 0.68 | 0.69 | 0.61 | 0.73 | 0.28 | 0.12 | 0.13 |
| **S4** | 0.63 | 0.64 | 0.55 | 0.62 | 0.54 | 0.61 | 0.02 | 0.16 | 0.17 |
| **Spiral** | -0.01 | -0.01 | 0.00 | 1.00 | 0.02 | 0.00 | 0.99 | 0.94 | 0.96 |
| **Unbalance** | 1.00 | 1.00 | 1.00 | 1.00 | 1.00 | 1.00 | 0.96 | 1.00 | 1.00 |
| **Digits 2k Pixels** | 0.38 | 0.43 | 0.40 | 0.44 | 0.34 | 0.34 | 0.07 | - | 0.07 |
| **Iris** | 0.74 | 0.76 | 0.76 | 0.92 | 0.76 | 0.76 | 0.56 | 0.57 | 0.57 |
| **HDBSCAN demo** | 0.42 | 0.68 | 0.56 | 0.59 | 0.40 | 0.54 | 0.82 | 0.74 | 0.82 |
| **G2-2-100** | 0.25 | 0.25 | 0.21 | 0.17 | 0.23 | 0.00 | 0.00 | - | 0.00 |
| **G2-16-100** | 0.91 | 0.90 | 0.85 | 0.77 | 0.84 | 0.91 | - | - | - |
| **G2-64-100** | 1.00 | 1.00 | 1.00 | 1.00 | 1.00 | 1.00 | 0.95 | 1.00 | 0.94 |
| **Iris5** | 0.50 | 0.50 | 0.55 | 0.17 | 0.55 | 0.55 | 0.13 | 0.16 | 0.15 |
| **Wine** | 0.95 | 0.95 | 0.92 | 0.67 | 0.92 | 0.95 | 0.80 | 0.81 | 0.74 |
| **Statlog Image Segmentation** | 0.46 | 0.45 | 0.45 | 0.41 | 0.46 | 0.51 | 0.22 | 0.22 | 0.42 |

**Figure 4 | Examples of the QuadML clustering visualizations on 3 benchmark datasets. (A–C)** K-Means on R15 (ARI 0.99). (A) Clusters in the original feature space. (B) Elbow plot of within-cluster inertia against the number of clusters k, on a logarithmic scale. The marked point is $k = 15$, the number of clusters set for the analysis. (C) Silhouette knife plot with the coefficients of each cluster sorted, and the mean silhouette shown as a dashed line. **(D–F)** Density-based clustering of the HDBSCAN demonstration dataset. (D) HDBSCAN result (ARI 0.82), with noise points in gray. (E) HDBSCAN condensed tree. Clusters split as density increases ($\lambda = 1/\text{distance}$), bar width shows the number of points, and circled branches are the selected clusters. (F) OPTICS reachability plot, colored by the OPTICS clusters. Six density valleys are visible, but the xi extraction merges the two smallest clusters into one (ARI 0.74). **(G–I)** Spectral Clustering on the Wine dataset after standardization and RBF kernel PCA (ARI 0.95). (G) Clusters in the space of the first two kernel principal components. (H) Distribution of flavanoids and proline in each cluster. (I) Sample clustered heatmap of the standardized features, with wines grouped by cluster. Features are ordered by average-linkage hierarchical clustering (Euclidean distance on z-scores). ARI: Adjusted Rand Index against the ground-truth labels.

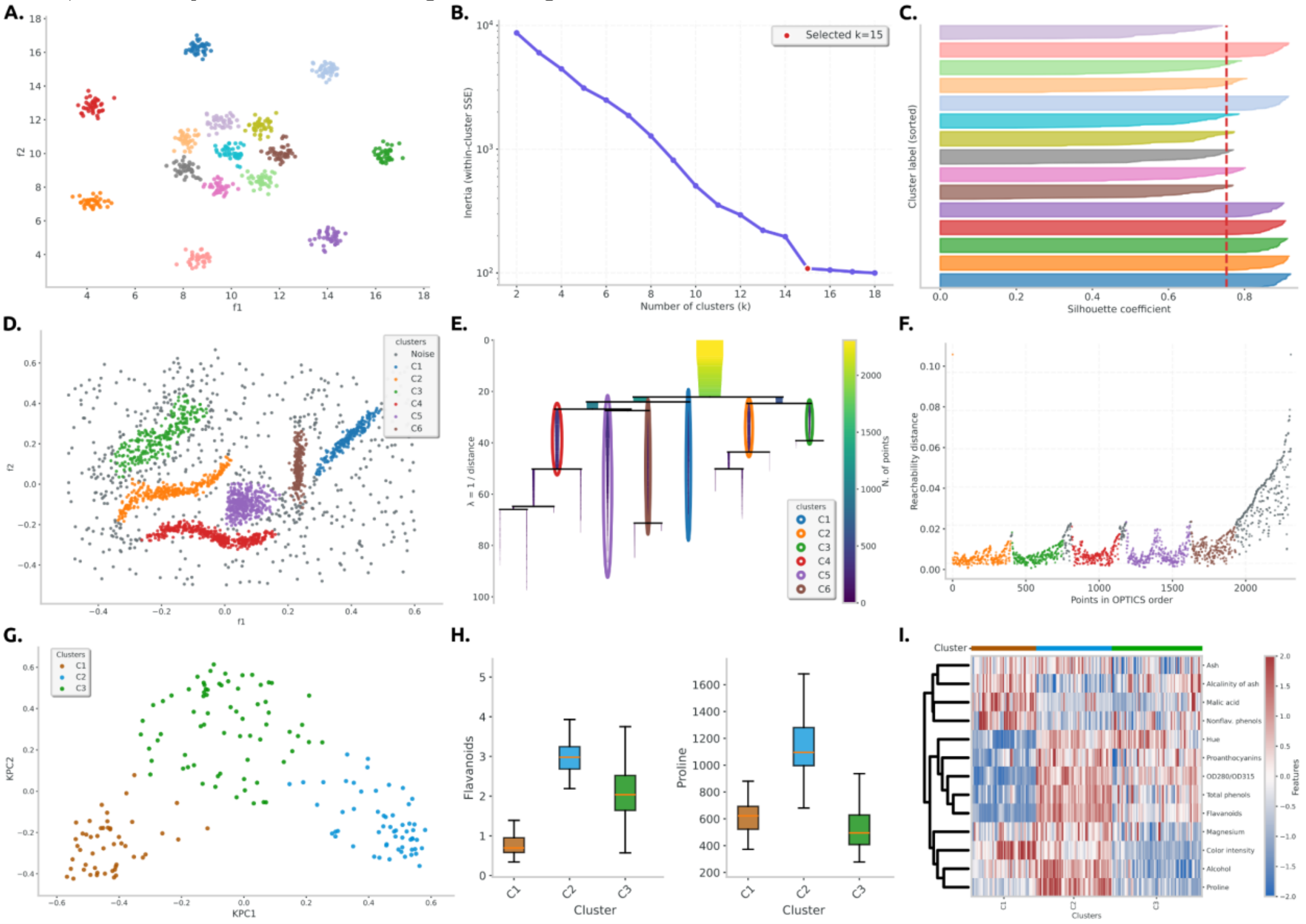

## 2.5. Computational performance

Run times of each model on each dataset are reported in **Supplementary Tables S7 to S10** and **Supplementary Figures S1 and S2**. The median run time of a model, including hyperparameter search, refit, and evaluation, was 16 s in classification, 22 s in regression, 51 s in survival analysis, and 2 s in clustering, and 93% of supervised runs took less than 10 min. Run time grew mainly with the number of samples and varied widely between models. In classification and regression, linear models, naive Bayes, decision trees, and XGBoost remained fast even on the largest datasets, whereas the multilayer perceptron, support vector machines, and gradient boosting were the slowest, taking up to 5.6 h on the largest datasets. In survival analysis, the survival support vector machine was the fastest model (median 15 s) and survival gradient boosting the slowest, taking up to 1.4 h on SUPPORT, while all other survival runs finished within 14 min. Clustering runs finished within 11 s, except for spectral clustering, which builds a full affinity matrix between all samples and took up to 13 min (Unbalance, 6,500 samples). These times exclude Boruta feature selection, which took a median of 10 s per dataset in classification and 85 s in regression, and up to about 3 h on Superconductivity.

## 2.6. Comparison with existing tools

Of the 28 graphical and code-based ML tools compared on interface, supported tasks, interpretability, and execution model (**Supplementary Table S11**), 27 natively supported classification, 21 regression, and 10 clustering (3 more through add-ons or separate components). Survival analysis was the least supported, native in only 4 tools with very limited algorithms and pipeline: the radiomics-oriented graphical tools QuantImage v2 (few models, which lack regression and clustering), Simplatab (modeling only, without preprocessing or feature selection, and no regression), and the code libraries scikit-survival and AutoPrognosis 2.0. Eight more (FAE, Orange, KNIME, JASP, H2O, mlr3, ML-MEDIC, and Profiler) offered it only partially, through add-ons, separate modules, or classical statistical models; in the graphical tools, this support was largely limited to Kaplan-Meier and Cox methods. General-purpose suites such as Orange, KNIME, and JASP, and the omics platform Profiler, thus cover all four tasks only through such limited survival support. Integrated interpretability ranged from basic feature-importance summaries in most tools to fuller model-agnostic suites in a few (e.g., H2O, Helix, PyCaret, Profiler, and AutoPrognosis 2.0); time-dependent survival explanations such as SurvSHAP(t) exist only as separate code packages (survex in R, applicable to mlr3 survival learners; survshap in Python) and are built into no comparator's workflow. To our knowledge, QuadML is the only tool that natively combines all four tasks, censoring-aware ML survival modeling with survival-specific explanations, and model-agnostic interpretability in a single no-code graphical interface running entirely on local hardware. Its interpretability methods include SHAP, local interpretable model-agnostic explanations (LIME), permutation importance, and partial dependence and individual conditional expectation plots (Section 4.12).

## Discussion

Rigorous application, not algorithm availability, increasingly limits ML in data-rich domains[8,9,11,25]. Building a reliable, generalizable model involves a long chain of interdependent decisions in which subtle errors inflate apparent performance and yield overoptimistic, irreproducible conclusions[1,2,8,9,11,23,25]; this puts reliable ML beyond many domain researchers, while even experts must guard against well-documented pitfalls. QuadML's advance is not new algorithms, since its learners come from established open-source libraries, but their integration into one guided, locally run, no-code workflow for the four tabular tasks. This workflow comprises automated screening, cleaning, and encoding; combinatorial pipeline search in which, for supervised tasks, every in-pipeline preprocessing step is fitted within cross-validation; task-appropriate evaluation and interpretation; and persisted, auditable outputs.

QuadML reached performance comparable to published analyses of the same datasets in all four tasks, although these comparisons are indicative because studies differ in data versions, splits, validation schemes, and metrics. In classification, ROC-AUC values were similar to those of dataset-specific studies, for example on Glioma Grading[29] and Pima Indians Diabetes[30]. Datasets with near-perfect discrimination here have also been reported as easily separable[31–33], and those with the lowest values are also difficult in the literature[34,35]. In regression, the best QuadML model reached a lower RMSE than the best OpenML-CTR23 reference model on five of 18 comparable datasets and was within 5% on six more, despite less extensive tuning and a single held-out test set[36]. In survival analysis, the published DeepSurv test partitions were kept for SUPPORT, METABRIC and GBSG, and the Cox model reproduced the published C-index to within 0.001 on METABRIC and GBSG, while the best QuadML model matched or exceeded the best published model on SUPPORT and GBSG[37]. Results on these datasets and FLCHAIN were also consistent with a cross-validated benchmark[38]. In clustering, the ARI computed from the partitions published with the clustering benchmark framework[39] matched ours for K-Means within 0.01 on all 16 two-dimensional datasets, and Genie, whose Gini threshold QuadML tunes rather than fixing it, was equal or higher on all of them. As in the benchmark of genieclust[40], Genie had the highest median ARI among QuadML's clustering models. QuadML thus reproduces established reference results where the setup is the same and reaches comparable performance where it differs.

QuadML differs from existing software mainly in covering all four tasks in one no-code workflow. Graphical suites such as WEKA[17], Orange[18], and KNIME[19] are accessible and cover classification, regression, and clustering, but lack survival analysis (WEKA) or confine it to add-ons largely limited to Kaplan-Meier and Cox methods (Orange, KNIME); QuadML makes it a first-class task, with nine covariate models in the search, censoring-aware evaluation, and SurvSHAP(t) and SurvLIME explanations. Code libraries offer the broadest coverage, including ML survival models: the R framework mlr3[16] provides survival analysis and clustering through extension packages. Such libraries, however, including scikit-learn[14] and the Python AutoML systems built on it, reinstate the programming barrier and presuppose data-science training[1,2]. Commercial platforms such as Google Cloud AutoML, DataRobot, and RapidMiner[41] are proprietary and costly[2], and their cloud offerings rely on remote processing often incompatible with privacy and security constraints on sensitive data[27]; QuadML runs locally, is free for non-commercial use, and has publicly available, inspectable source code.

AI-assisted coding and AutoML, often presented as democratizing ML, each remove only part of the barrier and bring trade-offs of their own[2,6,42]. Large language models (LLMs) and AI coding assistants generate ML code in Python or R, but users must still specify the analysis, integrate the code, and spot code that runs yet embeds leakage, inappropriate metrics, or unsound validation, the pitfalls non-experts detect least[42–44]; verification thus still needs ML expertise, in practice a data scientist in the loop[42–44]. AutoML systems typically return a single optimized model and expose the search space and selection rationale only indirectly, even with leaderboards or exported pipelines[45,46]. Like AutoML, QuadML automates the search; unlike LLM-generated code and code-based AutoML libraries such as auto-sklearn[47], TPOT[48], and AutoPrognosis[49], it runs entirely through a graphical interface without coding and executes a predefined workflow with built-in safeguards such as fold-internal preprocessing. It exposes the full results table with metrics and figures, plus explanations for selected supervised pipelines, leaving the final choice to the analyst. Methodological rigor thus depends less on coding skill; modeling decisions remain inspectable and justifiable, as scientific reporting standards expect; and, where domain constraints favor it, an interpretable model with marginally lower performance can be chosen over a slightly stronger but opaque one. Expert judgment is still required to ensure that the analysis is valid for the intended clinical or scientific question because software cannot detect study-design errors, such as features that are proxies for the outcome or poorly defined cohorts. In addition, selecting the best of many configurations and encoding variables before the data split may still lead to slightly optimistic results.

This study has several limitations. First, scope: QuadML targets classical ML on tabular data. Deep learning is limited to multilayer perceptrons and DeepSurv, and non-tabular modalities (images, text, signals) are not supported. Survival analysis covers only right-censored, single-event outcomes, without competing risks, time-varying covariates, or left truncation. Multi-label, multi-output, and time-series problems are out of scope, and ordinal targets are treated as nominal. Moreover, resampling is not group-aware, so data with several records per subject must be reduced to one per unit to avoid leakage across folds. In omics data this situation is common (technical replicates, multi-region tumor samples, longitudinal samples, and thousands of cells per donor in single-cell data), and donor-level aggregation (e.g., pseudobulk) or subject-level splits are then required. Second, as a local desktop program, QuadML is bounded by a single machine's resources: very large datasets may exceed memory or run slowly under the combinatorial search, so users must trade search breadth against runtime via search-budget profiles and resource controls. Third, the best observed performance among thousands of compared pipelines is optimistically biased, increasingly so as more are compared. QuadML limits this in two ways. Hyperparameters are tuned by cross-validation within the training partition only, so the test partition is never used to fit or select them, and, in the supervised modules, the results table ranks configurations by their cross-validated score by default. Optional bootstrap intervals additionally convey evaluation uncertainty, although, resampling without refitting, they do not reflect model-development variability. The best pipeline is selected using the same cross-validated scores that guided hyperparameter tuning, without an outer nested cross-validation loop, so its cross-validated score is optimistic; its test score, however, remains unbiased provided the selection is based on cross-validated scores alone. We recommend restricting the search where possible, reporting the number of configurations compared and the champion’s cross-validated and test performance side by side, and treating as primary the external estimate of a champion fixed before external results are inspected; the ranking table and the plot analyzer's peer-based verdicts are exploratory.

Fourth, label-free encoding precedes the split, so the encoded category vocabulary reflects categories present in the eventual test rows. In clustering, hyperparameters are chosen by internal validity indices computed on the same data without resampling and in each configuration's own transformed feature space, so values are not strictly comparable across preprocessing choices. Configurations are not ranked by default, although the plot analyzer reports peer ranks. These indices favor particular cluster geometries and do not by themselves show that clusters are stable or meaningful. Fifth, configurability is partial: some thresholds are fixed rather than user-adjustable. Variable types cannot be set by the user either: text-coded ordinal variables are one-hot encoded and lose their order unless recoded numerically beforehand, and numerically coded nominal variables are treated as ordered. Calibration is assessed, but no recalibration is offered; single imputation does not propagate missing-data uncertainty into performance estimates; post hoc explanations describe learned associations, not causal effects, and after dimensionality reduction refer to derived components, not original variables; and automated tests cover only part of the codebase.

Sixth, QuadML does not implement omics-specific preprocessing or analysis. Count-based sequencing data must be normalized (e.g., to counts per million) and log- or variance-stabilizing-transformed before loading, because the available scalers act per feature, and the sample-wise normalizer is not equivalent to library-size normalization followed by a log transformation. Compositional data, such as microbiome relative abundances, are not log-ratio transformed. Batch correction is not available as an in-fold pipeline step, and applying it to the whole dataset before splitting would reintroduce leakage. All imputation methods assume values missing at random, whereas missing values in mass-spectrometry proteomics and metabolomics are often below the detection limit (left-censored), so these methods overestimate them. In clustering, distances are Euclidean, so the correlation-based distances and consensus or bootstrap stability commonly used for molecular subtyping are not available. Very wide matrices must be supplied as CSV, because Excel worksheets are limited to 16,384 columns, and wrapper feature-selection methods become impractical at tens of thousands of features, where filter or embedded selectors should be used instead. Finally, the benchmark is biomedical but mostly clinical: high-dimensional omics data appear only in survival analysis (e.g., the DLBCL gene-expression dataset), and none of the classification, regression, or clustering datasets is a high-dimensional omics dataset, so performance on such data remains to be established.

Future work addressing these limitations includes an optional server or high-performance-computing mode for larger workloads. Such a mode would need to preserve the data-governance benefits of local execution, since sensitive data might otherwise have to be transferred to a shared server. To strengthen methodological safeguards and reliability, further planned work includes nested or selection-aware evaluation, optional withholding of test and external metrics until the champion is fixed, group-aware resampling, user-adjustable screening, encoding, and outlier thresholds, user designation of variable types (e.g., ordinal features), and broader test coverage. For omics data, planned work includes in-fold log or variance-stabilizing transformation and batch correction, compositional transformations, left-censored imputation, correlation-based distances and consensus clustering, and export of ranked feature lists for gene-set enrichment analysis.

Foundation models, LLMs, and agentic AI could also propose and configure dataset-adapted pipelines and help users interpret, contextualize, and report models and explanations; given the concerns about LLM-generated code, such assistance would operate within QuadML's predefined workflow and safeguards, subject to the analyst's review. QuadML brings classification, regression, survival analysis, and clustering of tabular data into one locally run, no-code workflow. In supervised tasks, it fits every in-pipeline preprocessing step within cross-validation and evaluates frozen pipelines on held-out and, optionally, external data. Every evaluated configuration is exposed with its settings, metrics, and plot data, so model selection remains an explicit, auditable decision by the investigator, to be reported with the number of configurations compared and, where possible, confirmed on data not used for selection. Explanations link selected supervised pipelines to their driving features. By lowering the programming barrier without hiding the pipeline, QuadML is designed to help domain researchers apply sound ML practice to their own data and concentrate on the scientific question.

# Materials and Methods

## 4.1. Software architecture and design principles

QuadML is a modular Python (3.10 to 3.12) desktop application, distributed as packaged executables for Windows and macOS and as a source installation for Linux. Its PyQt5 graphical user interface (GUI) guides the analysis step by step: the user selects one of the four analysis modes, loads a dataset, configures each pipeline stage (Sections 4.2–4.10), launches the search, and inspects results, plots, and explanations (Sections 4.11–4.14). The search runs in a separate process, keeping the interface responsive and a running analysis safely stoppable (Section 4.15).

The codebase is layered with strict separation of concerns: a Shared layer provides task-agnostic components (data reading, cleaning, type identification and encoding, imputation, scaling, feature selection and dimensionality reduction, correlation analysis, hyperparameter-tuning configuration, interpretability, plotting, results management, and parallel execution with resource monitoring). Four task-specific packages (Classification, Regression, Survival Analysis, and Clustering) add model catalogs, search drivers, evaluation metrics, visualizations, survival-specific explanation methods (Section 4.12.3), and plain-language descriptions of methods, metrics, and plots that help non-experts interpret and report their analyses. Developers can add algorithms or preprocessing methods by extending the catalog and configuration modules without changing the workflow logic; the classification and regression model-selection panels, for example, are populated directly from the model catalog.

Two design principles govern the framework. First, leakage safety: every data-dependent preprocessing operation is a scikit-learn-compatible step composed with the learning algorithm into a single Pipeline. These operations are outlier detection, the optional correlation filter, imputation, scaling, feature selection, dimensionality reduction, and optional resampling with the synthetic minority over-sampling technique (SMOTE). With SMOTE, an imbalanced-learn Pipeline is used, so resampling touches only training folds during fitting, never validation or test data. In the supervised modules, hyperparameter search cross-validates the entire pipeline, so preprocessing statistics are estimated only on the training portion of each fold (Sections 4.6 and 4.10), avoiding the train–test contamination caused by preprocessing the whole dataset before splitting. Label-free encoding (Section 4.4) is applied once to the whole dataset before splitting, so the encoded category vocabulary reflects categories present in the eventual test rows; external data instead reuses the training-fit vocabulary. Screening and basic cleaning (Section 4.3) fit no statistics and run on the whole file. In the supervised modules, outlier detection, the missing-value thresholds, and the optional correlation filter (Section 4.5) are also pipeline steps, placed before imputation and refitted on the training portion of each fold; in clustering, which has no split and no correlation filter, they are fitted on the whole dataset. Feature-level outlier bounds are applied to held-out data as masking, whereas sample-level outlier detection removes rows only from the data it is fitted on, never from validation, test, or external data. Second, transparency and reproducibility: a fixed random seed is used for data splitting, cross-validation shuffling, randomized-search draws, SMOTE, stochastic feature selection and dimensionality reduction (e.g., mutual information, principal component analysis [PCA]), all learning algorithms, and the weight initialization of the neural survival model. A repeated run with the same data and settings thus reproduces the same splits, search draws, and fitted pipelines, up to floating-point nondeterminism in parallel numerical libraries. Every configuration's artifacts and a run-level record of the split, cross-validation, and search settings are persisted (Section 4.14). **Supplementary Algorithm S1** in the supplementary material and **Figure 5** summarize the workflow.

**Figure 5 | QuadML end-to-end workflow:** tabular data input and target definition; quality screening, basic cleaning, and encoding of the whole dataset; leakage-safe preprocessing (outlier detection, optional correlation filtering, imputation, scaling, feature selection, and dimensionality reduction, refitted within each cross-validation fold in the supervised tasks); combinatorial pipeline search with hyperparameter tuning in four modules (classification, regression, survival analysis, clustering); held-out and optional external validation; task-specific evaluation; investigator selection of the champion configuration; and post hoc explainability (supervised tasks). All artifacts are persisted for reproducibility, and computation is entirely local; see also Supplementary Algorithm S1.

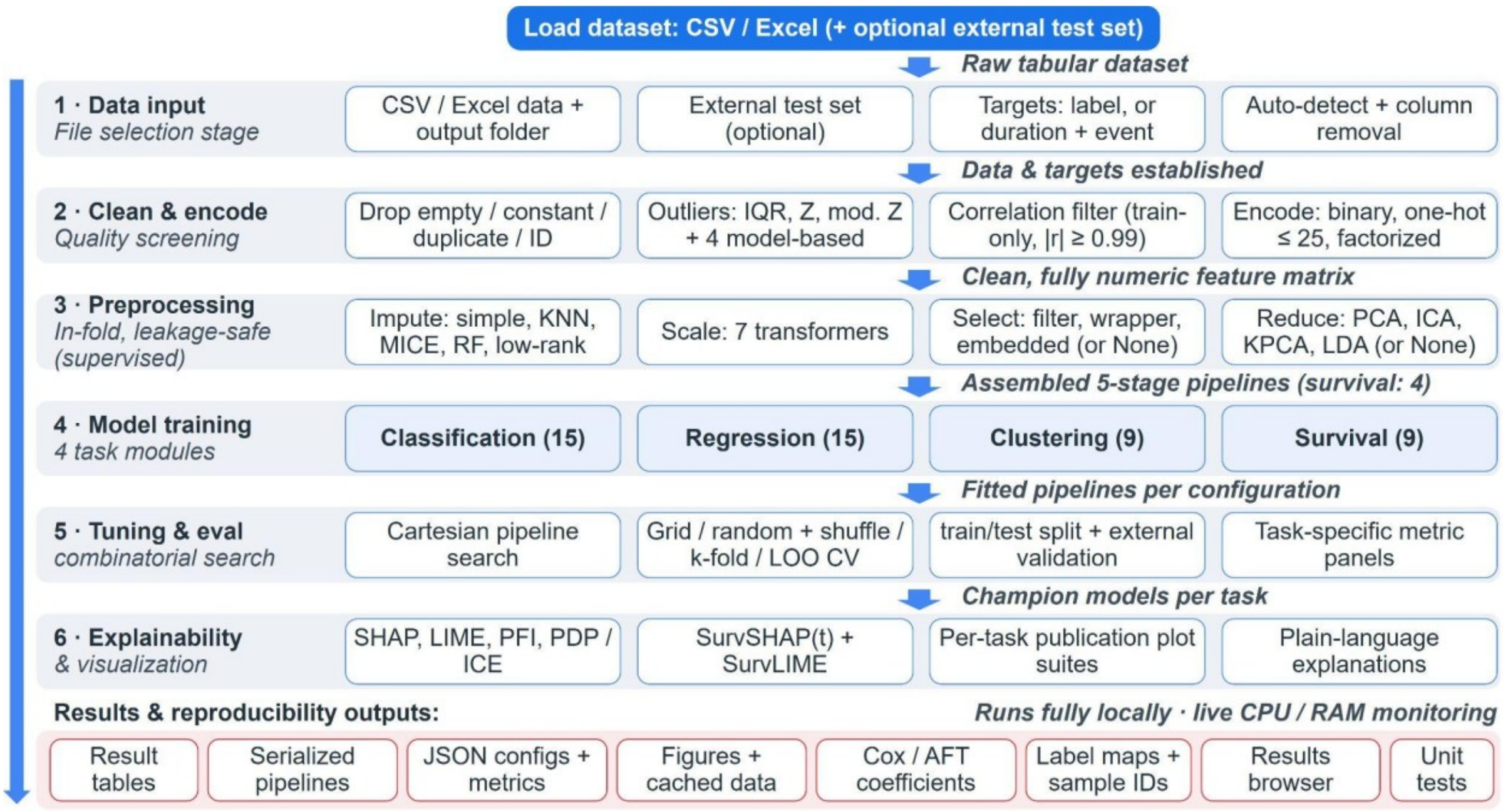

## 4.2. File selection and target definition

File Selection, the entry point to every module, takes a CSV or Excel (.xlsx) dataset, an output directory (one time-stamped subfolder per run; Section 4.14), and, in supervised modules, an optional external test file (Section 4.10); a Data Description view summarizes each column of the loaded file (exportable as CSV or Excel).

Classification and regression need one target, chosen from a drop-down of column names or by Auto-Detect. In classification, the problem type (binary or multiclass) is inferred from the label column; a conflicting manual setting is overridden with a warning, and a label column with fewer than two classes is rejected. For binary targets, this step also sets the probability threshold used to derive class labels and hence the hard-label metrics. Four options are available: Youden's J (the default), the training prevalence of the positive class, a manual value, or 0.5. When the pipeline rebalances classes through SMOTE or class weighting, the prevalence option uses the mean out-of-fold predicted probability of the positive class instead. The threshold is fixed on the training partition and applied unchanged to test and external partitions, whereas multiclass predictions use the arg-max class. For Youden's J, the threshold is chosen on out-of-fold predicted probabilities, obtained by cross-validating the selected pipeline on the training data with the search folds (stratified k-fold when the search uses shuffle-split); if no valid cut-off exists, 0.5 is used.

Survival analysis needs a duration (follow-up time) and an event column (internally 1 = event, 0 = censored), both auto-detectable. Durations are analyzed in days. The time unit can be set explicitly by the user (Days, Weeks, Months, Years) or left on Auto-detect. In the latter case, the duration column's name is checked first (e.g., a column named fu_months or obs_years); only if that gives no hint, the unit is guessed from magnitude alone: years when the maximum is at most 50 and the median at most 25, and days otherwise. This guess is made once, on the prepared dataset before splitting, applied to the external file as well, and recorded in the run configuration. The detected unit is shown next to the selector; a unit guessed from magnitude is highlighted as needing confirmation, with a manual override. The event coding is inferred from the column name (e.g., event or status versus censored), or from the values when they are outcome words such as dead or alive, and displayed for the user to confirm or override. Horizons for the time-dependent AUC, integrated Brier score, and calibration (Section 4.11) and for SurvSHAP(t) summaries (Section 4.12.3) are also set here. The Auto default places up to five horizons at the 10th, 30th, 50th, 70th, and 90th percentiles of the training set's event times, rounded to whole days and kept below the maximum follow-up; alternatives are a short-term (30, 90, 180, and 365 days) or long-term (one to five years) preset, or a user-defined list of times in days.

Clustering needs no target. An optional benchmark label column (chosen from a drop-down or by Auto-Detect) is excluded from the features and used only for external agreement indices, never for fitting or ranking.

An optional record-ID column identifies each record. It is detected automatically or chosen manually, and if none is present, labels sample_1, sample_2, … are generated. The ID is excluded from modeling (Sections 4.3 and 4.4) and is used only to label records in local interpretability (Section 4.12) and in exported clustering assignments (Section 4.14). Auto-Detect matches column names against common naming conventions, with data-type, cardinality, and value-range fallbacks. A Column Removal panel excludes non-informative or leakage-prone fields (e.g., identifiers or variables recorded after the outcome) from all downstream processing and from the external test file; selected targets cannot be removed.

## 4.3. Data quality screening and cleaning

During import, a quality-control step collapses columns with identical content to a single copy, irrespective of column name. This comparison is performed after missing-value markers (e.g., empty strings, NA, null, ?, unknown, and none, -, or . only in mostly-numeric columns) and infinite values have been converted to missing. Columns that share a name but differ in content, including exact duplicate headers, which are automatically renamed on reading (e.g., a.1), are retained as well, with the name collision logged as a warning. The screen additionally removes columns that are entirely missing or constant, and columns bearing index-like or placeholder headers (e.g., index, row_number, Unnamed: 0, or blank), and columns with a purely numeric header whose values are a row index. Target columns are never removed by this screen. For an external test set this screen is not re-run: the columns removed from the training file are removed from the external file, so its column set follows the training data. All removals are logged, and screened, cleaned, and encoded datasets are saved to the output directory. Data Cleaning, which always runs, then drops (i) exact duplicate rows across all retained columns, including any identifier not excluded via Column Removal (Section 4.2), an option that is on by default and, without a record ID, asks the user to confirm when more than 5% of rows would be removed, and (ii) rows whose feature values are all missing. Rows identical except for their identifier are kept and reported as a warning, flagged more strongly when they match on continuous features. Identifiers leave the feature set only at encoding (Section 4.4).

In classification, File Selection (Section 4.2) also flags class imbalance (minority-class share below 25% or majority-to-minority count ratio at least 3:1) with an informational warning pointing to the Parameter Tuning stage, where imbalance handling is configured; the same criteria, recomputed on the training partition, drive automatic imbalance handling (Section 4.10).

When an external test set is provided, its columns are compared with the training file: a missing target stops the run; missing features (which would be imputed from the training data), extra columns (which are dropped) and likely renamed columns are reported as warnings.

## 4.4. Variable type identification and categorical encoding

After trimming whitespace from text values and re-normalizing missing-value markers, each column is typed as numeric (including numerically coded categoricals), categorical (Boolean, categorical, or text), or likely identifier. Identifier columns are removed from the features and logged. If an ID column is selected or detected (Section 4.2), that column and any other column with a standard identifier name (e.g., mrn, subject_id) are removed. Otherwise, QuadML removes columns with a standard identifier name (e.g., id, patient_id, record_id, mrn). Columns whose name only contains an identifier word (e.g., patient, sample, index), and columns whose values look like codes (e.g., P0012), are removed if nearly every value is distinct: at least 95% for integer-valued numeric columns and 90% for text columns. Repeated clinical scores (e.g., a frailty index) and codes (e.g., ICD-10 or TNM stage) are therefore kept as features. Text columns with more than 85% distinct values and more than 20 levels are also treated as identifiers. Two-level categoricals matching a dictionary of common binary encodings (e.g., yes/no, true/false, present/absent) become (0, 1), leaving missing entries for imputation (Section 4.6). Other two-level variables become a single 0/1 column in alphabetical order. Nominal variables with 3 to 25 observed levels are one-hot encoded, with sanitized names and missing values as an explicit category. Higher-cardinality variables are integer-encoded in order of first appearance, and missing values receive their own code rather than being imputed. This keeps the feature space tractable but imposes an arbitrary level order. Numerically coded variables, including ordinal scales such as NYHA class 1–4, are kept as single numeric features, so their order is preserved; text-coded ordinal variables (e.g., I–IV, mild/moderate/severe) are not recognized as ordered and are encoded as nominal, so they should be recoded numerically before loading. Encoding is label-free but precedes splitting, so the category set includes test rows (Section 4.1).

Targets (label, or survival duration and event) are encoded in place, never one-hot. Missing-value markers (e.g., ?, unknown, n/a) in label and event columns count as missing, never as a class; none or a dash count as missing only among numeric values. Binary text targets in the dictionary become (0, 1) when words sharing a code are synonyms (e.g., yes and y), so distinct words such as relapse and remission stay separate classes; a survival event may still combine event words (e.g., dead and relapse). In other two-level labels, a dictionary word keeps its meaning (e.g., dead = 1, so lost = 0) and otherwise levels are coded alphabetically; numeric targets are kept as coded, and multiclass labels are factorized (assigned integer codes). Regression targets and survival durations must be numeric, and text values in them stop the run. Text feature columns become numeric when at least 90% of their non-missing values parse as numbers; the remaining values become missing (e.g., a laboratory value recorded as $<5$). Other text columns are encoded as categorical by the rules above, so the feature matrix is entirely numeric. Rows with a missing or invalid target are excluded before splitting. In classification, a saved label map restores the original class names in predictions, confusion matrices, and plots. An external file is encoded with the encoding fitted on the training file, that is, with the same identifier drops, binary codes, one-hot vocabularies, and integer codes (feature alignment: Section 4.10). Multiclass codes are remapped to the training label map, and rows of classes unseen in training are dropped. A binary text label outside the dictionary is coded alphabetically and the external file is remapped to it; this coding is logged and should be checked. Record-ID values (or synthetic labels) are not used as features but kept in a sidecar file beside the encoded dataset, and the input feature list is recovered from the saved pipeline (for survival, from a per-model feature-list file), so the interpretability module can align data to the exact model-input feature space.

## 4.5. Outlier detection and correlation filtering

Up to two outlier-detection methods (one feature-level and one sample-level) can be selected per run. In classification, regression, and survival analysis, they are pipeline steps fitted on the training rows of each cross-validation fold and refitted on the whole training partition for the final model; feature-level rules are applied to validation, test, and external data with the fitted bounds. In clustering, which has no split, they are applied to the full dataset after the cleaning of Section 4.3. The feature-level methods comprise three statistical rules: the interquartile range (IQR) rule, which flags values outside $[Q1 - k \times IQR, Q3 + k \times IQR]$ with $k = 1.5$ by default; the z-score, which flags $|z| > 3$ by default; and the modified z-score, $0.6745 \times (x - \text{median})/\text{MAD}$, where MAD is the median absolute deviation, which flags absolute values above 3.5 by default. Flagged values are set to missing and filled by the selected imputation method in a later step. For molecular data, where extreme values often reflect genuine biology (e.g., ERBB2 overexpression in amplified tumors), feature-level masking should be used with caution. Feature-level rules apply only to continuous numeric features, while categorical and binary features, integer-coded features with at most ten distinct values (e.g., ordinal scores, whose rare levels are genuine values), and features with zero spread under the chosen rule (e.g., an IQR of 0) are skipped, since bounds computed on them would flag every non-majority value as an outlier. The sample-level methods comprise four model-based outlier detectors: isolation forest, local outlier factor, density-based spatial clustering of applications with noise (DBSCAN), and one-class support vector machine (SVM). When feature-level and sample-level methods are both selected, they are applied sequentially.

The statistical rules act per continuous feature, setting flagged cells to missing for imputation (Section 4.6). Their thresholds are adjustable in an expandable settings panel (More Configs), are fitted on the training data only, and are then applied unchanged to the test or external data. The model-based detectors act per sample, scoring records on a temporary median-imputed, robust-scaled copy of the numeric features (stored values unchanged) and dropping the flagged rows (none if more than 25% of the rows are flagged). Their hyperparameters are not user-set: among candidate settings (for DBSCAN, eps from k-distance percentiles), the one flagging closest to 5% of training rows is kept; flagged rows are dropped from the training folds only, never from the test or external sets. Clustering offers only the statistical rules, as sample-level detection overlaps with clustering itself (DBSCAN is also a clustering algorithm).

An optional correlation filter (supervised modules only; distinct from the clustering correlation-thresholding selector, Section 4.8) removes redundant features. It flags every pair of encoded training features whose absolute Pearson (default) or Spearman correlation reaches a user-defined threshold (default 0.99), provided at least $\max(10, n/10)$ of the $n$ training rows have both values. From each flagged pair, the filter keeps the feature more strongly associated with the outcome. In regression, association is the absolute correlation with the target. In binary classification, it is the absolute correlation with the 0/1 label. In multiclass classification, it is the correlation ratio $\eta$, the square root of the share of the feature's variance explained by the classes, computed on the feature values for Pearson and on their ranks for Spearman. In survival analysis, it is the absolute value of Somers' D derived from Harrell's concordance index, which accounts for censoring. When an association is undefined (fewer than three such rows, a constant feature, a single class, or no events) or both are equal, the higher-variance feature is kept. Pairs are processed in column order, skipping any pair with an already dropped feature. As a pipeline step, the filter is fitted within each cross-validation fold, so it does not inflate the scores used for hyperparameter selection, and is refitted on the training partition for the final model; held-out and external data lose the same columns. Correlation matrices, flagged pairs, and feature-outcome associations are exported as CSV files, with a JSON summary and a list of removed features.

Optional missing-value thresholds (default 50%) drop columns, decided on the training rows of each fold, and rows, removed from the training folds during fitting and from the test and external sets by the same threshold; on held-out sets only originally missing values are counted, not cells masked as outliers.

## 4.6. Missing-value imputation

Missing values left after cleaning and encoding, including cells blanked by the feature-level outlier rules (Section 4.5), are imputed in the first step after cleaning (Supplementary Algorithm S1, lines 12 and 22). In the supervised modules, the pipeline's optional cleaning steps come before it, in this order: feature-level outlier masking and the column missing-value threshold, sample-level outlier removal and the row missing-value threshold, and the correlation filter. Nominal variables with three or more levels already code missingness as a category (one-hot) or as their own integer code (more than 25 levels; Section 4.4); missing values of two-level features are imputed. Five families are available: (i) simple imputation, (ii) k-nearest-neighbor (KNN) imputation, (iii) iterative imputation in the spirit of Multiple Imputation by Chained Equations (MICE), (iv) an iterative random-forest (MissForest-style) variant of (iii), and (v) SoftImpute low-rank completion. Simple imputation uses the mean, median, most-frequent value, or a constant, with one strategy per run and the median by default. KNN imputation uses nan-Euclidean distance. The iterative imputer regresses each incomplete feature on the others over successive rounds (Bayesian ridge by default) and yields a single completed matrix. The random-forest variant uses a lightweight random-forest learner (five trees, maximum depth 10, not tuned). SoftImpute uses the fancyimpute default shrinkage. Several methods may be enabled as levels of the imputation axis (Section 4.10), with the number of KNN neighbors (3–30) and their weighting, iterative rounds (5–10), and SoftImpute iterations (50–100) tuned jointly with the estimator's hyperparameters (except in the Gaussian mixture model; Section 4.10). Before imputation, missing-value markers are normalized and inputs coerced to numeric (unparsable values become missing); values the imputer leaves missing receive the median of that column in the matrix being transformed (zero for all-missing columns). As imputation precedes scaling, KNN distances use unscaled features, which large-range variables can dominate; SoftImpute standardizes features internally with training means and standard deviations. In the supervised modules, fitted quantities (fill values, neighbor reference rows, per-feature models) are learned on the training folds only and applied unchanged to held-out and external data; in clustering, which has no split, they are learned on the full dataset (Sections 4.1 and 4.10). SoftImpute keeps the low-rank structure learned on the training data. Each new record is completed from its own observed values by a ridge projection onto that structure, which extends the SoftImpute objective to new rows; a record's imputation therefore does not depend on the other records in its batch.

## 4.7. Feature scaling

Besides 'None', seven scalers are provided: (i) standardization to zero mean and unit variance, (ii) min-max scaling to [0, 1], (iii) max-absolute scaling, (iv) robust scaling with median and interquartile range, (v) sample-wise normalization to unit L1, L2, or maximum norm, (vi) quantile transformation to a uniform or normal output, and (vii) power transformation (Yeo-Johnson followed by standardization). The quantile transformation caps the number of quantiles at the number of training samples and rescales columns with at most two training values to [0, 1] instead. The power transformation is refitted on standardized values for any column whose raw fit fails or gives an extreme $\lambda$. Only the norm and the quantile output distribution are tuned. Like imputation, scaling is fitted on training folds only (full dataset in clustering; Section 4.6), and each selected scaler is a level of the scaling axis (Section 4.10). Clustering allows only (i)–(iv), (vii), and ‘None’, because sample-wise normalization and quantile transformation can distort the distances and density structure clustering relies on.

## 4.8. Feature selection and dimensionality reduction

Feature selection retains a subset of the original variables; dimensionality reduction projects them onto fewer derived components. They are sequential pipeline steps (selection, then reduction), each with a ‘None’ option and fitted like imputation and scaling (Sections 4.6 and 4.7). Any number of methods may be enabled per step, and every selection × reduction pair is a separate search configuration (Section 4.10).

### 4.8.1. Feature selection

Filter, wrapper, and embedded selectors share a transformer interface that records the selected features for reporting and explanation:

- **Filter methods** rank features by a model-independent statistical criterion: *variance threshold*, *univariate top-k (Select K best)* and top-percentile *(Select percentile) selection*, *mutual-information ranking (top k)*, and, in clustering only, correlation thresholding and the Laplacian score.

- **Wrapper methods** search candidate subsets by refitting a base estimator: recursive feature elimination (RFE), sequential forward and backward selection, and Boruta, which repeatedly fits a random forest and keeps the features that are consistently more important than shuffled copies of the features (BorutaPy implementation).

- **Embedded methods** derive importance from models: *L1-regularized (LASSO) selection*, tree-based (random-forest) importance, and *Select-from-Model*.

Model-based selectors use a fixed task-matched backbone rather than the estimator tuned in the run, and filter methods use a task-matched criterion (**Table 5**). Boruta uses a random forest with a maximum depth of 7 and an automatically set number of trees, and runs for at most 100 iterations, stopping early when no feature changes status for 20 iterations. If no feature is confirmed but some remain tentative, Boruta is rerun with 200 iterations and no early stopping. If still no feature is confirmed, on the training partition or in any cross-validation fold, the pipeline is skipped and recorded among the failed configurations (Section 4.15). In survival, the Cox backbone carries a small ridge penalty ($\alpha = 0.1$). The sequential selectors are scored by the censoring-aware concordance index under internal, shuffled, event-stratified five-fold cross-validation. The number of folds drops to three below 80 records and to two below 40. When events are too scarce for stratified folds, fewer folds (at least two) or, as a last resort, unstratified shuffled folds are used.

### 4.8.2. Dimensionality reduction

Dimensionality reduction uses principal component analysis (PCA), kernel PCA, independent component analysis (ICA), or linear discriminant analysis (LDA). Kernel PCA uses a radial basis function kernel by default, with coefficient $1/(p \cdot \mathrm{Var}(X))$ unless set, where $\mathrm{Var}(X)$ is the variance of all input values. Polynomial, sigmoid, and cosine can also be selected. The first three methods are unsupervised, whereas LDA is supervised and restricted to classification. In clustering, the feature-selection step also offers feature agglomeration, which replaces each group of similar variables (formed by Ward agglomerative clustering) with its mean. For interpretability, derived components are labeled by method and number: PC1, PC2, … for PCA, IC for ICA, KPC for kernel PCA, and LD for LDA.

### 4.8.3. Configuration and per-module availability

For count-based methods, the number of features or components is user-specified, with five by default and ‘max’ for all. For PCA, a fraction of variance retained may be given instead (95% by default). The number is fixed during the search (Section 4.10) and capped by the dimensionality at fit time. For LDA, the cap is the number of classes minus one, and for PCA the number of samples. Kernel PCA is also capped at the number of samples minus one, and sequential selection at the number of features minus one. Variance thresholding, correlation thresholding, and Boruta select by threshold. Variance thresholding is fixed at 0.01 and applied after scaling, so under standardization it removes only features that are constant in the training data. Select percentile keeps a fixed percentile (20% by default). Select-from-Model, tree-based importance, and (Cox-)LASSO treat the count as an upper bound. The other selectors and the projections return exactly the requested number, subject to the caps. Per module (**Table 5**), classification offers eleven selectors and four projections (PCA, ICA, kernel PCA, LDA), and regression offers the same without LDA. Survival analysis provides the five selectors that use duration and event together, plus Boruta (screened against the event indicator alone) and three projections (PCA, ICA, kernel PCA). Clustering includes four target-free methods (variance threshold, correlation thresholding, feature agglomeration, Laplacian score) and three projections (PCA, ICA, kernel PCA). Dimensionality reduction is disabled after the Laplacian score, which is intended to preserve neighborhood structure[50] (the interface recommends it for DBSCAN, OPTICS, and spectral clustering without enforcing this).

**Table 5 | Feature-selection and dimensionality-reduction methods in QuadML.** For each method, the table shows the tasks in which it is available and the basis on which it selects features or builds components. ● available; ○ not available. Eighteen methods are implemented (thirteen selectors and five projection-type methods). Filters score features with a statistic computed independently of any model, wrappers retrain a model on different feature subsets, and embedded methods select features within a single model fit. ANOVA, analysis of variance; C-index, concordance index; Class., classification; Clust., clustering; ICA, independent component analysis; LDA, linear discriminant analysis; PCA, principal component analysis; RBF, radial basis function; Regr., regression; RFE, recursive feature elimination; Surv., survival analysis.

| Method | Family | Class. | Regr. | Surv. | Clust. | Basis for selection or projection |
|---|---|---|---|---|---|---|
| **Feature selection (subset of original variables)** | | | | | | |
| **Variance threshold** | Filter | ● | ● | ○ | ● | Removes features with variance below 0.01 |
| **Correlation thresholding** | Filter | ○ | ○ | ○ | ● | Removes one feature from each pair with $\lvert r \rvert \geq 0.95$ (default) |
| **Laplacian score** | Filter | ○ | ○ | ○ | ● | Keeps features that best preserve neighborhood structure |
| **Select K best** | Filter | ● | ● | ● | ○ | Univariate ANOVA F-test (classification), F-test (regression) or Cox C-index (survival) |
| **Select percentile** | Filter | ● | ● | ○ | ○ | Univariate ANOVA F-test (classification) or F-test (regression) |
| **Mutual information** | Filter | ● | ● | ○ | ○ | Mutual information between each feature and the target |
| **RFE** | Wrapper | ● | ● | ● | ○ | Random forest importance, or Cox model coefficients in survival |
| **Sequential forward selection** | Wrapper | ● | ● | ● | ○ | Performance of a logistic (classification), ridge (regression) or Cox (survival) model |
| **Sequential backward selection** | Wrapper | ● | ● | ● | ○ | Performance of a logistic (classification), ridge (regression) or Cox (survival) model |
| **Boruta**[a] | Wrapper | ● | ● | ● | ○ | Random forest importance tested against shuffled copies of the features |
| **LASSO**[b] | Embedded | ● | ● | ● | ○ | Features with non-zero L1-penalized coefficients |
| **Tree-based importance** | Embedded | ● | ● | ○ | ○ | Features above the mean importance of a small, fast random forest |
| **Select-from-Model** | Embedded | ● | ● | ○ | ○ | Features above the mean importance of a standard random forest (100 trees) |
| **Dimensionality reduction (projection onto new components)** | | | | | | |
| **PCA** | Linear | ● | ● | ● | ● | Directions of maximum variance |
| **ICA** | Linear | ● | ● | ● | ● | Statistically independent components |
| **Kernel PCA** | Non-linear | ● | ● | ● | ● | Directions of maximum variance after a non-linear kernel mapping (RBF by default) |
| **LDA** | Supervised linear | ● | ○ | ○ | ○ | Directions that best separate the classes |
| **Feature agglomeration**[c] | Clustering-based | ○ | ○ | ○ | ● | Similar features merged into Ward-cluster means |

[a]In survival, the forest is fitted on the event indicator. The pipeline is skipped if no feature is confirmed. [b]Lasso regression in regression and binary classification, L1 logistic regression in multiclass classification and Cox-LASSO in survival. Penalty chosen by cross-validation. [c]Feature agglomeration is listed with the projections but offered in the clustering feature-selection step.

## 4.9. Learning algorithms

The four analysis modules share a common model-selection interface, and all algorithms except the two descriptive survival estimators are tuned in the pipeline search (Section 4.10; catalog in **Table 6**). Classification and regression build on scikit-learn[14] and XGBoost[51], survival on lifelines[52], scikit-survival[53], and pycox[54], and clustering on scikit-learn (including HDBSCAN) and genieclust[40] (Genie). Optional dependencies (e.g., pycox with PyTorch and torchtuples, used by DeepSurv) are detected at runtime. Models lacking their library are listed with installation instructions rather than hidden and become available after installation and restart. References for all methods are given in **Supplementary Section S2**.

### 4.9.1. Classification

Classification offers fifteen algorithms (**Table 6**) spanning linear, kernel, instance-based, probabilistic, ensemble, and neural paradigms. Logistic regression uses an L2 penalty by default, and its L1- and elastic-net-penalized variants are listed as the lasso and elastic-net entries of **Table 6**. For support vector machines, class probabilities are obtained by Platt scaling. When the training set exceeds 20,000 rows, the support vector classifier is replaced by a Nyström kernel approximation (1,000 components) followed by a linear support vector classifier, which also yields Platt-scaled probabilities. Finally, a stacking ensemble combines fixed random-forest, gradient-boosting, and support-vector base learners, with a tuned logistic-regression meta-learner on top.

### 4.9.2. Regression

Regression offers fifteen algorithms (**Table 6**): ordinary least squares and its ridge, lasso, and elastic-net penalized forms, plus regression counterparts of all other classifiers except naive Bayes. Its stacking ensemble uses the same three base learners under a tuned linear-regression meta-learner. The support vector regressor is fitted on a standardized target (predictions are back-transformed to original units); above 20,000 training rows, it is replaced by a Nyström kernel approximation (1,000 components) followed by a linear support vector regressor, with the same tuned ranges for C and epsilon.

### 4.9.3. Survival analysis

Survival analysis offers nine models for right-censored data (Table 6), which the interface groups into semi-parametric, parametric, ML, and deep-learning families. The non-parametric Kaplan-Meier and Nelson-Aalen estimators are reached through a separate descriptive-analysis step. The Cox proportional-hazards model and three accelerated failure time (AFT) models are fitted with lifelines under an elastic-net penalty with tuned strength and L1 ratio. The four ML models (random survival forests, extra survival trees, survival gradient boosting, and a linear survival support vector machine) come from scikit-survival, while DeepSurv, a neural-network Cox model, uses the pycox implementation.

### 4.9.4. Clustering

Clustering offers nine algorithms (**Table 6)** spanning partitioning, hierarchical (including the tree-summarization of BIRCH), density-based, probabilistic, and graph-based paradigms. Agglomerative clustering tunes its linkage criterion, and Genie applies a Gini-index cluster-size correction to a minimum-spanning-tree hierarchy. Their distinct notions of a cluster can be compared on unlabeled data through the internal validity indices of Section 4.11.

**Table 6 | Learning algorithms available in each QuadML module, grouped by family.** QuadML offers 15 classification, 15 regression, 9 survival analysis and 9 clustering algorithms (Section 4.9). AFT, accelerated failure time; BIRCH, balanced iterative reducing and clustering using hierarchies; Cox PH, Cox proportional hazards; DBSCAN, density-based spatial clustering of applications with noise; HDBSCAN, hierarchical DBSCAN; OPTICS, ordering points to identify the clustering structure; SVM, support vector machine.

| Family | Classification | Regression | Survival analysis | Clustering |
| --- | --- | --- | --- | --- |
| **Linear** | Logistic regression, lasso regression[a], elastic net[a] | Linear, ridge, lasso and elastic net regression | Cox PH, Weibull AFT, log-normal AFT, log-logistic AFT | |
| **Instance-based** | k-nearest neighbors | k-nearest neighbors | | |
| **Support vector machine** | Support vector classifier (RBF kernel) | Support vector regressor (RBF kernel) | Survival SVM (linear) | |
| **Probabilistic** | Gaussian naive Bayes | | | Gaussian mixture model |
| **Tree** | Decision tree | Decision tree | | |
| **Tree ensemble** | Random forest, extra trees, bagging | Random forest, extra trees, bagging | Random survival forest, extra survival trees | |
| **Boosting** | AdaBoost, gradient boosting, XGBoost | AdaBoost, gradient boosting, XGBoost | Survival gradient boosting machine | |
| **Neural network** | Multilayer perceptron | Multilayer perceptron | DeepSurv | |
| **Stacking** | Stacking ensemble[b] | Stacking ensemble[b] | | |
| **Partitioning** | | | | K-means |
| **Hierarchical** | | | | Agglomerative clustering, Genie, BIRCH |
| **Density-based** | | | | DBSCAN, HDBSCAN, OPTICS |
| **Graph-based** | | | | Spectral clustering |

[a] L1- and elastic-net-penalized logistic regression in classification. [b] Random forest, gradient boosting and SVM base learners with a linear meta-learner.

## 4.10. Combinatorial pipeline search and hyperparameter optimization

QuadML enumerates the Cartesian product of the user-selected imputation, scaling, feature-selection, dimensionality-reduction, and learning-algorithm choices (**Supplementary Algorithm S1**), assembling each configuration as a pipeline of five searched stages (imputation → scaling → feature selection → dimensionality reduction → estimator). In the supervised modules, the run's cleaning steps (Section 4.5) precede imputation, and in classification, SMOTE, when selected, is inserted before the estimator. Feature-selection and dimensionality-reduction settings, including the number of features or components retained, are fixed at the user-specified values of Section 4.8.3. The remaining parameters are tuned as described below.

In supervised modules, data are split into training and test sets at a user-defined ratio (default 80/20, stratified by class in classification and by the event indicator in survival analysis), or the whole file is used for training with a labeled external file as the only hold-out. Estimator hyperparameters and tunable imputation and scaling parameters (Sections 4.6–4.7) are optimized by exhaustive grid search or, by default, randomized search (scikit-learn implementations) over predefined grids or distributions. A search-budget profile (fast, balanced, or thorough; balanced by default) suggests 10, 100, or 1,000 random draws and 3, 5, or 10 cross-validation folds, respectively. Both values are user-adjustable, and draws are capped at the number of distinct candidates in a fully discrete space. In all modules, the random-search distributions are the same for every profile, and only the number of draws changes. In grid search, the profile also changes the list of candidate values of each hyperparameter. In classification and regression, fast keeps only the first and last value, balanced keeps the full list, and thorough adds the midpoint between neighboring numeric values. In survival analysis, the grids are instead set per model according to the profile and the cohort size.

Classification and survival analysis offer stratified k-fold (the default) and stratified shuffle-split, stratified by class and by the event indicator, respectively. In survival analysis, k-fold splits fall back to unstratified only when all training records share one event status, and shuffle-splits when either status has fewer than two records. Regression offers k-fold (the default) and shuffle-split. All schemes use 2–20 splits, and each shuffle-split holds out a random 20% of the training partition. Candidates are compared by their mean cross-validation score: ROC-AUC (macro one-vs-rest for multiclass) in classification, mean squared error in regression, and Harrell’s concordance index in survival analysis. Because ROC-AUC requires every class to appear in each validation fold, the number of classification folds is capped at the size of the smallest training class (shuffle-split instead enlarges its validation fraction), and a class with fewer than two training samples stops the run. In survival analysis, a configuration in which no candidate has a defined cross-validation C-index is reported as failed.

In classification, class imbalance is governed by an imbalance-handling mode (automatic by default, engaging only when the training partition meets the criteria of Section 4.3, or forced on or off) and a balancing strategy (none or SMOTE, inserted after feature selection and dimensionality reduction). Active handling adds class weights to the estimator grids (for binary XGBoost, a positive-class weight; multiclass XGBoost instead receives balanced sample weights at fit time unless SMOTE is used).

For each configuration, the best-scoring candidate is refitted on the full training partition and evaluated once on the test set. An optional external dataset (e.g., from another site or time period) is scored by the frozen pipelines without refitting, giving an independent estimate of transportability, provided the final configuration selected by the analyst **(Supplementary Algorithm S1**) is chosen without reference to the external results. The external file is transformed through the training-fit encoder rather than independently re-encoded, so its one-hot dummies, factorized codes, and binary labels share the same coding as training. Columns numeric in training are parsed as numbers in the external file (decimal commas accepted; unparseable values become missing and are counted), and external rows with a missing outcome are dropped. A value not seen during training is encoded as unknown (one-hot: all-zero) or missing (factorized codes), and the number of such values is reported per column. A missing external value of a one-hot-encoded feature takes the training data's missing category when one exists and is otherwise left missing for the fitted imputer. Any remaining schema mismatch is aligned to the training feature set: extra columns are dropped and missing ones added as missing values for the fitted imputer to fill.

Clustering hyperparameters are tuned on the full dataset without cross-validation or a train–test split. Discrete hyperparameters are crossed exhaustively and continuous ones sampled at random. The budget profile sets the number of draws and, when the grid is too large, randomly subsamples it. For the six methods that require the number of clusters to be specified, the default range is 2 to $\max\left(10, \lceil \sqrt{\frac{n}{2}} \rceil\right)$, where n is the number of samples. Users can also set their own range or a fixed value. Candidates with fewer than two clusters, a cluster of fewer than three points, or more than 50% of points labeled as noise are discarded. The remaining candidates are compared with a criterion suited to each method. For density-based methods, candidates with at most 30% of points labeled as noise and at most 90% of points in one cluster[55] are preferred, and candidates are then ranked by the DISCO index[56], which, unlike the density-based clustering validation (DBCV) index, also checks whether the points labeled as noise are justified (computed on a random 3,000-row subsample for larger datasets). The Gaussian mixture model uses the BIC, and the other methods use the mean rank across the silhouette, Calinski-Harabasz, and Davies-Bouldin indices, with ties broken by the silhouette (**Supplementary Algorithm S1**). Distance parameters are scaled to the preprocessed data. The DBSCAN eps is searched between 0.5 and 1.0 times the knee of the k-distance graph, and the BIRCH threshold at 0.25, 0.5, and 1 times the typical nearest-neighbor distance. Continuous parameters are sampled at random within each grid point: the Gini threshold of Genie, the RBF coefficient of spectral clustering, the xi of OPTICS (on a log scale between 0.01 and 0.1), and the minimum cluster size of OPTICS and HDBSCAN. Only the best draw is kept, chosen by the silhouette for Genie and spectral clustering and by the density criterion for OPTICS and HDBSCAN. K-Means and the Gaussian mixture model use 10 random restarts. For the Gaussian mixture model, imputation and scaling parameters are not tuned, because BIC values are not comparable across preprocessing variants.

Counting ‘None’ wherever offered (Sections 4.6 to 4.9; **Tables 5 and 6**), classification assembles 5 imputation families × 8 scaling options × 12 feature-selection options × 5 dimensionality-reduction options × 15 algorithms = 36,000 pipelines per run. Regression, which lacks LDA (4 dimensionality-reduction options), assembles 28,800. Survival analysis, with 4 dimensionality-reduction options, 7 feature-selection options, and 9 covariate models, assembles 10,080, or 10,082 with the two descriptive estimators added once each rather than crossed. Clustering assembles 4,590 from 5 imputation families, 6 scaling options, 17 valid feature-selection × dimensionality-reduction pairs, and 9 algorithms. Only 17 pairs are valid because dimensionality reduction is disabled after the Laplacian score. Cleaning settings (Section 4.5) are fixed for a run and are not counted as pipeline options.

From user-set target CPU and memory utilization and the detected cores and memory, the framework plans three quantities: the number of concurrent configurations, the cross-validation workers per configuration (in clustering, workers fitting hyperparameter candidates), and a linear-algebra thread cap. The product of the three is kept within the CPU budget, that is, the requested share of logical cores. The number of concurrent configurations is also kept within the memory target divided by an estimated per-configuration footprint. The plan, cores in use, and memory ceiling are reported before the run (runtime adaptation, progress, interruption, and failure handling: Section 4.15). Wall-clock runtime is recorded per configuration, and results are consolidated for the results browser (Section 4.14). A procedure report records the run configuration (exportable as text or Word), and a rebuild action regenerates the consolidated results table from the per-configuration records on disk.

## 4.11. Evaluation metrics

Supervised modules report the metrics shown in **Table 7** on the training, test, and (when supplied) external partitions. Training values are resubstitution estimates obtained after refitting (the model scored on its own training data) and serve only as a reference for overfitting. For binary classification, threshold-dependent metrics use by default the decision threshold that maximizes Youden's J statistic (sensitivity+specificity−1) on out-of-fold training predictions (Section 4.2); this threshold is fixed and applied unchanged to the test and external partitions. Alternatively, the threshold can be set to the training prevalence, to 0.5, or to a user-specified value. When the pipeline rebalances classes (SMOTE or class weighting), the prevalence option uses the mean out-of-fold predicted probability of the positive class. For multiclass problems, F1, precision, and recall are macro-averaged, so that each class contributes equally regardless of its size, and ROC-AUC is computed one-vs-rest and macro-averaged. When a class is absent from the evaluated partition (e.g., a small external set), recall, F1, and ROC-AUC are averaged over the classes present, and ROC-AUC is left empty for a partition containing a single class.

Regression metrics are computed on the original outcome scale. Time-dependent survival quantities use the File Selection horizons (Section 4.2), restricted to times below the maximum training follow-up (falling back to follow-up-derived horizons when none remain) and, for each evaluated partition, below that partition’s maximum follow-up. Horizons earlier than the first observed event in the training or test partition are removed, and horizons before a partition's shortest follow-up are skipped for that partition. At each horizon t, predicted risk is $1-\hat{S}(t)$, and three calibration measures are computed. Mean calibration (observed/expected ratio) is the Kaplan-Meier incidence divided by the mean predicted risk (ideal 1). The calibration slope is the Cox coefficient on the complementary log-log of predicted risk (ideal 1). The integrated calibration index (ICI) is the mean absolute difference between predicted risk and risk recalibrated by a Cox model with restricted cubic splines (ideal 0). These values are reported per horizon and also averaged over horizons, in the results table and in comparison charts. For Uno concordance, time-dependent AUC, and the integrated Brier score, inverse-probability-of-censoring weights are estimated on the training partition and applied to the evaluated partition, with subjects followed beyond the maximum training follow-up censored at that time. Because ground truth is usually unavailable, each clustering configuration is evaluated with the internal validity indices of **Table 7**, together with summaries of cluster count, cluster sizes, and noise (hyperparameter selection: Section 4.10). As internal indices encode different notions of cluster structure, no overall best configuration is suggested, and the final choice is left to the analyst. When benchmark labels are supplied, agreement with them is also reported, as a reference, through the adjusted Rand index, normalized mutual information, and Fowlkes-Mallows index.

Percentile-bootstrap 95% confidence intervals can optionally be computed in the supervised modules. The evaluated partition is resampled with replacement and the metrics are recomputed from the stored predictions, without refitting the model (1,000 resamples by default, at least 100). The intervals are reported next to the point estimates in the results table and shown as error bars in the comparison charts.

**Table 7 | Evaluation metrics computed by each QuadML module.** Supervised metrics are computed on the training, test and, when supplied, external partitions, and clustering indices on the full dataset. In multiclass classification, precision, recall, F1 score, ROC-AUC and average precision are macro-averaged unless stated otherwise. AFT, accelerated failure time; AIC, Akaike information criterion; ARI, adjusted Rand index; AUC, area under the curve; BIC, Bayesian information criterion; DBCV, density-based clustering validation; DISCO, internal validity index for density-based clustering; ICI, integrated calibration index; IPCW, inverse-probability-of-censoring weighting; MAE, mean absolute error; MAPE, mean absolute percentage error; MSE, mean squared error; MSLE, mean squared logarithmic error; NMI, normalized mutual information; NPV, negative predictive value; RMSE, root mean squared error; RMSLE, root mean squared logarithmic error; ROC-AUC, area under the receiver operating characteristic curve; sMAPE, symmetric MAPE.

| Module | Aspect | Metrics |
| --- | --- | --- |
| **Classification** | Threshold-based performance[a] | Accuracy, balanced accuracy, precision, recall (sensitivity), specificity[†], NPV[†], F1 score, Matthews correlation coefficient, Cohen’s kappa |
| | Discrimination | ROC-AUC (one-vs-rest per class and macro-averaged, plus one-vs-one and micro-averaged variants[‡]), average precision[‡] |
| | Overall performance and calibration | Log loss, Brier score (mean of one-vs-rest scores[‡]), expected calibration error (top-label confidence[‡]) |
| | Clinical utility | Decision curve (net benefit)[†] |
| **Regression** | Error | MSE, RMSE, MAE, median absolute error, maximum error, MAPE (excluding near-zero targets) and sMAPE in percent, MSLE and RMSLE (non-negative targets and predictions only), mean residual (bias, predicted minus observed) |
| | Explained variance and agreement | $R^2$, adjusted $R^2$, explained variance, Pearson and Spearman correlation, Lin’s concordance correlation coefficient |
| **Survival** | Discrimination | Harrell’s and Uno’s concordance indices, time-dependent AUC with IPCW |
| | Overall performance and calibration[b] | Integrated Brier score, mean calibration (observed/expected), calibration slope, ICI |
| | Clinical utility | Decision curve (net benefit) at a chosen time horizon |
| | Model fit[c] | AIC and BIC (Cox and AFT models, partial likelihood for Cox), likelihood-ratio test against the null model and Schoenfeld global test of proportional hazards (Cox), out-of-bag concordance (random survival forest) |
| | Descriptive | Number of subjects, events and censored; median survival, cumulative hazard, and train-versus-test log-rank, Wilcoxon and Tarone-Ware tests |
| **Clustering** | Internal validity | Silhouette coefficient, Calinski-Harabasz and Davies-Bouldin indices (non-noise points), Dunn index (non-density models), DISCO and DBCV indices |
| | Cluster description | Number and sizes of clusters, within-cluster sum of squares (K-means), AIC, BIC and log-likelihood (Gaussian mixture models), noise fraction (density-based models) |
| | External validity[c] | ARI, NMI, Fowlkes-Mallows index |

[†]Binary classification only. [‡]Multiclass classification only. [a] Binary classification: computed at a binary decision threshold derived from the training data (Youden’s J by default). Multiclass: the class with the highest predicted probability. [b] Not available for the survival support vector machine, which predicts a risk score but no survival function. [c] Training partition only. [d] Only when a benchmark label is supplied.

## 4.12. Interpretability and explainability

### 4.12.1. Shared machinery

Explanations are computed within an interpretability session on the exported, fully fitted pipeline of the selected configuration (Section 4.14), not a refitted copy: the user selects a configuration, loads its serialized estimator and the training- and test-feature tables saved by the search, then chooses the partition to explain (training, test, or an optional external hold-out). SHAP (Shapley additive explanations), Kernel SHAP, LIME (local interpretable model-agnostic explanations), and SurvSHAP(t) explainers are prepared once, after which views render without recomputation, while other methods run on demand within the same session. Data are aligned to the pipeline's input schema by restoring the training column order and names (Section 4.10). Training, test, or external feature tables whose columns differ are rejected unless the user enables auto-alignment to their common columns (Section 4.15). The aligned data are passed through the fitted imputation, scaling, feature-selection, and (when used) dimensionality-reduction steps. Attributions therefore refer to the final estimator's inputs, not raw spreadsheet columns. These inputs are the selected features or, with dimensionality reduction, derived components (Section 4.8), labeled PC1, IC1, KPC1, or LD1 (Section 4.8.2). Methods are offered only for model classes for which they are defined (none for the covariate-free Kaplan-Meier and Nelson-Aalen estimators; further restrictions in Sections 4.12.2–4.12.3). Each view can carry a rule-based written reading (as in the plot analyzer, Section 4.13.1) stating what the plot shows, how to read it, whether the pattern is informative, what evidence the run provides, and which view to inspect next. The reading is exported (plain text, Markdown, PDF, or Word) with the figure (PNG, PDF, or SVG), and a reference panel describes each method and its interpretive limits. Clustering has no interpretability stage, as it has no target against which feature contributions could be defined. Clusters are instead characterized descriptively by the visualization workspace's cluster-profile and per-feature views (Section 4.13.5).

### 4.12.2. Classification and regression

Six methods are available. **(i)** SHAP uses the model-agnostic shap explainer, with the algorithm selected automatically and a 30-instance training background. It explains the predicted probability of a chosen class in classification (user-selectable for multiclass targets) or the predicted value in regression. It offers five global views (beeswarm, mean-absolute bar, per-instance heat map, violin, decision), three local views (waterfall, force, decision), and a dependence plot. **(ii)** Kernel SHAP, a costlier alternative (50-instance background, 400 coalition samples per instance), offers summary, bar, heat map, waterfall, force, and dependence views. **(iii)** LIME gives per-instance surrogate explanations (chart and signed table) and a global ranking by mean absolute local weight over the first ten instances of the partition, averaged over the explanations that include each feature. **(iv)** Permutation importance averages the performance decrease over five random shuffles per feature, on the training (default), test, or external partition. In classification, it is scored by the accuracy of the estimator's default class predictions, not the tuned decision threshold; in regression, by a user-selected $R^2$ (default), MAE, RMSE, MSE, or median absolute error. **(v)** Partial dependence (single-feature curves, two-feature interaction surfaces, multi-panel grid) and **(vi)** individual conditional expectation (single-feature curves) are restricted to binary targets in classification (**Supplementary Table S1**).

### 4.12.3. Survival analysis

Permutation importance, partial dependence, and individual conditional expectation are retained. SHAP, Kernel SHAP, and LIME are replaced by SurvSHAP(t) and SurvLIME, and coefficient views are added for Cox and AFT models. SurvSHAP(t) and SurvLIME both attribute the predicted survival function $S(t)$, not a scalar risk score, and are therefore not offered for the survival support vector machine, which yields only a risk ranking. SurvSHAP(t) is computed by Kernel SHAP for all instances of the partition or a random sample (100 by default), against a 100-instance training background (50 for RSF and Extra Survival Trees models). It uses all coalitions when the features are few and otherwise samples 10 coalitions per feature (at most 300) per instance, so attributions for larger feature sets are sampling approximations. Results are shown either in continuous time, as per-instance attribution curves for up to eight features with the largest absolute attribution integrated over follow-up, or at the evaluation horizons (Section 4.2). The horizon views comprise per-horizon global summaries, a global summary of time-weighted (trapezoidal) average attributions across the horizon span, a leading-feature profile across horizons, a heat map of mean absolute attribution by horizon, per-horizon local waterfalls, and a dependence plot of time-weighted averages, colored by default by the most strongly interacting feature. SurvLIME, a survival adaptation of LIME, explains an individual predicted cumulative hazard function with a locally weighted Cox surrogate fitted to perturbed neighbors (baseline cumulative hazard: the training Nelson-Aalen estimate), reported as a coefficient bar chart and table. Cox and AFT coefficients are reported as hazard ratios or acceleration factors (time ratios) per unit of the preprocessed covariates (e.g., per standard deviation after standardization), in a table, a signed bar chart, and a hazard-ratio or acceleration-factor forest plot with 95% confidence intervals. Permutation importance uses the decrease in Harrell's concordance index of the risk score (Section 4.11). Partial dependence and individual conditional expectation use the risk score, as in the other modules, or $1-S(t)$ at a chosen horizon, which expresses covariate effects on the absolute probability scale rather than the model-specific risk-score scale.

## 4.13. Visualization

### 4.13.1. The visualization workspace

Each module's workspace offers four kinds of views. Cross-pipeline metric charts summarize every configuration, so the effect of each preprocessing or model choice can be read directly. Survival analysis has no such charts and instead compares selected configurations on shared axes or side by side. Per-pipeline diagnostics show a single configuration. Overlays place selected configurations on shared axes or side by side (clustering: side by side only), the form usually wanted for publication. Finally, a plot analyzer interprets the figure. Supervised views show the training, test, or external partition (when supplied; Section 4.10), singly or in any combination, so that optimism (the training–held-out gap) and transportability can be read in one frame.

Figures follow a publication style with abbreviation-aware labels and are saved with cached plot data for regeneration and comparison without retraining (Section 4.14). Files written during the run have a white background, whereas on-screen figures and figure-window exports follow the light or dark interface theme. Font size, color scheme (palette, or custom colors per partition or configuration), line style, metric-chart style (bar, lollipop, dot, step, or horizontal bar), legend position, value labels, bootstrap confidence-interval whiskers (when computed), and, for grouped charts, configurations per page and their ordering can be set uniformly in the figure window to suit a journal or presentation.

The plot analyzer reports the configuration's metrics relevant to the figure and, in the supervised modules, compares partitions. It then issues a rule-based, advisory verdict on whether to carry the configuration forward: keep, cautious keep, retune the decision threshold (binary classification only), try another pipeline, or reject. The verdict comes with the quantitative reasons behind it, up to five next steps, and the configuration's rank among its peers in the results table. The figure and its analysis are exported together. The verdict is scored on the held-out partition shown (test, otherwise external). When only the training partition is shown, it is labeled as based on resubstitution metrics and capped at cautious keep. Because they draw on held-out metrics and peer rank, verdicts are subject to the selection effect, should not replace pre-specified selection criteria, and leave the final choice to the analyst. Plain-language reference panels explain metrics and plots, and the feature-selection and dimensionality-reduction step (Section 4.8) offers a task-specific decision guide matching methods to data characteristics such as the number of features, linearity, interpretability needs, and computational budget.

#### 4.13.2. Classification

Cross-pipeline bar charts and heat maps can cross any two pipeline axes (cleaning, imputation, scaling, feature selection, dimensionality reduction, and model). They cover ten **Table 7** metrics, eight of which apply to any one target: accuracy, ROC-AUC with its one-vs-one and micro-averaged multiclass variants, Matthews correlation coefficient (MCC), F1, recall (sensitivity), precision, and, for binary targets only, specificity and negative predictive value. The cross-pipeline view also offers a grouped all-metrics comparison for one partition at a time and an all-metrics heat map, both excluding MCC, whose range differs from the other metrics. Per-pipeline views comprise confusion-matrix, ROC, precision-recall, class-probability, calibration (with Wilson-score 95% intervals per bin and an optional locally weighted scatterplot smoothing [LOWESS] curve), and label-distribution plots, plus cumulative gains/lift and decision curves for binary targets. Multiclass targets use one-vs-rest ROC and class-probability (chosen class) views, and the precision-recall curve is not offered. For selected configurations, ROC, precision-recall, calibration, and decision curves (precision-recall and decision curves for binary targets) and metric charts can be overlaid for one partition at a time, and these curves, confusion matrices, and metric charts can also be shown side by side.

#### 4.13.3. Regression

The cross-pipeline view covers fifteen of the sixteen Table 7 measures (MSE is represented by RMSE) with bar charts and heat maps of one measure or of all measures. The same measures can also be compared for an explicitly selected set of configurations. Per-pipeline residual-versus-predicted, residual-histogram, residual quantile-quantile, absolute-error-distribution, true-versus-predicted, scale-location, and residual-versus-feature plots are annotated with statistics such as the residual mean and standard deviation and the D'Agostino-Pearson normality-test p-value.

#### 4.13.4. Survival analysis

For the descriptive estimators, Kaplan-Meier and Nelson-Aalen curves are drawn for any partition or combination of partitions with pointwise confidence bands (Kaplan-Meier curves with a table of numbers at risk, censored, and with events at the displayed time points), and median survival is reported. Covariate models instead offer Kaplan-Meier curves for low- and high-risk groups split at the training median predicted risk, risk-score distributions, predicted risk at a chosen horizon against observed duration, a right-censoring timeline, time-dependent AUC curves, and concordance summaries. Calibration plots and decision curves are drawn at a chosen horizon, the calibration plots showing Kaplan-Meier observed against predicted incidence in risk-quantile bins (ten by default), with a Cox restricted-cubic-spline smooth. AFT models add quantile-quantile, probability-probability, and accelerated-timeline diagnostics. Views that need predicted survival curves (risk groups, risk distributions, risk against duration, calibration, and decision curves) are not available for the survival support vector machine. Configurations can be compared on Harrell and Uno concordance (separately and combined), mean and time-resolved AUC, integrated Brier score, the three calibration measures (averaged over horizons or at one horizon, and against horizon), calibration plots, decision curves, risk against duration, and the AFT diagnostics, overlaid in one plot or, for most, side by side.

#### 4.13.5. Clustering

The views include silhouette plots, cluster-size charts, and a cluster-profile heat map showing, for each cluster and feature, how far the cluster mean lies from the overall mean in standard deviations. The features that best separate the clusters, ranked by the proportion of their variance explained by cluster membership, are displayed in parallel-coordinate plots (up to six features) and in per-feature box or violin plots (up to eight). Scatter plots can show any pair of features used for clustering or, after dimensionality reduction, any pair of components. For a two-dimensional overview, t-distributed stochastic neighbor embedding (t-SNE) and uniform manifold approximation and projection (UMAP) embeddings are computed on up to 1,500 sampled records, for display only. A volcano plot compares one cluster with the rest, with another cluster, or with a chosen set of clusters, feature by feature, plotting

Cohen's d against Benjamini-Hochberg-adjusted Mann-Whitney U p-values. Because the clusters were derived from the same data, it is descriptive only. Finally, a sample-clustered heat map shows the standardized values of up to 1,000 features (those that best separate the clusters when there are more) for up to 500 records (150 for agglomerative clustering), with features ordered by average-linkage clustering.

Family-specific plots appear only where defined. For the six methods with a pre-specified number of clusters (all but the density-based ones), elbow, Calinski-Harabasz, and Davies-Bouldin curves are drawn against cluster number by refitting the configuration's own algorithm, by default over 2–10 clusters, widened to include the selected number. Agglomerative clustering, but not Genie, adds a truncated dendrogram of up to 150 sampled points, cut at the selected number of clusters. The density-based methods add silhouette and noise fraction against the density parameter and a core/border/noise decomposition drawn in the clustering space. DBSCAN and OPTICS also add a k-distance curve with the noise points marked, OPTICS a reachability plot, and HDBSCAN its condensed cluster tree with the selected clusters circled. The Gaussian mixture model adds Bayesian and Akaike information criteria. Two or more configurations can be compared side by side (one panel each) for most plots. Silhouette, Calinski-Harabasz, and Davies-Bouldin indices are also compared in cross-pipeline charts. Each per-pipeline window also supports exploration. The number of clusters, or the density parameter for density-based methods, can be changed and the views redrawn by refitting only the clustering step on the stored transformed data, and t-SNE and UMAP embeddings can be redrawn at other perplexity or neighborhood sizes. The resulting assignments can be exported, but these exploratory views do not change the reported metrics.

## 4.14. Results management, model export, and reproducibility

Each executed supervised pipeline writes a self-contained artifact set: the fitted pipeline (pickle/joblib), a JSON record of its configuration and per-partition metrics, and per-partition tables of the imputed, selected input features with the observed outcome, reloaded for interpretation (Section 4.12). The set also includes cached plot data for regenerating figures (Section 4.13) and, for Cox and AFT models, human-readable JSON coefficient exports. Best hyperparameters, the cross-validated score with its fold-to-fold standard deviation, the number of candidates each configuration evaluated, and the number of features retained by feature selection are recorded in the consolidated results table, and the selected features are are saved in the per-partition selected-features files. Split, cross-validation, and search settings are recorded in a run-level configuration record, including the search-budget profile, the number of random draws, the number of input features, and the hyperparameter spaces actually searched. Clustering pipelines export cluster assignments, transformed features, and cluster profiles rather than a fitted pipeline.

The results table (one CSV file per run) feeds an interactive browser for filtering by pipeline component (all but dimensionality reduction), sorting and ranking by metric, inspecting per-partition metrics, best hyperparameters, and metric explanations, and selecting champion pipelines for visualization and interpretation. Because artifacts are plain files named deterministically after their configuration's components, they can be reloaded in later sessions, shared, or processed with external scripts. Serialized pipelines reload only with compatible library versions (Section 4.16) and, like any pickle file, should be loaded only from trusted sources, since unpickling can execute arbitrary code. With the fixed random seed (Section 4.1) and the procedure report (Section 4.10), these records allow a run to be audited and repeated with the same data, settings, and software version, within the determinism limits of Section 4.1.

## 4.15. Execution, resource governance, and fault tolerance

Because they decide whether a run completes and whether partial results survive an interruption, and hence whether an analysis can be reproduced, execution decisions are documented here. The interface handles only presentation and configuration. Each search runs as a separate child process, so stopping terminates it immediately and completely (without waiting for a worker to notice a flag), and a crash in numerical code cannot take the interface down. The child drives a pool of headless workers (no window, Qt offscreen, non-interactive figure backend) sized to the concurrency budget. In packaged builds, workers relaunch the application executable in a worker role over an authenticated local connection, and a lightweight worker executable that never loads the graphical toolkit serves the joblib/loky fallback backend. Source installations use a joblib/loky process pool. Explanation preparation and the loading of models and data for interpretation run on background threads, and a psutil-based sampler thread feeds the live CPU and memory display, keeping the interface responsive. Permutation importance and partial dependence, however, are computed on the interface thread when first drawn (restyling reuses cached results), so on large datasets the interface can be unresponsive until they finish.

An adaptive controller governs resource use within the CPU and memory budget (Section 4.10): before each wave of configurations, it samples utilization and, treating processor and memory pressure independently, changes the numbers of concurrent configurations and cross-validation workers one step at a time. Load is reduced at the first critical-pressure sample and increased only after three consecutive low-pressure samples, with separate cooldowns for decreases and increases to prevent oscillation. Once processor use stays below 92% of the CPU budget for three consecutive samples without critical memory pressure, concurrent configurations jump to the largest number the CPU and memory budgets allow, while each keeps at least two cross-validation workers. On macOS, the thresholds are more conservative (85% of the CPU budget and four consecutive low-pressure samples). If a worker is nonetheless lost to memory exhaustion, the failure is detected, and the run stops with a plain-language report suggesting fewer simultaneous configurations. Completed configurations are retained.

Configurations run independently: an exception in one is recorded, with its cause, in a table of failed configurations. Deterministic failures shared by several configurations, such as Boruta confirming no feature, are recorded once and reused rather than recomputed for each configuration. The run is aborted only if more than 85% fail (the same threshold in all four modules), which usually indicates an input-data problem. It then stops once all configurations have been attempted, with an error pointing to that table. As soon as it finishes, each configuration writes its metrics atomically to its own record, via a temporary file that replaces the target only once fully written. The results table is assembled from these records, so all completed work survives interruption by the user, a crash, or a power loss. After a stop or a failed search, the results table is written automatically from the finished configurations and marked as partial, and it can also be rebuilt from disk with the rebuild action (Section 4.10). Known algorithm failure modes are handled locally rather than surfaced as library tracebacks.

The interface likewise preserves state and reports progress. Each analysis mode keeps its own session configuration, so switching tasks or navigating backward never silently discards settings, and steps can be visited in any order from the sidebar, with required inputs (input file, output directory, and split settings) validated when the search is started. The interface (when started through the application entry point), the search controller, and the workers of packaged builds each write a rotating log file (10 MB, ten files kept per process), tagged with the run ID. Interface and search-controller logging is enabled in all builds, not only packaged releases, and the search controller's log for the active run is also copied into that run's output folder, together with the location of the other process logs. Destructive or expensive actions must be invoked explicitly. For example, aligning mismatched feature schemas for interpretation is an option labeled unsafe and off by default.

### 4.16. Dependencies, versioning, and availability

All descriptions and counts refer to QuadML version 1.0. Its archived release (the version of record), source code (CC BY-NC 4.0), documentation, and packaged executables are given under Code availability. Beyond the modeling libraries of Section 4.9, methods and software implemented in QuadML, with references, are listed in **Supplementary Section S2**. Dependency versions are pinned in the repository's requirements file, which defines the version 1.0 environment, and a pytest unit-test suite covers components such as metrics, encoding, pipeline assembly, search grids, and bootstrap intervals. Each run also records its own environment in its run configuration file: the QuadML version, the git commit hash (source installations only), Python version, operating system, and the installed version of every package, so that a pickled pipeline's environment can be reproduced later.

## 4.17. Benchmark design

QuadML was evaluated on all four tasks (classification, regression, survival analysis and clustering) using 100 open access datasets, 25 per task. The datasets were chosen to span a wide range of sizes, in both the number of samples and the number of features. We favored datasets well known in the ML and statistics communities, giving priority to biomedical applications. The datasets are listed by task in Supplementary Tables S2 to S6. They were obtained mainly from the UCI Machine Learning Repository, OpenML, R and Python libraries, the Benchmark Suite for Clustering Algorithms, and GitHub repositories accompanying published studies. The download links, or the DOIs where available, are reported in **Supplementary Table S6**. Before the analysis, each dataset underwent a minimal cleaning, described in Section S4 of the Supplementary Material. Each supervised dataset was then split into a training set (80%) and an external test set (20%), stratified by class in classification and by event status in survival analysis, except for the five datasets noted in Section S4 of the Supplementary Material (split by patient or subject, or kept with their published partitions). Clustering datasets were used without a split.

All datasets were analyzed with the same QuadML configuration, unless stated otherwise. Rows and columns with more than 50% missing values were removed, and the remaining missing values were imputed with the median. In the supervised tasks, features were standardized to zero mean and unit variance. In clustering, features were kept on their original scale, except in Wine and Statlog Image Segmentation, whose features are measured in very different units and were therefore standardized. In classification and regression, features were selected with Boruta. No feature selection was applied in survival analysis, given the small number of features of most datasets. The two survival datasets with far more features than samples (DLBCL and CHOP) were instead reduced to five principal components with PCA. In clustering, the 18 datasets with two features were clustered in their original space, while the 7 datasets with more than two features were first projected onto at most ten components with RBF kernel PCA. The analysis used a subset of the models available in QuadML.

In the supervised tasks, each model was trained on the training set and evaluated on the 20% test set, supplied to QuadML as the external file, without further internal splits. Hyperparameters were tuned by random search with 100 iterations (the "Balanced" search budget) and 5-fold cross-validation on the training set (stratified by class in classification and by event status in survival analysis). In clustering, the number of clusters was set to that of the reference partition for the models that require it. The remaining hyperparameters were tuned with the "Balanced" search budget of the clustering module (Section 4.10), and the best configuration was selected with internal validity indices only, the reference partition being used solely for evaluation. Bootstrap confidence intervals (1,000 resamples) were computed only for the two datasets used for the detailed reports (Glioma Grading and FLCHAIN). Class imbalance handling was disabled for all classification datasets.

All benchmarks were run on a Linux workstation (Ubuntu 22.04) with an Intel Core i9-12900K processor (16 cores, 24 threads, up to 5.2 GHz) and 64 GB of RAM, using the CPU only. QuadML was allowed to use 90% of the CPU and memory, corresponding to 22 of the 24 threads. The computation time of each model was recorded as the wall-clock time of its whole pipeline, from preprocessing to the evaluation on the test set, excluding feature selection, the computation of bootstrap confidence intervals and, in clustering, the t-SNE and UMAP embeddings prepared for display.

## Funding

None.

## Competing interests

The authors declare no relevant competing interests.

## Ethics approval

No animal experiments were performed, and no new human-participant data were collected. Only previously published, de-identified, open-access data were used to develop, test, and document the software (cited in the manuscript; see Data availability); as these were collected under the source studies' own ethical approvals and informed-consent procedures, no additional ethical approval was required.

## Data availability

All analyses used open-access public datasets; no new or restricted data were generated. Each dataset is listed, with its source and download link, in Supplementary Tables S2–S6 (sources in Supplementary Section S4).

## Code availability

QuadML version 1.0 is freely available for non-commercial use under the Creative Commons Attribution-NonCommercial 4.0 International (CC BY-NC 4.0) license, as packaged executables for Windows and macOS and a source installation for Linux from the AI-CVM website (https://ai-cvm.org/quadml/). The source code is available at https://github.com/AI-in-Cardiovascular-Medicine/QuadML. Documentation with worked examples is provided on the website and on Read the Docs (https://ai-in-cardiovascular-medicine.github.io/QuadML/), and training videos are available in the QuadML playlist on the AI-CVM YouTube channel (https://www.youtube.com/@AI-CVM).

## Declaration of generative AI and AI-assisted technologies

During the preparation of this work, the authors used Cursor (an AI-assisted code editor) to clean the code, and Claude (Anthropic) and Grammarly for grammar improvement of the manuscript only. After using these tools, the authors reviewed and edited the output as needed and take full responsibility for the content of the software and the publication.

## Author Contribution Declaration

H.M. and I.S. conceived and designed the study. H.M. led the software development and implementation, with contributions from G.B. and P.M.K. H.M., G.B., P.M.K., C.B., A.H.G., and I.S. designed and implemented the analysis pipeline and performed validation. A.H.G., C.G., and I.S. supervised the work. All authors reviewed, edited, and approved the final manuscript.

# References

1. Aguilar-Bejarano, E. et al. Helix 1.0: An open-source framework for reproducible and interpretable machine learning on tabular scientific data. Patterns **7**, 101536 (2026).
2. Tomic, A. et al. SIMON: Open-Source Knowledge Discovery Platform. Patterns **2**, 100178 (2021).
3. Wang, H. et al. Scientific discovery in the age of artificial intelligence. Nature **620**, 47–60 (2023).
4. Sarker, I. H. Machine Learning: Algorithms, Real-World Applications and Research Directions. SN Comput. Sci. **2**, 160 (2021).
5. Jordan, M. I. & Mitchell, T. M. Machine learning: Trends, perspectives, and prospects. Science **349**, 255–260 (2015).
6. Urbanowicz, R., Zhang, R., Cui, Y. & Suri, P. STREAMLINE: A Simple, Transparent, End-To-End Automated Machine Learning Pipeline Facilitating Data Analysis and Algorithm Comparison. in Genetic Programming Theory and Practice XIX (eds Trujillo, L., Winkler, S. M., Silva, S. & Banzhaf, W.) 201–231 (Springer Nature Singapore, Singapore, 2023). doi:10.1007/978-981-19-8460-0_9.
7. Hastie, T., Tibshirani, R. & Friedman, J. The Elements of Statistical Learning. (Springer, New York, NY, 2009). doi:10.1007/978-0-387-84858-7.
8. Samuel, S., Löffler, F. & König-Ries, B. Machine Learning Pipelines: Provenance, Reproducibility and FAIR Data Principles. in Provenance and Annotation of Data and Processes (eds Glavic, B., Braganholo, V. & Koop, D.) vol. 12839 226–230 (Springer International Publishing, Cham, 2021).
9. Kapoor, S. & Narayanan, A. Leakage and the reproducibility crisis in machine-learning-based science. Patterns **4**, 100804 (2023).
10. Sounderajah, V. et al. Developing a reporting guideline for artificial intelligence-centred diagnostic test accuracy studies: the STARD-AI protocol. BMJ Open **11**, e047709 (2021).
11. Lekadir, K. et al. FUTURE-AI: international consensus guideline for trustworthy and deployable artificial intelligence in healthcare. BMJ **388**, e081554 (2025).
12. Tejani, A. S. et al. Checklist for Artificial Intelligence in Medical Imaging (CLAIM): 2024 Update. Radiology: Artificial Intelligence **6**, e240300 (2024).
13. Collins, G. S. et al. TRIPOD+AI statement: updated guidance for reporting clinical prediction models that use regression or machine learning methods. BMJ **385**, e078378 (2024).
14. Pedregosa, F. et al. Scikit-learn: Machine Learning in Python. J. Mach. Learn. Res. **12**, 2825–2830 (2011).
15. Kuhn, M. Building Predictive Models in R Using the **caret** Package. J. Stat. Soft. **28**, 1–26 (2008).
16. Lang, M. et al. mlr3: A modern object-oriented machine learning framework in R. JOSS **4**, 1903 (2019).
17. Hall, M. et al. The WEKA data mining software: an update. SIGKDD Explor. Newsl. **11**, 10–18 (2009).
18. Demšar, J. et al. Orange: data mining toolbox in python. J. Mach. Learn. Res. **14**, 2349–2353 (2013).
19. Berthold, M. R. et al. KNIME - the Konstanz information miner: version 2.0 and beyond. SIGKDD Explor. Newsl. **11**, 26–31 (2009).
20. Akshay, A. et al. Machine Learning Made Easy (MLme): a comprehensive toolkit for machine learning–driven data analysis. GigaScience **13**, giad111 (2024).
21. Poldrack, R. A., Huckins, G. & Varoquaux, G. Establishment of Best Practices for Evidence for Prediction: A Review. JAMA Psychiatry **77**, 534–540 (2020).
22. Pineau, J. et al. Improving reproducibility in machine learning research (a report from the NeurIPS 2019 reproducibility program). J. Mach. Learn. Res. **22**, 1–20 (2021).
23. Salmanpour, M., Oveisi, M., Shiri, I. & Rahmim, A. Radiuma: A Unified Zero-Code Executable Graphical Workflow Generator for Reproducible and Shareable Medical Image Analysis and Machine Learning. Preprint at https://doi.org/10.48550/arXiv.2605.24201 (2026).
24. Haibe-Kains, B. et al. Transparency and reproducibility in artificial intelligence. Nature **586**, E14–E16 (2020).
25. Ince, D. C., Hatton, L. & Graham-Cumming, J. The case for open computer programs. Nature **482**, 485–488 (2012).

26. Barnes, N. Publish your computer code: it is good enough. Nature **467**, 753 (2010).
27. Price, W. N. & Cohen, I. G. Privacy in the age of medical big data. Nat Med **25**, 37–43 (2019).
28. Louis, D. N. et al. The 2021 WHO Classification of Tumors of the Central Nervous System: a summary. Neuro Oncol **23**, 1231–1251 (2021).
29. Tasci, E., Zhuge, Y., Kaur, H., Camphausen, K. & Krauze, A. V. Hierarchical Voting-Based Feature Selection and Ensemble Learning Model Scheme for Glioma Grading with Clinical and Molecular Characteristics. International Journal of Molecular Sciences **23**, 14155 (2022).
30. Batista, G. E. A. P. A., Prati, R. C. & Monard, M. C. A study of the behavior of several methods for balancing machine learning training data. SIGKDD Explor. Newsl. **6**, 20–29 (2004).
31. Fan, Y., Lu, X. & Sun, G. IHCP: interpretable hepatitis C prediction system based on black-box machine learning models. BMC Bioinformatics **24**, 333 (2023).
32. Qin, J. et al. A Machine Learning Methodology for Diagnosing Chronic Kidney Disease. IEEE Access **8**, 20991–21002 (2020).
33. Wolberg, W. H., Street, W. N., Heisey, D. M. & Mangasarian, O. L. Computer-derived nuclear features distinguish malignant from benign breast cytology. Human Pathology **26**, 792–796 (1995).
34. Liu, D. et al. Augmenting small tabular health data for training prognostic ensemble machine learning models using generative models. BMC Med Inform Decis Mak **25**, 435 (2025).
35. Yu, Y.-C., Zhang, W., O’Gara, D., Li, J.-S. & Chang, S.-H. A moment kernel machine for clinical data mining to inform medical decision making. Sci Rep **13**, 10459 (2023).
36. Fischer, S. F., Feurer, M. & Bischl, B. OpenML-CTR23 – A curated tabular regression benchmarking suite. in AutoML Conference 2023 (Workshop) (2023).
37. Katzman, J. L. et al. DeepSurv: personalized treatment recommender system using a Cox proportional hazards deep neural network. BMC Med Res Methodol **18**, 24 (2018).
38. Kvamme, H., Borgan, Ø. & Scheel, I. Time-to-Event Prediction with Neural Networks and Cox Regression. Journal of Machine Learning Research **20**, 1–30 (2019).
39. Gagolewski, M. A framework for benchmarking clustering algorithms. SoftwareX **20**, 101270 (2022).
40. Gagolewski, M. genieclust: Fast and robust hierarchical clustering. SoftwareX **15**, 100722 (2021).
41. RapidMiner: Data Mining Use Cases and Business Analytics Applications. (Chapman and Hall/CRC, 2016). doi:10.1201/b16023.
42. Perry, N., Srivastava, M., Kumar, D. & Boneh, D. Do Users Write More Insecure Code with AI Assistants? in Proceedings of the 2023 ACM SIGSAC Conference on Computer and Communications Security 2785–2799 (Association for Computing Machinery, New York, NY, USA, 2023). doi:10.1145/3576915.3623157.
43. Sun, X., Ståhl, D., Sandahl, K. & Kessler, C. Quality assurance of LLM-generated code: Addressing non-functional quality characteristics. J. Syst. Softw. **238**, (2026).
44. Liu, Y. et al. Refining ChatGPT-Generated Code: Characterizing and Mitigating Code Quality Issues. ACM Trans. Softw. Eng. Methodol. **33**, 1–26 (2024).
45. Karmaker (“Santu”), S. K. et al. AutoML to Date and Beyond: Challenges and Opportunities. ACM Comput. Surv. **54**, 175:1-175:36 (2021).
46. He, X., Zhao, K. & Chu, X. AutoML: A survey of the state-of-the-art. Knowledge-Based Systems **212**, 106622 (2021).
47. Feurer, M. et al. Efficient and Robust Automated Machine Learning. in Advances in Neural Information Processing Systems vol. 28 (Curran Associates, Inc., 2015).
48. Olson, R. S., Bartley, N., Urbanowicz, R. J. & Moore, J. H. Evaluation of a Tree-based Pipeline Optimization Tool for Automating Data Science. in Proceedings of the Genetic and Evolutionary Computation Conference 2016 485–492 (ACM, Denver Colorado USA, 2016). doi:10.1145/2908812.2908918.
49. Imrie, F., Cebere, B., McKinney, E. F. & Schaar, M. van der. AutoPrognosis 2.0: Democratizing diagnostic and prognostic modeling in healthcare with automated machine learning. PLOS Digital Health **2**, e0000276 (2023).
50. He, X., Cai, D. & Niyogi, P. Laplacian score for feature selection. in Proceedings of the 19th International Conference on Neural Information Processing Systems 507–514 (MIT Press, Cambridge, MA, USA, 2005).

51. Chen, T. & Guestrin, C. XGBoost: A Scalable Tree Boosting System. in Proceedings of the 22nd ACM SIGKDD International Conference on Knowledge Discovery and Data Mining 785–794 (ACM, San Francisco California USA, 2016). doi:10.1145/2939672.2939785.
52. Davidson-Pilon, C. lifelines: survival analysis in Python. JOSS **4**, 1317 (2019).
53. Pölsterl, S. scikit-survival: a library for time-to-event analysis built on top of scikit-learn. J. Mach. Learn. Res. **21**, 1–6 (2020).
54. Kvamme, H., Borgan, Ø. & Scheel, I. Time-to-Event Prediction with Neural Networks and Cox Regression. Journal of Machine Learning Research **20**, 1–30 (2019).
55. Schubert, E., Sander, J., Ester, M., Kriegel, H. P. & Xu, X. DBSCAN Revisited, Revisited: Why and How You Should (Still) Use DBSCAN. ACM Trans. Database Syst. **42**, 1–21 (2017).
56. Beer, A. et al. Internal evaluation of density-based clusterings with noise. in International Conference on Learning Representations (2026). doi:10.48550/arXiv.2503.00127.

## Supplementary Materials for

# QuadML: A General-Purpose, Open-Source Executable Machine Learning Framework for Tabular Data

Hamed Mirzakhani[1,2], Giovanni Baj[1,2], Pooya Mohammadi Kazaj[1,2,3], Chaimae Bahou[4,5], Ali Hashemi Gheinani[2,4,5,6,7], Christoph Gräni[1,2], and Isaac Shiri[1,2*]

*1- Department of Cardiology, Inselspital, Bern University Hospital, University of Bern, Bern, Switzerland*
*2- Department of Digital Medicine, University of Bern, Bern, Switzerland*
*3- Graduate School for Cellular and Biomedical Sciences, University of Bern, Bern, Switzerland*
*4- Functional Urology Research Group, Department for Biomedical Research, University of Bern, Bern, Switzerland*
*5- Functional Urology, Department of Urology, Inselspital, Bern University Hospital, University of Bern, Bern, Switzerland*
*6- Urological Diseases Research Center, Boston Children’s Hospital, Boston, MA, USA*
*7- Department of Surgery, Harvard Medical School, Boston, MA, USA*
**** Corresponding Author:*** *Isaac Shiri (isaac.shirilord@insel.ch)*

## This PDF file includes:

# S1. Analysis workflow

**Supplementary Algorithm S1.** The QuadML end-to-end analysis workflow

**Notation.**

**$D_0$, D** raw and cleaned dataset; $D_1$ and $D_2$ denote the intermediate states after quality screening and cleaning (rows = samples, columns = features).

**y** target variable(s); for survival analysis, the (duration, event) pair. Absent for clustering, where an optional benchmark label is used only for external agreement indices (Section 4.2).

**$\tau$** analysis task $\in$ {classification, regression, survival, clustering}.

**$\rho$, k** held-out test fraction and number of cross-validation (CV) splits (folds for k-fold); supervised tasks only.

**$\sigma$, $\beta$** hyperparameter search method (grid or random) and search-budget profile (fast/balanced/thorough), which together set the candidate grids and the number of random draws; $\beta$ also suggests k (Section 4.10).

**D_ext** optional external validation set (supervised tasks only).

**$\mathcal{F}$, $\mathcal{F}$s, $\mathcal{F}$f, $\mathcal{F}$d** user-enabled sets of imputation, scaling, feature-selection, and dimensionality-reduction methods (the last three may include a ‘None’ option).

**$\mathcal{M}$** user-enabled set of models (task-specific: classifiers, regressors, survival models, or clustering algorithms).

**c, P** a single pipeline configuration (impute, scale, select, reduce, model); P is the set of all enabled configurations.

**$\Pi$, $M^*$** the estimator assembled for configuration c (optional cleaning and correlation filtering, imputation, scaling, feature selection, dimensionality reduction, optional resampling, and model as sequential steps), and the tuned instance of it refitted on the training data (for clustering, fitted on D).

**S, $c^*$** results table over all configurations, ordered by a task-specific score for presentation in the supervised tasks, and the pipeline selected by the user as the champion.

**Transform** applies the fitted preprocessing steps of a pipeline to the given data. Tune performs the hyperparameter search over an entire configuration and refits the best candidate. Evaluate returns task-appropriate metrics.

**Require:** D0, task $\tau$, target y (if supervised), method sets $\mathcal{F}$, $\mathcal{F}$s, $\mathcal{F}$f, $\mathcal{F}$d, $\mathcal{M}$; and $\rho$, k, Dext, and search method $\sigma$ for supervised $\tau$; budget profile $\beta$ for all $\tau$

**Ensure:** results table S over all configurations, exported artifacts, user-selected champion $c^*$

***Phase 1 — Data preparation (applied once to the whole dataset)***

1: D1 $\leftarrow$ QUALITYSCREEN(D0) ▷ *normalize missing-value markers; drop duplicate-content, empty, constant, and index or placeholder columns (Section 4.3)*

2: D2 $\leftarrow$ CLEAN(D1) ▷ *drop user-excluded columns, duplicate rows (optional; record ID included), and empty rows*

3: D $\leftarrow$ ENCODETYPES(D2) ▷ *identify types; drop identifier columns from the features, keeping the record ID in a sidecar file; encode categoricals; protect y if present*

4: if Dext $\neq \emptyset$ then Dext $\leftarrow$ PREPARE(Dext) ▷ *same column drops as lines 1–2, duplicate and empty rows removed, encoded with the training encoder; missing target stops the run (Sections 4.3, 4.10)*

***Phase 2A — Supervised tasks (classification, regression, survival analysis)***

5: if $\tau \in$ {classification, regression, survival} then

6: (Dtrain, Dtest) $\leftarrow$ SPLIT(D, y, $\rho$) ▷ *stratified on y (classification) or the event indicator (survival); D_test = $\emptyset$ if the whole file is used for training, with D_ext as the only hold-out (Section 4.10)*

7: (D_test, D_ext) $\leftarrow$ DROPSPARSEROWS(D_test, D_ext) ▷ *rows above the missing-value threshold removed from the held-out sets (counted on the original missing values after the training-fitted column drops; Section 4.5)*

8: if $\tau$ = classification then grids $\leftarrow$ IMBALANCEPOLICY(ytrain) ▷ *class-weight candidates if the target is imbalanced (Auto mode) or handling is forced on; SMOTE whenever selected*

9: if correlation filter enabled then REPORT CORRELATIONS(Dtrain) ▷ *filtering is a step of $\Pi$, refitted within each CV fold*

10: P $\leftarrow$ $\mathcal{F}$ $\times$ $\mathcal{F}$s $\times$ $\mathcal{F}$f $\times$ $\mathcal{F}$d $\times$ $\mathcal{M}$ ; S $\leftarrow \emptyset$ ▷ *enumerate supervised configurations*

11: for each c = (impute, scale, select, reduce, model) $\in$ P in parallel do ▷ *under a CPU / RAM budget (Sections 4.10, 4.15)*

12: $\Pi \leftarrow$ PIPELINE([clean] $\rightarrow$ [corr. filter] $\rightarrow$ impute $\rightarrow$ scale $\rightarrow$ select $\rightarrow$ [reduce] $\rightarrow$ [resample] $\rightarrow$ model) ▷ *one estimator; every transform is a step inside it*

13: ($M^*$, mcv) $\leftarrow$ TUNE($\Pi$ ; Dtrain, k, $\sigma$, $\beta$) ▷ *k-fold CV (stratified except in regression); best candidate refit on D_train; all-undefined CV scores $\rightarrow$ configuration failed (classification and survival)*

14: mtrain $\leftarrow$ EVALUATE($M^*$, Dtrain, $\tau$) ; mtest $\leftarrow$ EVALUATE($M^*$, Dtest, $\tau$) ▷ *resubstitution and held-out test metrics*

15: if Dext $\neq \emptyset$ then mext $\leftarrow$ EVALUATE($M^*$, Dext, $\tau$) ▷ *external validation*

16: Persist($M^*$, c) ▷ *fitted pipeline, per-configuration metrics, selected-feature tables, plot caches (Section 4.14)*

17: S $\leftarrow$ S $\cup$ (c, mcv, mtrain, mtest, mext) ▷ *failed configurations are logged; the search continues*

18: end for

***Phase 2B — Unsupervised task (clustering; no target, no train–test split)***

19: else ($\tau$ = clustering)

20: P $\leftarrow$ $\mathcal{F}$ $\times$ $\mathcal{F}$s $\times$ $\mathcal{F}f^u$ $\times$ $\mathcal{F}d^u$ $\times$ $\mathcal{M}$ ; S $\leftarrow \emptyset$ ▷ *$\mathcal{F}f^u$ = unsupervised selectors only (variance threshold, correlation thresholding, feature agglomeration, Laplacian score); $\mathcal{F}d^u$ = PCA, ICA, kernel PCA (no projection after Laplacian score); cleaning and scaling choices likewise restricted (Sections 4.5, 4.7)*

21: for each c = (impute, scale, select, reduce, model) $\in$ P in parallel do

22: ($M^*$, labels) $\leftarrow$ TUNE(PIPELINE(impute $\rightarrow$ scale $\rightarrow$ select $\rightarrow$ reduce $\rightarrow$ model) ; D, criterion(model)) ▷ *discrete hyperparameters crossed (subsampled to $\beta$), continuous ones randomly sampled; selection by DISCO for density-based models, Bayesian information criterion (BIC) for the Gaussian mixture model (GMM), and mean rank of silhouette, Calinski-Harabasz, and Davies-Bouldin indices otherwise; each candidate fitted and scored on the same rows (no CV)*

23: X $\leftarrow$ TRANSFORM($M^*$, D) ▷ *transformed input to the clustering step; metrics computed in this space*

24: m $\leftarrow$ INTERNALMETRICS(X, labels) ▷ *internal validity and model-specific indices, plus adjusted Rand index (ARI), normalized mutual information (NMI), and Fowlkes-Mallows index when a benchmark label is supplied (Table 7)*

25: Persist(c) ▷ *assignments, transformed features, cluster profiles, cached embeddings (figures drawn later in Visualization); no fitted pipeline exported*

26: S $\leftarrow$ S $\cup$ (c, m)

27: end for

```
end if
Phase 3 — Ranking, selection, and export
S ← ORDER(S ; task-specific score)   ▷ supervised: by CV score (ROC-AUC, negative MSE, or Harrell C-index), unranked if missing; clustering: unranked
c* ← USERSELECT(S)   ▷ analyst chooses champion (not automated)
INTERPRET(c*)   ▷ post hoc attribution on the exported pipeline of c* or any other configuration (supervised tasks only; Section 4.12); not run during the search
return S, c*, exported artifacts
```

# S2. Methods and software implemented in QuadML

**Outlier detection:** Modified z-score[1], Isolation forest[2], Local outlier factor[3], DBSCAN[4], One-class support vector machine[5].

**Correlation filter:** Correlation ratio[6], Somers' D[7].

**Missing-value imputation:** k-nearest-neighbor imputation[8], Iterative imputation (MICE)[9], Bayesian ridge regression[10], Iterative random-forest imputation (MissForest)[11], SoftImpute[12,13].

**Feature scaling:** Yeo-Johnson power transformation[14].

**Feature selection:** Mutual information[15,16], Recursive feature elimination[17], Sequential forward selection[18], Sequential backward selection[19], LASSO[20], Cox-LASSO[21,22], Tree-based importance and Select-from-Model[23], Boruta[24], Laplacian score[25].

**Dimensionality reduction:** Principal component analysis[26], Independent component analysis[27], Kernel principal component analysis[28], Linear discriminant analysis[29], Feature agglomeration (Ward)[30].

**Class imbalance:** SMOTE[31].

**Classification and regression algorithms:** Logistic regression[32], Gaussian naive Bayes[33], Ridge regression[34], Lasso[20], Elastic net[35], k-nearest neighbors[36], Support vector machines[37–39], Platt scaling[40], Decision tree[41], Random forest[23], Extra trees[42], Bagging[43], AdaBoost[44,45], Gradient boosting[46], XGBoost[47], Multilayer perceptron[48,49], Stacking[50].

**Survival analysis algorithms:** Kaplan-Meier estimator[51], Nelson-Aalen estimator[52,53], Cox proportional-hazards model[54], Accelerated failure time models[55], Random survival forest[56], Extra survival trees[42,56,57], Survival gradient boosting[58], Survival support vector machine[59], DeepSurv[60].

**Clustering algorithms:** K-means[61,62], Gaussian mixture model[63], Agglomerative clustering (Ward)[30], Genie[64], BIRCH[65], Spectral clustering[66,67], DBSCAN[4], OPTICS[68], HDBSCAN[69].

**Hyperparameter search:** Random search[70].

**Classification metrics:** ROC-AUC[71], Multiclass one-vs-one ROC-AUC[72], Balanced accuracy[73], Matthews correlation coefficient[74], Cohen's kappa[75], Brier score[76], Expected calibration error[77], Wilson score interval[78], Youden's J[79], Decision curve analysis[80].

**Regression metrics:** Lin's concordance correlation coefficient[81], D'Agostino-Pearson normality test[82].

**Survival analysis metrics:** Harrell's concordance index[83], Uno's concordance index[84], Time-dependent AUC[85,86], Integrated Brier score[87], Mean calibration and calibration slope[88], Integrated calibration index[89], Decision curve analysis[80], Akaike information criterion[90], Bayesian information criterion[91], Schoenfeld test of proportional hazards[92,93], Log-rank test[94], Wilcoxon (Gehan) test[95], Tarone-Ware test[96].

**Clustering metrics:** Silhouette coefficient[97], Calinski-Harabasz index[98], Davies-Bouldin index[99], Dunn index[100], Density-based clustering validation (DBCV)[101], Density-based internal score for clusterings with noise (DISCO)[102], Bayesian information criterion[91], Adjusted Rand index[103], Normalized mutual information[104], Fowlkes-Mallows index[105].

**Confidence intervals:** Percentile bootstrap[106].

**Interpretability:** SHAP and Kernel SHAP[107], LIME[108], Permutation importance[23], Partial dependence plots (PDP)[46], Individual conditional expectation (ICE)[109], SurvSHAP(t)[110], SurvLIME[111].

**Visualization:** t-SNE[112], UMAP[113], LOWESS[114], Benjamini-Hochberg correction[115], OPTICS reachability plot[68], HDBSCAN condensed tree[116].

**Software:** scikit-learn[117], scikit-survival[57], lifelines[118], pycox[119], genieclust[120], NumPy[121], pandas[122], SciPy[123], imbalanced-learn[124], hdbscan[116], umap-learn[125], PyTorch[126], matplotlib[127], seaborn[128], statsmodels[129].

# S3. Capabilities of the QuadML modules

**Supplementary Table S1. Task-dependent capabilities of QuadML's four analysis modules. Entries are condensed; full lists are in Tables 5-7 and Sections 4.5–4.13.** CV, cross-validation; PCA, principal component analysis; ICA, independent component analysis; LDA, linear discriminant analysis; RSF, random survival forest; AFT, accelerated failure time; GMM, Gaussian mixture model; SVM/SVR, support vector machine/regressor; KNN, k-nearest neighbors; NB, naive Bayes; MLP, multilayer perceptron; MCC, Matthews correlation coefficient; ROC, receiver operating characteristic; ROC-AUC, area under the ROC curve; PR, precision-recall; td-AUC, time-dependent AUC; IPCW, inverse probability of censoring weighting; C-index, concordance index; RMSE, root mean squared error; MAE, mean absolute error; MAPE, mean absolute percentage error; SHAP, Shapley additive explanations; LIME, local interpretable model-agnostic explanations; PDP/ICE, partial dependence and individual conditional expectation; t-SNE, t-distributed stochastic neighbor embedding; UMAP, uniform manifold approximation and projection; ICI, integrated calibration index; RFE, recursive feature elimination; OPTICS, ordering points to identify the clustering structure; HDBSCAN, hierarchical density-based spatial clustering of applications with noise; DBSCAN, density-based spatial clustering of applications with noise; BIRCH, balanced iterative reducing and clustering using hierarchies; KM, Kaplan-Meier; OLS, ordinary least squares; Q-Q, quantile-quantile; BIC, Bayesian information criterion; SurvSHAP(t), time-dependent survival SHAP; SurvLIME, survival LIME; perm., permutation importance; LASSO, least absolute shrinkage and selection operator; 2-D, two-dimensional; DISCO, density-based internal score for clusterings with noise; ARI, adjusted Rand index; NMI, normalized mutual information.

| | Classification | Regression | Survival | Clustering |
|---|---|---|---|---|
| **Learning type** | Supervised | Supervised | Supervised (right-censored) | Unsupervised |
| **Target variable** | 1 categorical label (binary / multiclass) | 1 continuous outcome | Duration + event indicator (1 = event, 0 = censored) | None (no labels) |
| **Algorithms (n)** | 15: logistic, penalized logistic (L1 / elastic-net), SVM, KNN, NB, decision tree, tree ensembles, MLP, stacking | 15: OLS, ridge, lasso, elastic-net, decision tree, tree ensembles, SVR, KNN, MLP, stacking | 9: Cox, AFT × 3, RSF, extra survival trees, survival gradient boosting, survival SVM, DeepSurv | 9: k-means, agglomerative, Genie, DBSCAN, HDBSCAN, OPTICS, GMM, spectral, BIRCH |
| **Feature selection** | 11 selectors (filter, wrapper, embedded) + 4 projections (PCA, ICA, kernel PCA, LDA) | As classification, without LDA | 6 selectors and PCA, ICA, or kernel PCA: Select K best (univariate Cox), RFE, forward / backward selection (Cox, C-index), Cox-LASSO, Boruta (event indicator) | 4 target-free selectors (variance, correlation, feature agglomeration, Laplacian score) + 3 projections (PCA, ICA, kernel PCA; disabled after Laplacian score) |
| **Outliers / scaling** | 7 outlier (3 statistical, 4 model-based) · 7 scaling methods | 7 outlier · 7 scaling | 7 outlier · 7 scaling | 3 statistical outlier · 5 scaling |
| **Split & CV** | Stratified train / test; stratified k-fold · stratified shuffle-split | Train / test; k-fold · shuffle-split | Event-stratified train / test; event-stratified k-fold and shuffle-split | No split and no CV; hyperparameters searched on the full dataset by DISCO (density-based models), BIC (GMM), or mean rank of silhouette, Calinski–Harabasz, and Davies–Bouldin |
| **Key metrics** | Accuracy, F1, ROC-AUC, MCC, calibration | $R^2$, RMSE, MAE, MAPE | Harrell / Uno C-index, td-AUC (IPCW), integrated Brier score, calibration (slope, ICI), log-rank (KM / Nelson-Aalen) | Silhouette, Calinski-Harabasz, Davies-Bouldin, Dunn (non-density models), DISCO, DBCV; ARI / NMI against an optional benchmark label |
| **Signature plots** | Confusion, ROC, PR, gains / lift, calibration | Residuals vs predicted, residual histogram, Q-Q, absolute-error distribution | KM / Nelson-Aalen, risk strata, td-AUC, AFT Q-Q | Silhouette, elbow, profiles, PCA / t-SNE / UMAP |
| **Interpretability** | SHAP, LIME, PDP / ICE (binary targets only), permutation | SHAP, LIME, PDP / ICE, permutation | SurvSHAP(t), SurvLIME, PDP / ICE, perm. vs C-index, Cox / AFT coefficients | None (cluster profiles and 2-D embeddings under Visualization) |

# S4. Benchmark datasets

Details of the datasets are reported in Supplementary Tables S2 to S5, and their DOIs, or the links used to download them where no DOI exists, in Supplementary Table S6. Each dataset was taken from the most curated available source matching the original data. Deviations from this rule are noted below.

## S4.1 Classification

Datasets were obtained from the UCI Machine Learning Repository[130], OpenML[131], and scikit-learn[117]. Training and external test files were obtained with the split described in the main text (seed 42), except for Diabetes 130 US Hospitals, which was split by patient so that all encounters of a patient fall in the same file. Binary targets were coded so that 1 denotes the outcome of interest (e.g., disease, death, or bad credit). In four datasets, the original multiclass outcome was collapsed into a binary target: presence (severity 1 to 4) versus absence of disease in Heart Disease Cleveland, any arrhythmia versus normal rhythm in Arrhythmia (after removing the 22 unclassified patients), hepatitis C (hepatitis, fibrosis, or cirrhosis) versus blood donors in HCV (after removing 7 suspect donors), and in-hospital death from any cause versus survival in Myocardial Infarction Complications. In two datasets with several candidate outcomes, the 3-class fetal state was used in Cardiotocography and the biopsy result in Cervical Cancer Risk Factors. The other datasets were used with their target as provided. Variables that leak the outcome or are recorded after it were removed: the Hinselmann, Schiller, and cytology results (Cervical Cancer Risk Factors), call duration (Bank Marketing), the inputs recorded on days 1 to 3 (Myocardial Infarction Complications), length of stay and free-text findings (Pediatric Appendicitis), and the admission, discharge, payer, and diagnosis codes (Diabetes 130 US Hospitals), where the 2,423 encounters ending in death or hospice were also removed, since readmission was not possible[132]. Redundant variables were removed: six measurement flags (Thyroid Sick), the text copy of education (Adult Income), and 40 ECG measurements that were nonzero in at most 15 patients (Arrhythmia). Physiologically impossible values were set to missing, including zero glucose, blood pressure, skinfold, insulin, and BMI in Pima Indians Diabetes, and isolated implausible values in eight further datasets. Ordered text categories were recoded as integer ranks (Bank Marketing, Breast Cancer Ljubljana, German Credit, Diabetes 130 US Hospitals, Thoracic Surgery, and Pediatric Appendicitis), and numeric nominal codes in Heart Disease Cleveland were recoded as text so that they are one-hot encoded. Two patients without a diagnosis were removed from Pediatric Appendicitis. The remaining datasets were used as provided.

## S4.2 Regression

Twenty-three datasets were obtained from OpenML[131], 21 of them from the OpenML-CTR23 curated regression suite[133] and Body Fat and SARCOS outside the suite. Parkinsons Telemonitoring was obtained from the UCI Machine Learning Repository[130] and Diabetes Progression from scikit-learn[117]. Rows with a missing target were removed before the split described in the main text (seed 42). Parkinsons Telemonitoring was split by subject, since each patient contributes about 200 recordings. Targets were kept on their original scale. Variables that are functions of the target or of other variables were removed: the 16 individual energies whose sum is the target (Wave Energy), two derived jitter and shimmer measures (Parkinsons Telemonitoring), the above-ground living area (King County House Sales), and the CPU multiplier (FPS Benchmark). Variables describing season results, together with two statistics recorded only from 1999, were removed from Moneyball, and three hardware variables missing by design in 52% to 78% of rows were removed from FPS Benchmark, where the DirectX version was recoded as a binary indicator. Data errors were corrected as documented in the literature. In Body Fat, one height was corrected, and one case with 0% body fat was removed[134]. In King County House Sales, implausible bedroom and bathroom counts and the code 0 for year of renovation were set to missing, with a binary renovation indicator added. Education was recoded as an integer rank in Health Insurance. For SARCOS, only the original training set (OpenML ID 43873) was used instead of the OpenML-CTR23 copy, whose additional test rows largely duplicate the training rows. The remaining datasets were used as provided.

## S4.3 Survival analysis

Datasets were obtained from SurvSet[135], the DeepSurv repository[60], scikit-survival[57], and the UCI Machine Learning Repository[130]. TRACE was taken from the R package timereg[136] and PBC from the R package survival[137] via Rdatasets[138], instead of their SurvSet versions. SUPPORT, METABRIC, and GBSG kept the training and test partitions published with DeepSurv[60], and the other datasets were split as described in the main text (seed 42). The WHAS benchmark distributed with DeepSurv[60] was deliberately not used: of its 1,638 rows, only 735 are distinct (identical features, follow-up time, and event), and 229 of its 328 test rows are exact copies of training rows, which would make its test performance optimistic. WHAS500[139] was used instead. Follow-up times were converted to days (from months for GBSG, Prostate Cancer, and Dialysis, and from years for TRACE, DLBCL, and CHOP/R-CHOP), and nonpositive follow-up times were set to 0.5 days (METABRIC, FLCHAIN, Prostate Cancer, and AIDS2). FLCHAIN was preprocessed as by Kvamme and Borgan[140], removing the diagnosis chapter and rows with missing creatinine. Variables that leak the outcome were removed: length of stay (GRACE and WHAS500), time to and type of progression (MGUS), and chronic lung disease, assessed on survivors (VLBW). Center, district, and institution identifiers and study design flags were removed (Dialysis, Leukemia Survival, NCCTG Lung Cancer, NWTCO, and ACTG 320). Physiologically impossible values were set to missing (RHC and GRACE), and one patient with an implausible 3,668-day stay was removed from VLBW. Numeric nominal codes were recoded as text (ACTG 320 and SUPPORT), and ordered categories were recoded as integer ranks (Prostate Cancer, RHC, and VLBW). In TRACE, the event is death from any cause. In PBC, the 312 randomized patients were used, with transplantation treated as censoring. CHOP/R-CHOP pools the two cohorts of Lenz et al.[141], patients with diffuse large B-cell lymphoma treated with CHOP ($n = 181$) or R-CHOP ($n = 233$); the treatment arm is not included in the source table and was not used as a covariate. The remaining datasets were used as provided.

## S4.4 Clustering

Datasets were taken from the clustering benchmark framework of Gagolewski[142], version 1.1.0 of the benchmark suite[143], except Digits 2k Pixels and the three G2 sets, which were taken from the original data archive of the Genie benchmark[64]. Wine and Statlog Image Segmentation were taken from the UCI Machine Learning Repository[130]; the UCI battery of the suite holds identical copies. Datasets were used as provided, and only the primary reference partition was kept.

**Supplementary Table S2.** Classification datasets overview.

| Dataset | Source | Samples | Features | Classes | Missing cells (%) |
| --- | --- | --- | --- | --- | --- |
| **Breast Cancer Wisconsin**[144] | scikit-learn, load_breast_cancer | 569 | 30 | 2 | 0 |
| **Heart Disease Cleveland**[145] | UCI ML Repository, ID 45 | 303 | 13 | 2 | 0.1 |
| **Pima Indians Diabetes**[146] | OpenML, ID 37 | 768 | 8 | 2 | 9.4 |
| **Chronic Kidney Disease**[147] | UCI ML Repository, ID 336 | 400 | 24 | 2 | 10.2 |
| **Indian Liver Patient**[148] | UCI ML Repository, ID 225 | 583 | 10 | 2 | 0.1 |
| **Hepatitis**[149] | UCI ML Repository, ID 46 | 155 | 19 | 2 | 5.4 |
| **Cardiotocography**[150] | UCI ML Repository, ID 193 | 2126 | 21 | 3 | 0 |
| **Dermatology**[151] | UCI ML Repository, ID 33 | 366 | 34 | 6 | 0.1 |
| **Diabetes 130 US Hospitals**[132] | UCI ML Repository, ID 296 | 99343 | 41 | 3 | 7.8 |
| **Thyroid Sick**[152] | OpenML, ID 38 | 3772 | 23 | 2 | 6.7 |
| **Diabetic Retinopathy Debrecen**[153] | UCI ML Repository, ID 329 | 1151 | 19 | 2 | 0 |
| **Vertebral Column**[154] | UCI ML Repository, ID 212 | 310 | 6 | 3 | 0 |
| **Arrhythmia**[155] | OpenML, ID 5 | 430 | 239 | 2 | 0.4 |
| **Cervical Cancer Risk Factors**[156] | UCI ML Repository, ID 383 | 858 | 32 | 2 | 12.9 |
| **Maternal Health Risk**[157] | UCI ML Repository, ID 863 | 1014 | 6 | 3 | <0.1 |
| **Breast Cancer Ljubljana**[158] | UCI ML Repository, ID 14 | 286 | 9 | 2 | 0.3 |
| **HCV**[159] | UCI ML Repository, ID 571 | 608 | 13 | 2 | 0.4 |
| **Thoracic Surgery**[160] | UCI ML Repository, ID 277 | 470 | 16 | 2 | 0.2 |
| **Adult Income**[161] | UCI ML Repository, ID 2 | 48842 | 13 | 2 | 0.9 |
| **German Credit**[162] | OpenML, ID 31 | 1000 | 20 | 2 | 0 |
| **Bank Marketing**[163] | UCI ML Repository, ID 222 | 45211 | 15 | 2 | 7.2 |
| **Spambase**[164] | UCI ML Repository, ID 94 | 4601 | 57 | 2 | 0 |
| **Myocardial Infarction Complications**[165] | UCI ML Repository, ID 579 | 1700 | 103 | 2 | 8.6 |
| **Glioma Grading**[166] | UCI ML Repository, ID 759 | 839 | 23 | 2 | 0 |
| **Pediatric Appendicitis**[167] | UCI ML Repository, ID 938 | 780 | 49 | 2 | 30.0 |

**Supplementary Table S3.** Regression datasets overview.

| Dataset | Source | Samples | Features | Missing cells (%) |
|---|---|---|---|---|
| **Diabetes Progression**[168] | scikit-learn, load_diabetes | 442 | 10 | 0 |
| **Parkinsons Telemonitoring**[169] | UCI ML Repository, ID 189 | 5875 | 18 | 0 |
| **Body Fat**[170] | OpenML, ID 560 | 251 | 13 | 0 |
| **California Housing**[171] | OpenML, ID 44977 | 20640 | 8 | 0 |
| **Superconductivity**[172] | OpenML, ID 44964 | 21263 | 81 | 0 |
| **Physicochemical Protein**[173] | OpenML, ID 44963 | 45730 | 9 | 0 |
| **Concrete Compressive Strength**[174] | OpenML, ID 44959 | 1030 | 8 | 0 |
| **Red Wine Quality**[175] | OpenML, ID 44972 | 1599 | 11 | 0 |
| **Moneyball**[176] | OpenML, ID 41021 | 1232 | 8 | 0 |
| **Auction Verification**[177] | OpenML, ID 44958 | 2043 | 7 | 0 |
| **Forest Fires**[178] | OpenML, ID 44962 | 517 | 12 | 0 |
| **Geographical Origin of Music**[179] | OpenML, ID 44965 | 1059 | 116 | 0 |
| **Abalone**[180] | OpenML, ID 44956 | 4177 | 8 | 0 |
| **Grid Stability**[181] | OpenML, ID 44973 | 10000 | 12 | 0 |
| **Video Transcoding**[182] | OpenML, ID 44974 | 68784 | 18 | 0 |
| **Wave Energy**[183] | OpenML, ID 44975 | 72000 | 32 | 0 |
| **SARCOS**[184] | OpenML, ID 43873 | 44484 | 21 | 0 |
| **Pumadyn32nh**[185] | OpenML, ID 44981 | 8192 | 32 | 0 |
| **Socmob**[186] | OpenML, ID 44987 | 1156 | 5 | 0 |
| **King County House Sales**[187] | OpenML, ID 44989 | 21613 | 21 | 4.6 |
| **FPS Benchmark**[188] | OpenML, ID 44992 | 24624 | 39 | 2.6 |
| **Health Insurance**[189] | OpenML, ID 44993 | 22272 | 11 | 0 |
| **Cars**[190] | OpenML, ID 44994 | 804 | 17 | 0 |
| **FIFA**[191] | OpenML, ID 45012 | 19178 | 28 | 0 |
| **Space GA**[192] | OpenML, ID 45402 | 3107 | 6 | 0 |

**Supplementary Table S4.** Survival datasets overview. NE, not estimable.

| Dataset | Source | Samples | Features | Events (%) | Median follow-up, days (IQR) | Missing cells (%) |
| --- | --- | --- | --- | --- | --- | --- |
| **SUPPORT**[193] | DeepSurv repository | 8873 | 14 | 6036 (68.0) | 1037 (686, 1649) | 0 |
| **METABRIC**[194] | DeepSurv repository | 1904 | 9 | 1103 (57.9) | 5899 (4085, 7589) | 0 |
| **GBSG**[195] | DeepSurv repository | 2232 | 7 | 1267 (56.8) | 2557 (1798, 2557) | 0 |
| **WHAS500**[139] | scikit-survival | 500 | 13 | 215 (43.0) | 1302 (631, 1939) | 0 |
| **FLCHAIN**[196] | scikit-survival | 6524 | 8 | 1962 (30.1) | 4642 (4201, 4865) | 0 |
| **NWTCO**[197] | SurvSet | 4028 | 7 | 571 (14.2) | 2346 (1281, 3845) | 0 |
| **Veterans Lung Cancer**[198] | scikit-survival | 137 | 6 | 128 (93.4) | NE | 0 |
| **PBC**[199] | Rdatasets, R package survival | 312 | 18 | 125 (40.1) | 2504 (1765, 3577) | 1.2 |
| **COST**[200] | SurvSet | 518 | 14 | 404 (78.0) | 3886 (3770, 4054) | 0 |
| **NCCTG Lung Cancer**[201] | SurvSet | 228 | 8 | 165 (72.4) | 588 (301, 965) | 4.1 |
| **Colon Cancer**[202] | SurvSet | 929 | 10 | 452 (48.7) | 2352 (2164, 2648) | 0.2 |
| **MGUS**[203] | SurvSet | 241 | 8 | 225 (93.4) | 12349 (11865, 13019) | 4.4 |
| **Prostate Cancer**[204] | SurvSet | 502 | 16 | 354 (70.5) | 1978 (1765, 2131) | 0.4 |
| **Framingham**[205] | SurvSet | 4699 | 8 | 1473 (31.3) | 11466 (8064, 11688) | 0.1 |
| **RHC**[206] | SurvSet | 5735 | 54 | 3722 (64.9) | 235 (197, 827) | 2.6 |
| **AIDS2**[207] | SurvSet | 2839 | 5 | 1761 (62.0) | 776 (370, 1174) | 0 |
| **VLBW**[208] | SurvSet | 616 | 22 | 106 (17.2) | 44 (26, 72) | 6.2 |
| **ACTG 320**[209] | SurvSet | 1151 | 11 | 96 (8.3) | 265 (196, 306) | 0 |
| **Dialysis**[210] | SurvSet | 6805 | 4 | 1603 (23.6) | 487 (213, 852) | 0 |
| **TRACE**[211] | CRAN, R package timereg 2.0.7 | 1878 | 7 | 970 (51.7) | 2561 (2376, 2733) | 0 |
| **GRACE**[139] | SurvSet | 1000 | 5 | 324 (32.4) | 180 (180, 180) | 0.1 |
| **Leukemia Survival**[212] | SurvSet | 1043 | 7 | 879 (84.3) | 2384 (1266, 3617) | 0 |
| **Heart Failure**[213] | UCI ML Repository, ID 519 | 299 | 11 | 96 (32.1) | 186 (106, 215) | 0 |
| **DLBCL**[214] | SurvSet | 240 | 7400 | 138 (57.5) | 2849 (1899, 3835) | 0 |
| **CHOP/R-CHOP**[141] | SurvSet | 414 | 3834 | 165 (39.9) | 1424 (877, 2265) | 0 |

**Supplementary Table S5.** Clustering datasets overview.

| Dataset | Source | Samples | Features | Clusters |
| --- | --- | --- | --- | --- |
| **A1**[215] | Clustering benchmarks, suite v1.1.0, sipu battery | 3000 | 2 | 20 |
| **A2**[215] | Clustering benchmarks, suite v1.1.0, sipu battery | 5250 | 2 | 35 |
| **A3**[215] | Clustering benchmarks, suite v1.1.0, sipu battery | 7500 | 2 | 50 |
| **Aggregation**[216] | Clustering benchmarks, suite v1.1.0, sipu battery | 788 | 2 | 7 |
| **Compound**[217] | Clustering benchmarks, suite v1.1.0, sipu battery | 399 | 2 | 6 |
| **D31**[218] | Clustering benchmarks, suite v1.1.0, sipu battery | 3100 | 2 | 31 |
| **Flame**[219] | Clustering benchmarks, suite v1.1.0, sipu battery | 240 | 2 | 2 |
| **Jain**[220] | Clustering benchmarks, suite v1.1.0, sipu battery | 373 | 2 | 2 |
| **Pathbased**[221] | Clustering benchmarks, suite v1.1.0, sipu battery | 300 | 2 | 3 |
| **R15**[218] | Clustering benchmarks, suite v1.1.0, sipu battery | 600 | 2 | 15 |
| **S1**[222] | Clustering benchmarks, suite v1.1.0, sipu battery | 5000 | 2 | 15 |
| **S2**[222] | Clustering benchmarks, suite v1.1.0, sipu battery | 5000 | 2 | 15 |
| **S3**[222] | Clustering benchmarks, suite v1.1.0, sipu battery | 5000 | 2 | 15 |
| **S4**[222] | Clustering benchmarks, suite v1.1.0, sipu battery | 5000 | 2 | 15 |
| **Spiral**[221] | Clustering benchmarks, suite v1.1.0, sipu battery | 312 | 2 | 3 |
| **Unbalance**[223] | Clustering benchmarks, suite v1.1.0, sipu battery | 6500 | 2 | 8 |
| **Digits 2k Pixels**[64] | Clustering benchmarks, clustering-data-v0 | 2000 | 784 | 10 |
| **Iris**[29] | Clustering benchmarks, suite v1.1.0, other battery | 150 | 4 | 3 |
| **HDBSCAN**[116] | Clustering benchmarks, suite v1.1.0, other battery | 2309 | 2 | 7 |
| **G2-2-100**[224] | Clustering benchmarks, clustering-data-v0 | 2048 | 2 | 2 |
| **G2-16-100**[224] | Clustering benchmarks, clustering-data-v0 | 2048 | 16 | 2 |
| **G2-64-100**[224] | Clustering benchmarks, clustering-data-v0 | 2048 | 64 | 2 |
| **Iris5**[64] | Clustering benchmarks, suite v1.1.0, other battery | 105 | 4 | 3 |
| **Wine**[225] | UCI ML Repository, ID 109 | 178 | 13 | 3 |
| **Statlog Image Segmentation**[226] | UCI ML Repository, ID 147 | 2310 | 19 | 7 |

**Supplementary Table S6.** Benchmark datasets with DOI or download link.

| Dataset | DOI/Link |
|---|---|
| **Breast Cancer Wisconsin** | https://scikit-learn.org/stable/modules/generated/sklearn.datasets.load_breast_cancer.html |
| **Heart Disease Cleveland** | https://doi.org/10.24432/C52P4X |
| **Pima Indians Diabetes** | https://www.openml.org/d/37 |
| **Chronic Kidney Disease** | https://doi.org/10.24432/C5G020 |
| **Indian Liver Patient** | https://doi.org/10.24432/C5D02C |
| **Hepatitis** | https://doi.org/10.24432/C5Q59J |
| **Cardiotocography** | https://doi.org/10.24432/C51S4N |
| **Dermatology** | https://doi.org/10.24432/C5FK5P |
| **Diabetes 130 US Hospitals** | https://doi.org/10.24432/C5230J |
| **Thyroid Sick** | https://www.openml.org/d/38 |
| **Diabetic Retinopathy Debrecen** | https://doi.org/10.24432/C5XP4P |
| **Vertebral Column** | https://doi.org/10.24432/C5K89B |
| **Arrhythmia** | https://www.openml.org/d/5 |
| **Cervical Cancer Risk Factors** | https://doi.org/10.24432/C5Z310 |
| **Maternal Health Risk** | https://doi.org/10.24432/C5DP5D |
| **Breast Cancer Ljubljana** | https://doi.org/10.24432/C51P4M |
| **HCV** | https://doi.org/10.24432/C5D612 |
| **Thoracic Surgery** | https://doi.org/10.24432/C5Z60N |
| **Adult Income** | https://doi.org/10.24432/C5XW20 |
| **German Credit** | https://www.openml.org/d/31 |
| **Bank Marketing** | https://doi.org/10.24432/C5K306 |
| **Spambase** | https://doi.org/10.24432/C53G6X |
| **Myocardial Infarction Complications** | https://doi.org/10.24432/C53P5M |
| **Glioma Grading** | https://doi.org/10.24432/C5R62J |
| **Pediatric Appendicitis** | https://doi.org/10.5281/zenodo.7669442 |
| **Diabetes Progression** | https://scikit-learn.org/stable/datasets/toy_dataset.html#diabetes-dataset |
| **Parkinsons Telemonitoring** | https://doi.org/10.24432/C5ZS3N |
| **Body Fat** | https://www.openml.org/d/560 |
| **California Housing** | https://www.openml.org/d/44977 |
| **Superconductivity** | https://www.openml.org/d/44964 |
| **Physicochemical Protein** | https://www.openml.org/d/44963 |
| **Concrete Compressive Strength** | https://www.openml.org/d/44959 |
| **Red Wine Quality** | https://www.openml.org/d/44972 |
| **Moneyball** | https://www.openml.org/d/41021 |
| **Auction Verification** | https://www.openml.org/d/44958 |
| **Forest Fires** | https://www.openml.org/d/44962 |
| **Geographical Origin of Music** | https://www.openml.org/d/44965 |
| **Abalone** | https://www.openml.org/d/44956 |
| **Grid Stability** | https://www.openml.org/d/44973 |
| **Video Transcoding** | https://www.openml.org/d/44974 |
| **Wave Energy** | https://www.openml.org/d/44975 |
| **SARCOS** | https://www.openml.org/d/43873 |
| **Pumadyn32nh** | https://www.openml.org/d/44981 |
| **Socmob** | https://www.openml.org/d/44987 |

| Dataset | DOI/Link |
| --- | --- |
| **King County House Sales** | https://www.openml.org/d/44989 |
| **FPS Benchmark** | https://www.openml.org/d/44992 |
| **Health Insurance** | https://www.openml.org/d/44993 |
| **Cars** | https://www.openml.org/d/44994 |
| **FIFA** | https://www.openml.org/d/45012 |
| **Space GA** | https://www.openml.org/d/45402 |
| **SUPPORT** | https://github.com/jaredleekatzman/DeepSurv/tree/master/experiments/data/support |
| **METABRIC** | https://github.com/jaredleekatzman/DeepSurv/tree/master/experiments/data/metabric |
| **GBSG** | https://github.com/jaredleekatzman/DeepSurv/tree/master/experiments/data/gbsg |
| **WHAS500** | https://scikit-survival.readthedocs.io/en/stable/api/generated/sksurv.datasets.load_whas500.html |
| **FLCHAIN** | https://scikit-survival.readthedocs.io/en/stable/api/generated/sksurv.datasets.load_flchain.html |
| **NWTCO** | https://github.com/ErikinBC/SurvSet |
| **Veterans Lung Cancer** | https://scikit-survival.readthedocs.io/en/stable/api/generated/sksurv.datasets.load_veterans_lung_cancer.html |
| **PBC** | https://vincentarelbundock.github.io/Rdatasets/csv/survival/pbc.csv |
| **COST** | https://github.com/ErikinBC/SurvSet |
| **NCCTG Lung Cancer** | https://github.com/ErikinBC/SurvSet |
| **Colon Cancer** | https://github.com/ErikinBC/SurvSet |
| **MGUS** | https://github.com/ErikinBC/SurvSet |
| **Prostate Cancer** | https://github.com/ErikinBC/SurvSet |
| **Framingham** | https://github.com/ErikinBC/SurvSet |
| **RHC** | https://github.com/ErikinBC/SurvSet |
| **AIDS2** | https://github.com/ErikinBC/SurvSet |
| **VLBW** | https://github.com/ErikinBC/SurvSet |
| **ACTG 320** | https://github.com/ErikinBC/SurvSet |
| **Dialysis** | https://github.com/ErikinBC/SurvSet |
| **TRACE** | https://cran.r-project.org/package=timereg |
| **GRACE** | https://github.com/ErikinBC/SurvSet |
| **Leukemia Survival** | https://github.com/ErikinBC/SurvSet |
| **Heart Failure** | https://doi.org/10.24432/C5Z89R |
| **DLBCL** | https://github.com/ErikinBC/SurvSet |
| **CHOP/R-CHOP** | https://github.com/ErikinBC/SurvSet |
| **A1** | https://github.com/gagolews/clustering-data-v1/blob/master/sipu/a1.data.gz |
| **A2** | https://github.com/gagolews/clustering-data-v1/blob/master/sipu/a2.data.gz |
| **A3** | https://github.com/gagolews/clustering-data-v1/blob/master/sipu/a3.data.gz |
| **Aggregation** | https://github.com/gagolews/clustering-data-v1/blob/master/sipu/aggregation.data.gz |
| **Compound** | https://github.com/gagolews/clustering-data-v1/blob/master/sipu/compound.data.gz |
| **D31** | https://github.com/gagolews/clustering-data-v1/blob/master/sipu/d31.data.gz |
| **Flame** | https://github.com/gagolews/clustering-data-v1/blob/master/sipu/flame.data.gz |
| **Jain** | https://github.com/gagolews/clustering-data-v1/blob/master/sipu/jain.data.gz |
| **Pathbased** | https://github.com/gagolews/clustering-data-v1/blob/master/sipu/pathbased.data.gz |
| **R15** | https://github.com/gagolews/clustering-data-v1/blob/master/sipu/r15.data.gz |
| **S1** | https://github.com/gagolews/clustering-data-v1/blob/master/sipu/s1.data.gz |
| **S2** | https://github.com/gagolews/clustering-data-v1/blob/master/sipu/s2.data.gz |
| **S3** | https://github.com/gagolews/clustering-data-v1/blob/master/sipu/s3.data.gz |
| **S4** | https://github.com/gagolews/clustering-data-v1/blob/master/sipu/s4.data.gz |

| Dataset | DOI/Link |
| --- | --- |
| **Spiral** | https://github.com/gagolews/clustering-data-v1/blob/master/sipu/spiral.data.gz |
| **Unbalance** | https://github.com/gagolews/clustering-data-v1/blob/master/sipu/unbalance.data.gz |
| **Digits 2k Pixels** | https://github.com/gagolews/clustering-data-v0/blob/master/digits2k_pixels.data.gz |
| **Iris** | https://github.com/gagolews/clustering-data-v1/blob/master/other/iris.data.gz |
| **HDBSCAN** | https://github.com/gagolews/clustering-data-v1/blob/master/other/hdbscan.data.gz |
| **G2-2-100** | https://github.com/gagolews/clustering-data-v0/blob/master/g2-2-100.data.gz |
| **G2-16-100** | https://github.com/gagolews/clustering-data-v0/blob/master/g2-16-100.data.gz |
| **G2-64-100** | https://github.com/gagolews/clustering-data-v0/blob/master/g2-64-100.data.gz |
| **Iris5** | https://github.com/gagolews/clustering-data-v1/blob/master/other/iris5.data.gz |
| **Wine** | https://doi.org/10.24432/C5PC7J |
| **Statlog Image Segmentation** | https://doi.org/10.24432/C5P01G |

# S5. Computational performance

The run time of each model was measured as the wall-clock time of its whole pipeline in QuadML: preprocessing, the hyperparameter search (Random Search with 100 iterations and 5-fold cross-validation), the refit on the whole training set, and the evaluation on the external test set. For clustering, it is the time of the hyperparameter search and the final fit. Feature selection is not included. In classification and regression, Boruta is fitted on each cross-validation fold and on the whole training set, and these fits are cached and shared by all models, so their cost would otherwise be charged only to the first models to run. We therefore timed again, on the features already selected by Boruta, the models that had waited for the shared Boruta fit. Fitting Boruta itself took from less than 1 s to about 3.5 min per dataset in classification (median 10 s), and from about 1 s to about 3 h in regression (median 85 s), growing with the number of samples and features. Bootstrap confidence intervals and the embeddings computed for clustering visualisation were also excluded. All runs used the same workstation with 16 CPU cores (24 threads), of which QuadML used 22 threads (CPU budget set to 90%), shared among up to five models trained in parallel.

The run times of all models on all datasets are plotted against the number of samples in Supplementary Figure S1, with all tasks combined, and in Supplementary Figure S2, by task and coloured by model. They are reported in full in Supplementary Tables S7 to S10 (classification, regression, survival analysis and clustering).

**Supplementary Figure S1. Computation time against dataset size across all tasks.**
Each dot is one model on one of the 25 benchmark datasets of each task, colored by task. Both axes are on a logarithmic scale. For the supervised tasks, the number of samples is the number of training rows; for clustering, it is the total number of rows.

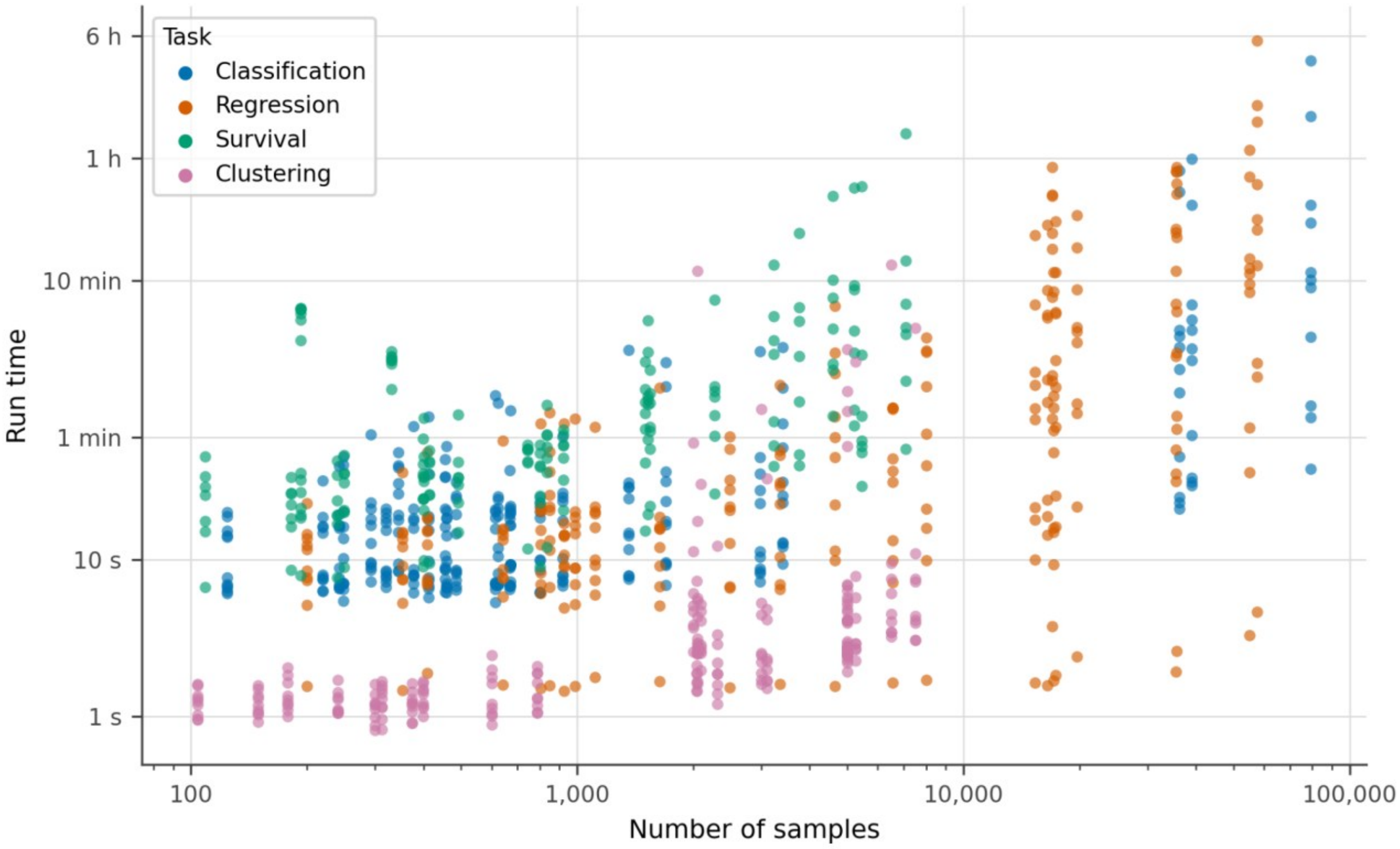

**Supplementary Figure S2. Computation time of each model against dataset size.**
Run time per model and dataset for classification (A), regression (B), survival analysis (C) and clustering (D), on 25 benchmark datasets per task. Both axes are on a logarithmic scale. Each dot is one model on one dataset, colored by model (abbreviations as in the main text).

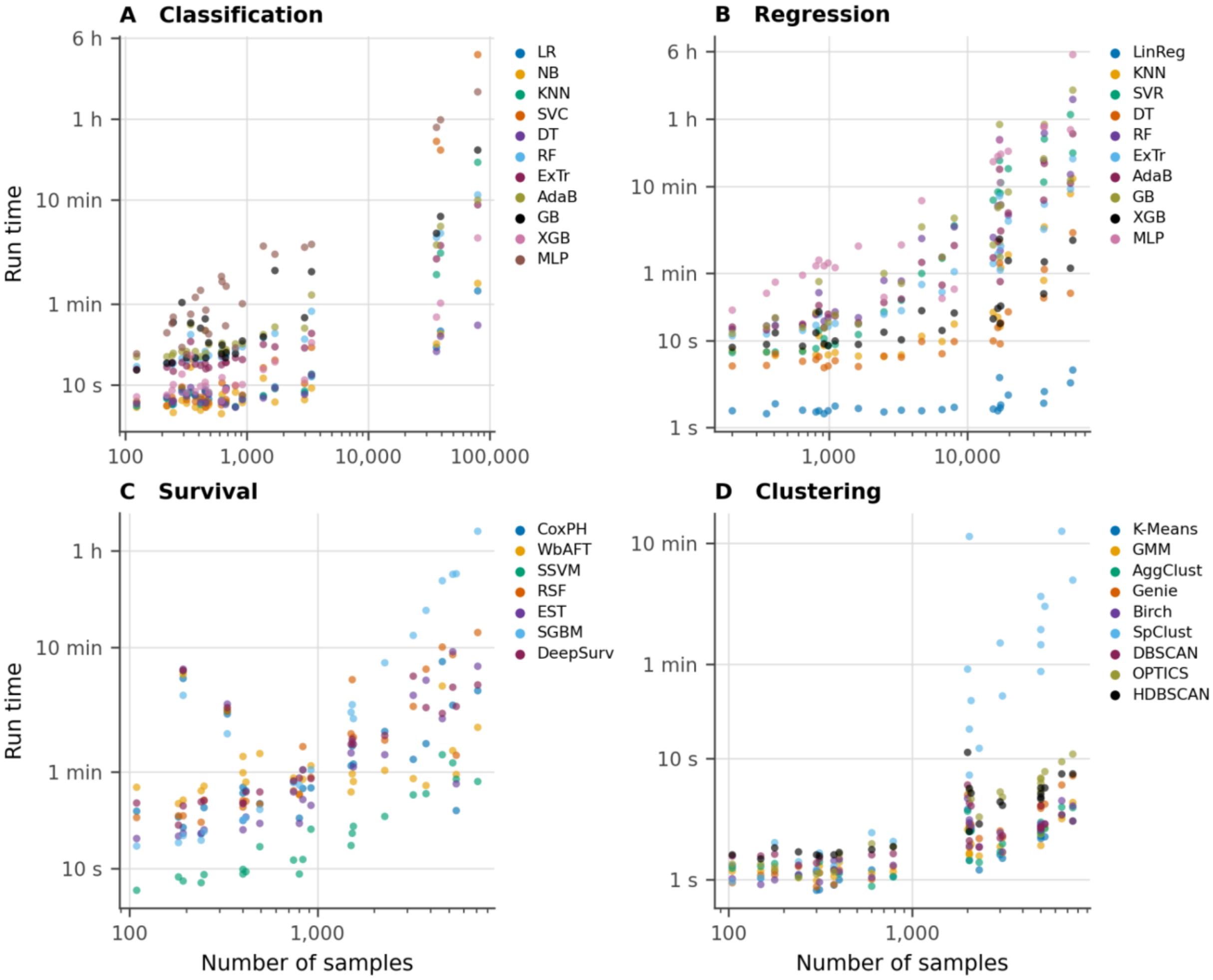

**Supplementary Table S7. Computation time for classification.** Run time in seconds of each model (columns) on each benchmark dataset (rows), rounded to whole seconds. Times exclude feature selection and bootstrap confidence intervals. LR, logistic regression; NB, naive Bayes; KNN, k-nearest neighbors; SVC, support vector classifier; DT, decision tree; RF, random forest; ExTr, extra trees; AdaB, AdaBoost; GB, gradient boosting; XGB, XGBoost; MLP, multilayer perceptron.

| Dataset | LR | NB | KNN | SVC | DT | RF | ExTr | AdaB | GB | XGB | MLP |
| --- | --- | --- | --- | --- | --- | --- | --- | --- | --- | --- | --- |
| **Breast Cancer Wisconsin** | 9 | 6 | 9 | 8 | 9 | 21 | 16 | 34 | 43 | 11 | 34 |
| **Heart Disease Cleveland** | 7 | 7 | 7 | 8 | 7 | 16 | 17 | 19 | 16 | 9 | 39 |
| **Pima Indians Diabetes** | 7 | 5 | 7 | 7 | 7 | 18 | 16 | 21 | 20 | 7 | 111 |
| **Chronic Kidney Disease** | 8 | 7 | 8 | 7 | 8 | 17 | 15 | 21 | 18 | 8 | 20 |
| **Indian Liver Patient** | 7 | 7 | 7 | 6 | 7 | 18 | 14 | 20 | 18 | 10 | 53 |
| **Hepatitis** | 7 | 6 | 6 | 7 | 7 | 15 | 14 | 19 | 14 | 8 | 20 |
| **Cardiotocography** | 10 | 7 | 9 | 18 | 9 | 32 | 23 | 36 | 127 | 17 | 181 |
| **Dermatology** | 9 | 7 | 9 | 10 | 9 | 18 | 16 | 21 | 63 | 13 | 23 |
| **Diabetes 130 US Hospitals** | 81 | 95 | 1394 | 15152 | 38 | 678 | 544 | 607 | 1820 | 262 | 6648 |
| **Thyroid Sick** | 8 | 7 | 9 | 10 | 8 | 28 | 23 | 35 | 45 | 11 | 212 |
| **Diabetic Retinopathy Debrecen** | 8 | 7 | 7 | 8 | 7 | 24 | 18 | 25 | 27 | 10 | 61 |
| **Vertebral Column** | 7 | 5 | 7 | 7 | 7 | 16 | 14 | 20 | 40 | 10 | 45 |
| **Arrhythmia** | 8 | 15 | 9 | 18 | 9 | 31 | 26 | 38 | 40 | 19 | 48 |
| **Cervical Cancer Risk Factors** | 9 | 7 | 9 | 7 | 9 | 20 | 17 | 22 | 21 | 9 | 89 |
| **Maternal Health Risk** | 7 | 6 | 7 | 8 | 7 | 18 | 15 | 19 | 35 | 10 | 82 |
| **Breast Cancer Ljubljana** | 8 | 6 | 7 | 6 | 8 | 16 | 15 | 19 | 16 | 8 | 32 |
| **HCV** | 7 | 6 | 8 | 7 | 8 | 19 | 15 | 25 | 26 | 9 | 31 |
| **Thoracic Surgery** | 8 | 6 | 8 | 7 | 8 | 18 | 16 | 21 | 18 | 9 | 70 |
| **Adult Income** | 33 | 31 | 186 | 1818 | 30 | 289 | 220 | 336 | 421 | 62 | 3572 |
| **German Credit** | 6 | 9 | 6 | 10 | 6 | 22 | 18 | 25 | 20 | 10 | 23 |
| **Bank Marketing** | 23 | 25 | 116 | 2206 | 21 | 264 | 164 | 225 | 291 | 45 | 3006 |
| **Spambase** | 12 | 9 | 13 | 23 | 13 | 52 | 31 | 74 | 124 | 26 | 225 |
| **Myocardial Infarction Complications** | 8 | 12 | 8 | 15 | 8 | 29 | 25 | 31 | 29 | 14 | 217 |
| **Glioma Grading** | 7 | 7 | 7 | 9 | 7 | 19 | 17 | 21 | 18 | 9 | 37 |
| **Pediatric Appendicitis** | 7 | 8 | 7 | 11 | 7 | 21 | 19 | 25 | 24 | 12 | 100 |

**Supplementary Table S8. Computation time for regression.** Run time in seconds of each model (columns) on each benchmark dataset (rows), rounded to whole seconds. Times exclude feature selection and bootstrap confidence intervals. LinReg, Linear Regression; KNN, K-Nearest Neighbors; SVR, Support Vector Regressor; DT, Decision Tree; RF, Random Forest; ExTr, Extra Trees; AdaB, AdaBoost; GB, Gradient Boosting; XGB, XGBoost; MLP, Multi-Layer Perceptron.

| Dataset | LinReg | KNN | SVR | DT | RF | ExTr | AdaB | GB | XGB | MLP |
|---|---|---|---|---|---|---|---|---|---|---|
| **Diabetes Progression** | 1 | 7 | 8 | 5 | 15 | 12 | 14 | 15 | 9 | 36 |
| **Parkinsons Telemonitoring** | 2 | 11 | 60 | 10 | 153 | 45 | 81 | 208 | 22 | 414 |
| **Body Fat** | 2 | 8 | 7 | 5 | 14 | 12 | 15 | 12 | 9 | 23 |
| **California Housing** | 2 | 19 | 523 | 14 | 361 | 101 | 140 | 347 | 24 | 1352 |
| **Superconductivity** | 4 | 138 | 1205 | 79 | 2109 | 470 | 957 | 3167 | 150 | 2080 |
| **Physicochemical Protein** | 2 | 50 | 688 | 32 | 1218 | 197 | 424 | 1272 | 35 | 2968 |
| **Concrete Compressive Strength** | 2 | 7 | 8 | 6 | 20 | 15 | 21 | 21 | 13 | 74 |
| **Red Wine Quality** | 2 | 7 | 9 | 6 | 22 | 16 | 20 | 20 | 10 | 70 |
| **Moneyball** | 2 | 7 | 9 | 5 | 19 | 15 | 20 | 17 | 9 | 79 |
| **Auction Verification** | 2 | 7 | 12 | 5 | 19 | 16 | 16 | 16 | 9 | 124 |
| **Forest Fires** | 2 | 7 | 8 | 7 | 18 | 15 | 15 | 19 | 12 | 48 |
| **Geographical Origin of Music** | 2 | 11 | 13 | 7 | 36 | 21 | 26 | 49 | 22 | 86 |
| **Abalone** | 2 | 7 | 30 | 7 | 50 | 23 | 31 | 46 | 10 | 130 |
| **Grid Stability** | 2 | 16 | 213 | 10 | 209 | 63 | 127 | 261 | 21 | 40 |
| **Video Transcoding** | 3 | 503 | 4084 | 36 | 831 | 567 | 663 | 718 | 69 | 2745 |
| **Wave Energy** | 5 | 748 | 1472 | 178 | 6144 | 1260 | 2446 | 7820 | 146 | 20171 |
| **SARCOS** | 3 | 208 | 2141 | 68 | 2484 | 382 | 1128 | 3174 | 82 | 2944 |
| **Pumadyn32nh** | 2 | 10 | 91 | 7 | 93 | 37 | 44 | 93 | 13 | 31 |
| **Socmob** | 1 | 9 | 11 | 5 | 17 | 14 | 14 | 14 | 9 | 74 |
| **King County House Sales** | 2 | 70 | 677 | 16 | 376 | 125 | 186 | 368 | 25 | 1432 |
| **FPS Benchmark** | 2 | 98 | 971 | 22 | 284 | 241 | 301 | 524 | 85 | 1560 |
| **Health Insurance** | 2 | 15 | 508 | 9 | 111 | 66 | 48 | 93 | 16 | 676 |
| **Cars** | 2 | 8 | 8 | 6 | 15 | 13 | 16 | 14 | 9 | 57 |
| **FIFA** | 2 | 22 | 422 | 10 | 157 | 78 | 92 | 129 | 18 | 1170 |
| **Space GA** | 2 | 7 | 22 | 7 | 50 | 21 | 28 | 61 | 13 | 32 |

**Supplementary Table S9. Computation time for survival analysis.** Run time in seconds of each model (columns) on each benchmark dataset (rows), rounded to whole seconds. Times exclude bootstrap confidence intervals. CoxPH, Cox proportional hazards; WbAFT, Weibull accelerated failure time; SSVM, survival support vector machine; RSF, random survival forest; EST, extra survival trees; SGBM, survival gradient boosting machine.

| Dataset | CoxPH | WbAFT | SSVM | RSF | EST | SGBM | DeepSurv |
|---|---|---|---|---|---|---|---|
| **SUPPORT** | 272 | 137 | 50 | 799 | 427 | 5176 | 301 |
| **METABRIC** | 98 | 58 | 19 | 333 | 105 | 209 | 110 |
| **GBSG** | 70 | 51 | 22 | 115 | 66 | 162 | 100 |
| **WHAS500** | 41 | 59 | 9 | 35 | 24 | 24 | 34 |
| **FLCHAIN** | 208 | 90 | 71 | 527 | 558 | 2339 | 288 |
| **NWTCO** | 76 | 53 | 39 | 203 | 250 | 753 | 356 |
| **Veterans Lung Cancer** | 29 | 45 | 7 | 26 | 18 | 15 | 34 |
| **PBC** | 31 | 46 | 9 | 36 | 21 | 20 | 35 |
| **COST** | 42 | 50 | 9 | 35 | 26 | 26 | 42 |
| **NCCTG Lung Cancer** | 26 | 33 | 9 | 27 | 18 | 16 | 22 |
| **Colon Cancer** | 51 | 54 | 12 | 42 | 41 | 49 | 51 |
| **MGUS** | 21 | 36 | 8 | 27 | 19 | 18 | 32 |
| **Prostate Cancer** | 45 | 80 | 10 | 31 | 21 | 25 | 33 |
| **Framingham** | 102 | 47 | 40 | 404 | 331 | 1205 | 198 |
| **RHC** | 466 | 296 | 82 | 607 | 161 | 2072 | 177 |
| **AIDS2** | 127 | 62 | 26 | 109 | 83 | 454 | 118 |
| **VLBW** | 33 | 84 | 15 | 33 | 23 | 30 | 42 |
| **ACTG 320** | 45 | 67 | 21 | 54 | 32 | 63 | 53 |
| **Dialysis** | 29 | 57 | 53 | 82 | 48 | 2375 | 202 |
| **TRACE** | 68 | 41 | 15 | 122 | 86 | 182 | 101 |
| **GRACE** | 25 | 39 | 9 | 40 | 23 | 47 | 54 |
| **Leukemia Survival** | 44 | 52 | 12 | 97 | 36 | 63 | 62 |
| **Heart Failure** | 19 | 43 | 8 | 24 | 19 | 17 | 34 |
| **DLBCL** | 339 | 368 | 392 | 392 | 402 | 249 | 397 |
| **CHOP/R-CHOP** | 177 | 194 | 186 | 186 | 211 | 122 | 198 |

**Supplementary Table S10. Computation time for clustering.** Run time in seconds of each model (columns) on each benchmark dataset (rows), rounded to whole seconds. Times exclude the embeddings computed for visualisation. Empty cells: no valid partition was found (Table 4), so no time is reported. GMM: Gaussian Mixture Model; AggClust: Agglomerative Clustering; SpClust: Spectral Clustering.

| Dataset | K-Means | GMM | AggClust | Genie | Birch | SpClust | DBSCAN | OPTICS | HDBSCAN |
| --- | --- | --- | --- | --- | --- | --- | --- | --- | --- |
| **A1** | 2 | 2 | 2 | 3 | 2 | 91 | 2 | 5 | 4 |
| **A2** | 2 | 3 | 3 | 4 | 3 | 183 | 3 | 8 | 6 |
| **A3** | 3 | 4 | 4 | 7 | 4 | 299 | 3 | 11 | 8 |
| **Aggregation** | 1 | 1 | 1 | 1 | 1 | 2 | 2 | 2 | 2 |
| **Compound** | 1 | 1 | 1 | 1 | 1 | 1 | 2 | 2 | 2 |
| **D31** | 2 | 2 | 2 | 2 | 2 | 33 | 2 | 5 | 4 |
| **Flame** | 1 | 1 | 1 | 1 | 1 | 1 | 1 | 1 | 2 |
| **Jain** | 1 | 1 | 1 | 1 | 1 | 1 | 1 | 1 | 2 |
| **Pathbased** | 1 | 1 | 1 | 1 | 1 | 1 | 1 | 1 | 2 |
| **R15** | 1 | 1 | 1 | 1 | 1 | 2 | 2 | 2 | 2 |
| **S1** | 2 | 2 | 3 | 4 | 3 | 53 | 3 | 7 | 6 |
| **S2** | 3 | 2 | 2 | 4 | 3 | 118 | 3 | 7 | 5 |
| **S3** | 2 | 2 | 3 | 4 | 3 | 88 | 3 | 6 | 5 |
| **S4** | 2 | 2 | 3 | 4 | 3 | 220 | 4 | 5 | 5 |
| **Spiral** | 1 | 1 | 1 | 1 | 1 | 2 | 2 | 1 | 2 |
| **Unbalance** | 3 | 3 | 4 | 6 | 5 | 757 | 3 | 10 | 8 |
| **Digits 2k Pixels** | 4 | 3 | 4 | 5 | 5 | 55 | 6 | | 11 |
| **Iris** | 1 | 1 | 1 | 1 | 1 | 1 | 2 | 1 | 2 |
| **HDBSCAN** | 1 | 2 | 1 | 2 | 2 | 12 | 2 | 3 | 3 |
| **G2-2-100** | 1 | 2 | 1 | 2 | 2 | 7 | 2 | | 3 |
| **G2-16-100** | 3 | 2 | 3 | 3 | 3 | 688 | | | |
| **G2-64-100** | 3 | 2 | 3 | 3 | 3 | 18 | 4 | 5 | 6 |
| **Iris5** | 1 | 1 | 1 | 1 | 1 | 1 | 2 | 1 | 2 |
| **Wine** | 1 | 1 | 1 | 1 | 1 | 2 | 2 | 1 | 2 |
| **Statlog Image Segmentation** | 3 | 2 | 3 | 3 | 3 | 30 | 4 | 5 | 5 |

# S6. Comparison with existing tools

**Supplementary Table S11. Capability comparison of QuadML with representative graphical and code-based ML tools, assessed from original publications and documentation available in 2026.** GUI, graphical user interface; Clf, classification; Reg, regression; Surv, survival (time-to-event) analysis; Clu, clustering; Local, can run fully on local hardware without cloud processing. ● supported; ◑ partial, through an add-on, or outside the tool’s main workflow (for H2O, survival and clustering are available in H2O-3 as CoxPH and k-means but not in AutoML; for AutoPrognosis 2.0, a graphical demonstrator is generated from code); — not supported. For KoopaML, the graphical web platform described in the original publications is not publicly available; the released code is a configuration-based Python pipeline limited to binary classification. For ML-MEDIC, the publicly released code has no license or documentation.

| Tool | Type / interface | GUI | Clf | Reg | Surv | Clu | Interpretability | Local | Software / link |
|---|---|---|---|---|---|---|---|---|---|
| **QuadML** | *Desktop GUI, no-code (Python)* | ● | ● | ● | ● | ● | SHAP, LIME, permutation, PDP/ICE, SurvSHAP(t), SurvLIME | ● | *(this work)* |
| **WEKA**[227] | *Desktop GUI + API (Java)* | ● | ● | ● | — | ● | Limited | ● | ml.cms.waikato.ac.nz/weka |
| **Auto-WEKA**[228,229] | *AutoML add-on for WEKA (Java)* | ● | ● | ● | — | — | Limited | ● | github.com/automl/autoweka |
| **Orange**[230] | *Visual GUI + Python* | ● | ● | ● | ◑ | ● | Nomograms, feature scoring, SHAP (Explain add-on) | ● | orangedatamining.com |
| **KNIME**[231] | *Visual workflow GUI (Java)* | ● | ● | ● | ◑ | ● | Via XAI nodes | ● | www.knime.com |
| **JASP**[232] | *Desktop GUI, SPSS-like* | ● | ● | ● | ◑ | ● | Feature importance, additive explanations | ● | jasp-stats.org |
| **H2O AutoML**[233] | *Library + Flow GUI* | ● | ● | ● | ◑ | ◑ | SHAP, PDP, ICE, varimp | ● | docs.h2o.ai |
| **FAE**[234] | *Desktop GUI, no-code (Qt)* | ● | ● | — | ◑ | — | Feature weights, SHAP | ● | github.com/salan668/FAE |
| **MLme**[235] | *Web GUI, no-code (Dash)* | ● | ● | — | — | — | Feature-selection ranking | ● | github.com/FunctionalUrology/MLme |
| **QuantImage v2**[236] | *Web GUI / cloud* | ● | ● | — | ● | — | Feature ranking | ◑ | medgift.github.io/quantimage-v2-info |
| **Radiuma**[237] | *Desktop GUI, workflow* | ● | ● | ● | — | ● | Limited (evaluation metrics) | ● | radiuma.com |
| **SIMON**[238] | *Web GUI, no-code (R/Docker)* | ● | ● | ● | — | ◑ | Variable importance | ● | github.com/genular/simon-frontend |
| **Helix 1.0**[239] | *Browser GUI, no-code* | ● | ● | ● | — | — | SHAP, LIME, permutation, rules | ● | github.com/Biomaterials-for-Medical-Devices-AI/Helix |
| **scikit-learn**[117] | *Python library (code)* | — | ● | ● | — | ● | permutation, PDP/ICE | ● | scikit-learn.org |
| **auto-sklearn**[240] | *Python library, AutoML* | — | ● | ● | — | — | Limited | ● | automl.github.io/auto-sklearn |
| **TPOT**[241] | *Python library, AutoML* | — | ● | ● | — | — | Limited | ● | github.com/EpistasisLab/tpot |
| **PyCaret**[242] | *Low-code library (Python)* | — | ● | ● | — | ● | SHAP, PDP, permutation, Morris sensitivity | ● | github.com/pycaret/pycaret |
| **STREAMLINE**[243] | *AutoML pipeline (notebooks / CLI)* | — | ● | ● | — | — | Feature importance | ● | github.com/UrbsLab/STREAMLINE |
| **AutoPrognosis 2.0**[244] | *Python AutoML library + app generator* | ◑ | ● | ● | ● | — | SHAP, LIME, INVASE, symbolic pursuit | ● | github.com/vanderschaarlab/autoprognosis |
| **scikit-survival**[57] | *Python library (code)* | — | — | — | ● | — | Permutation importance (via scikit-learn) | ● | github.com/sebp/scikit-survival |

| Tool | Type / interface | GUI | Clf | Reg | Surv | Clu | Interpretability | Local | Software / link |
|---|---|---|---|---|---|---|---|---|---|
| **mlr3**[245] | *R library (code)* | — | ● | ● | ◑ | ◑ | iml, DALEX, permutation; SurvSHAP(t) via survex | ● | mlr3.mlr-org.com |
| **caret**[246] | *R library (code)* | — | ● | ● | — | — | varImp | ● | rdrr.io/cran/caret |
| **Simplatab**[247] | *Web GUI, AutoML (Docker/Python)* | ● | ● | — | ● | ● | SHAP, permutation importance, Grad-CAM | ● | github.com/dzaridis/simplatab-machine-learning-automator |
| **KoopaML**[248] | *Python pipeline (Luigi), configured via code* | ◑ | ● | — | — | — | Permutation importance | ● | github.com/IA-Cardiologia-husa/KoopaML |
| **ML-MEDIC**[249] | *Web GUI (R/Shiny), cloud-deployed* | ● | ● | ● | ◑ | — | Permutation importance | ◑ | github.com/lmrstevens3/Clinical_Data_in_Shiny |
| **Profiler**[250] | *Web + desktop GUI (Python/Streamlit)* | ● | ● | ● | ◑ | ● | SHAP, LIME; Cox forest plots | ● | github.com/yanisZirem/prism-profiler |
| **OmicsMLMentor**[251] | *Web GUI (R/Shiny)* | ● | ● | ● | — | ● | Variable importance | ● | github.com/pmartR/OmicsMLMentor_ShinyApp |
| **OmicLearn**[252] | *Browser GUI (Python/Streamlit)* | ● | ● | — | — | — | Feature importance, feature-selection scores | ● | github.com/MannLabs/OmicLearn |
| **mljar-supervised**[253] | *Python library, AutoML* | — | ● | ● | — | — | SHAP, permutation importance, tree visualization | ● | github.com/mljar/mljar-supervised |

# References

1. Iglewicz, B. & Hoaglin, D. C. *How to Detect and Handle Outliers*. (ASQC Quality Press, Milwaukee, Wis, 1993).
2. Liu, F. T., Ting, K. M. & Zhou, Z.-H. Isolation Forest. in *2008 Eighth IEEE International Conference on Data Mining* 413–422 (2008). doi:10.1109/ICDM.2008.17.
3. Breunig, M. M., Kriegel, H.-P., Ng, R. T. & Sander, J. LOF: identifying density-based local outliers. in *Proceedings of the 2000 ACM SIGMOD international conference on Management of data* 93–104 (Association for Computing Machinery, New York, NY, USA, 2000). doi:10.1145/342009.335388.
4. Ester, M., Kriegel, H.-P., Sander, J. & Xu, X. A density-based algorithm for discovering clusters in large spatial databases with noise. in *Proceedings of the Second International Conference on Knowledge Discovery and Data Mining* 226–231 (AAAI Press, Portland, Oregon, 1996).
5. Schölkopf, B., Platt, J., Shawe-Taylor, J., Smola, A. & Williamson, R. Estimating the Support of a High-Dimensional Distribution. *Neural Comput.* **13**, 1443–1471 (2001).
6. Pearson, K. *On the General Theory of Skew Correlation and Non-Linear Regression*. (Dulau & Co., London, 1905).
7. Somers, R. H. A New Asymmetric Measure of Association for Ordinal Variables. *Am. Sociol. Rev.* **27**, 799–811 (1962).
8. Troyanskaya, O. *et al.* Missing Value Estimation Methods for DNA Microarrays. *Bioinformatics* **17**, 520–525 (2001).
9. van Buuren, S. & Groothuis-Oudshoorn, C. mice: Multivariate Imputation by Chained Equations in R. *J. Stat. Softw.* **45**, 1–67 (2011).
10. MacKay, D. Bayesian Interpolation. *Neural Comput.* **4**, 415–447 (1992).
11. Stekhoven, D. J. & Bühlmann, P. MissForest—non-parametric missing value imputation for mixed-type data. *Bioinformatics* **28**, 112–118 (2012).
12. Mazumder, R., Hastie, T. & Tibshirani, R. Spectral Regularization Algorithms for Learning Large Incomplete Matrices. *J. Mach. Learn. Res. JMLR* **11**, 2287–2322 (2010).
13. Hastie, T., Mazumder, R., Lee, J. D. & Zadeh, R. Matrix Completion and Low-Rank SVD via Fast Alternating Least Squares. *J. Mach. Learn. Res. JMLR* **16**, 3367–3402 (2015).
14. Yeo, I.-K. & Johnson, R. A. A new family of power transformations to improve normality or symmetry. *Biometrika* **87**, 954–959 (2000).
15. Kraskov, A., Stögbauer, H. & Grassberger, P. Estimating mutual information. *Phys. Rev. E* **69**, 066138 (2004).
16. Ross, B. C. Mutual Information between Discrete and Continuous Data Sets. *PLoS ONE* **9**, e87357 (2014).
17. Guyon, I., Weston, J., Barnhill, S. & Vapnik, V. Gene Selection for Cancer Classification using Support Vector Machines. *Mach. Learn.* **46**, 389–422 (2002).
18. Whitney, A. W. A Direct Method of Nonparametric Measurement Selection. *IEEE Trans. Comput.* **C–20**, 1100–1103 (1971).
19. Marill, T. & Green, D. On the effectiveness of receptors in recognition systems. *IEEE Trans. Inf. Theory* **9**, 11–17 (1963).
20. Tibshirani, R. Regression Shrinkage and Selection Via the Lasso. *J. R. Stat. Soc. Ser. B Methodol.* **58**, 267–288 (1996).
21. Tibshirani, R. The lasso method for variable selection in the Cox model. *Stat. Med.* **16**, 385–395 (1997).
22. Simon, N., Friedman, J., Hastie, T. & Tibshirani, R. Regularization Paths for Cox’s Proportional Hazards Model via Coordinate Descent. *J. Stat. Softw.* **39**, 1–13 (2011).
23. Breiman, L. Random Forests. *Mach. Learn.* **45**, 5–32 (2001).
24. Kursa, M. B. & Rudnicki, W. R. Feature Selection with the Boruta Package. *J. Stat. Softw.* **36**, 1–13 (2010).
25. He, X., Cai, D. & Niyogi, P. Laplacian Score for Feature Selection. in *Advances in Neural Information Processing Systems* (eds Weiss, Y., Schölkopf, B. & Platt, J.) vol. 18 (MIT Press, 2005).

26. Pearson, K. On lines and planes of closest fit to systems of points in space. *Lond. Edinb. Dublin Philos. Mag. J. Sci.* **2**, 559–572 (1901).
27. Hyvärinen, A. Fast and robust fixed-point algorithms for independent component analysis. *IEEE Trans. Neural Netw.* **10**, 626–634 (1999).
28. Schölkopf, B., Smola, A. & Müller, K.-R. Nonlinear Component Analysis as a Kernel Eigenvalue Problem. *Neural Comput.* **10**, 1299–1319 (1998).
29. Fisher, R. A. The Use of Multiple Measurements in Taxonomic Problems. *Ann. Eugen.* **7**, 179–188 (1936).
30. Ward Jr., J. H. Hierarchical Grouping to Optimize an Objective Function. *J. Am. Stat. Assoc.* **58**, 236–244 (1963).
31. Chawla, N., Bowyer, K., Hall, L. & Kegelmeyer, W. SMOTE: Synthetic Minority Over-sampling Technique. *J. Artif. Intell. Res.* **16**, 321–357 (2002).
32. Cox, D. R. The Regression Analysis of Binary Sequences. *J. R. Stat. Soc. Ser. B Methodol.* **20**, 215–232 (1958).
33. Domingos, P. & Pazzani, M. On the Optimality of the Simple Bayesian Classifier under Zero-One Loss. *Mach. Learn.* **29**, 103–130 (1997).
34. Hoerl, A. E. & Kennard, R. W. Ridge Regression: Biased Estimation for Nonorthogonal Problems. *Technometrics* **12**, 55–67 (1970).
35. Zou, H. & Hastie, T. Regularization and Variable Selection Via the Elastic Net. *J. R. Stat. Soc. Ser. B Stat. Methodol.* **67**, 301–320 (2005).
36. Cover, T. & Hart, P. Nearest neighbor pattern classification. *IEEE Trans. Inf. Theory* **13**, 21–27 (1967).
37. Cortes, C. & Vapnik, V. Support-vector networks. *Mach. Learn.* **20**, 273–297 (1995).
38. Drucker, H., Burges, C. J. C., Kaufman, L., Smola, A. & Vapnik, V. Support vector regression machines. in *Proceedings of the 10th International Conference on Neural Information Processing Systems* 155–161 (MIT Press, Cambridge, MA, USA, 1996).
39. Williams, C. K. I. & Seeger, M. Using the Nyström method to speed up kernel machines. in *Proceedings of the 14th International Conference on Neural Information Processing Systems* 661–667 (MIT Press, Cambridge, MA, USA, 2000).
40. Platt, J. C. Probabilities for SV Machines. in *Advances in Large-Margin Classifiers* (eds Smola, A. J., Bartlett, P., Schölkopf, B. & Schuurmans, D.) 61–74 (The MIT Press, 2000). doi:10.7551/mitpress/1113.003.0008.
41. Breiman, L., Friedman, J. H., Olshen, R. A. & Stone, C. J. *Classification and Regression Trees*. (Wadsworth International Group, Belmont, Calif, 1984).
42. Geurts, P., Ernst, D. & Wehenkel, L. Extremely randomized trees. *Mach. Learn.* **63**, 3–42 (2006).
43. Breiman, L. Bagging predictors. *Mach. Learn.* **24**, 123–140 (1996).
44. Freund, Y. & Schapire, R. E. A Decision-Theoretic Generalization of On-Line Learning and an Application to Boosting. *J. Comput. Syst. Sci.* **55**, 119–139 (1997).
45. Drucker, H. Improving Regressors using Boosting Techniques. in *Proceedings of the Fourteenth International Conference on Machine Learning* 107–115 (Morgan Kaufmann Publishers Inc., San Francisco, CA, USA, 1997).
46. Friedman, J. H. Greedy Function Approximation: A Gradient Boosting Machine. *Ann. Stat.* **29**, 1189–1232 (2001).
47. Chen, T. & Guestrin, C. XGBoost: A Scalable Tree Boosting System. in *Proceedings of the 22nd ACM SIGKDD International Conference on Knowledge Discovery and Data Mining* 785–794 (ACM, San Francisco California USA, 2016). doi:10.1145/2939672.2939785.
48. Rumelhart, D. E., Hinton, G. E. & Williams, R. J. Learning representations by back-propagating errors. *Nature* **323**, 533–536 (1986).
49. Kingma, D. & Ba, J. Adam: A Method for Stochastic Optimization. in *International Conference on Learning Representations* (2015). doi:10.48550/ARXIV.1412.6980.
50. Wolpert, D. H. Stacked generalization. *Neural Netw.* **5**, 241–259 (1992).
51. Kaplan, E. L. & Meier, P. Nonparametric Estimation from Incomplete Observations. *J. Am. Stat. Assoc.* **53**, 457–481 (1958).

52. Nelson, W. Theory and Applications of Hazard Plotting for Censored Failure Data. *Technometrics* **14**, 945–966 (1972).
53. Aalen, O. Nonparametric Inference for a Family of Counting Processes. *Ann. Stat.* **6**, 701–726 (1978).
54. Cox, D. R. Regression Models and Life-Tables. *J. R. Stat. Soc. Ser. B Methodol.* **34**, 187–202 (1972).
55. Wei, L. J. The accelerated failure time model: a useful alternative to the Cox regression model in survival analysis. *Stat. Med.* **11**, 1871–1879 (1992).
56. Ishwaran, H., Kogalur, U. B., Blackstone, E. H. & Lauer, M. S. Random survival forests. *Ann. Appl. Stat.* **2**, 841–860 (2008).
57. Pölsterl, S. scikit-survival: A Library for Time-to-Event Analysis Built on Top of scikit-learn. *J. Mach. Learn. Res.* **21**, 1–6 (2020).
58. Hothorn, T., Bühlmann, P., Dudoit, S., Molinaro, A. & Van Der Laan, M. J. Survival ensembles. *Biostatistics* **7**, 355–373 (2006).
59. Pölsterl, S., Navab, N. & Katouzian, A. Fast Training of Support Vector Machines for Survival Analysis. in *Machine Learning and Knowledge Discovery in Databases* (eds Appice, A. et al.) 243–259 (Springer International Publishing, Cham, 2015). doi:10.1007/978-3-319-23525-7_15.
60. Katzman, J. L. *et al.* DeepSurv: personalized treatment recommender system using a Cox proportional hazards deep neural network. *BMC Med. Res. Methodol.* **18**, 24 (2018).
61. Lloyd, S. Least squares quantization in PCM. *IEEE Trans. Inf. Theory* **28**, 129–137 (1982).
62. Arthur, D. & Vassilvitskii, S. k-means++: the advantages of careful seeding. in *Proceedings of the eighteenth annual ACM-SIAM symposium on Discrete algorithms* 1027–1035 (Society for Industrial and Applied Mathematics, USA, 2007).
63. Dempster, A. P., Laird, N. M. & Rubin, D. B. Maximum Likelihood from Incomplete Data Via the EM Algorithm. *J. R. Stat. Soc. Ser. B Methodol.* **39**, 1–22 (1977).
64. Gagolewski, M., Bartoszuk, M. & Cena, A. Genie: A new, fast, and outlier-resistant hierarchical clustering algorithm. *Inf. Sci.* **363**, 8–23 (2016).
65. Zhang, T., Ramakrishnan, R. & Livny, M. BIRCH: an efficient data clustering method for very large databases. in *Proceedings of the 1996 ACM SIGMOD international conference on Management of data - SIGMOD ’96* 103–114 (ACM Press, Montreal, Quebec, Canada, 1996). doi:10.1145/233269.233324.
66. Shi, J. & Malik, J. Normalized cuts and image segmentation. *IEEE Trans. Pattern Anal. Mach. Intell.* **22**, 888–905 (2000).
67. Ng, A., Jordan, M. & Weiss, Y. On Spectral Clustering: Analysis and an algorithm. in *Advances in Neural Information Processing Systems* (eds Dietterich, T., Becker, S. & Ghahramani, Z.) vol. 14 (MIT Press, 2001).
68. Ankerst, M., Breunig, M. M., Kriegel, H.-P. & Sander, J. OPTICS: ordering points to identify the clustering structure. in *Proceedings of the 1999 ACM SIGMOD international conference on Management of data* 49–60 (ACM, Philadelphia Pennsylvania USA, 1999). doi:10.1145/304182.304187.
69. Campello, R. J. G. B., Moulavi, D. & Sander, J. Density-Based Clustering Based on Hierarchical Density Estimates. in *Advances in Knowledge Discovery and Data Mining* (eds Pei, J., Tseng, V. S., Cao, L., Motoda, H. & Xu, G.) 160–172 (Springer, Berlin, Heidelberg, 2013). doi:10.1007/978-3-642-37456-2_14.
70. Bergstra, J. & Bengio, Y. Random search for hyper-parameter optimization. *J. Mach. Learn. Res.* **13**, 281–305 (2012).
71. Hanley, J. A. & McNeil, B. J. The meaning and use of the area under a receiver operating characteristic (ROC) curve. *Radiology* **143**, 29–36 (1982).
72. Hand, D. J. & Till, R. J. A Simple Generalisation of the Area Under the ROC Curve for Multiple Class Classification Problems. *Mach. Learn.* **45**, 171–186 (2001).
73. Brodersen, K. H., Ong, C. S., Stephan, K. E. & Buhmann, J. M. The Balanced Accuracy and Its Posterior Distribution. in *2010 20th International Conference on Pattern Recognition* 3121–3124 (IEEE, Istanbul, Turkey, 2010). doi:10.1109/ICPR.2010.764.

74. Matthews, B. W. Comparison of the predicted and observed secondary structure of T4 phage lysozyme. *Biochim. Biophys. Acta BBA-Protein Struct.* **405**, 442–451 (1975).
75. Cohen, J. A coefficient of agreement for nominal scales. *Educ. Psychol. Meas.* **20**, 37–46 (1960).
76. Brier, G. W. Verification of forecasts expressed in terms of probability. *Mon. Weather Rev.* **78**, 1–3 (1950).
77. Pakdaman Naeini, M., Cooper, G. & Hauskrecht, M. Obtaining Well Calibrated Probabilities Using Bayesian Binning. *Proc. AAAI Conf. Artif. Intell.* **29**, (2015).
78. Wilson, E. B. Probable Inference, the Law of Succession, and Statistical Inference. *J. Am. Stat. Assoc.* **22**, 209–212 (1927).
79. Youden, W. J. Index for rating diagnostic tests. *Cancer* **3**, 32–35 (1950).
80. Vickers, A. J. & Elkin, E. B. Decision Curve Analysis: A Novel Method for Evaluating Prediction Models. *Med. Decis. Making* **26**, 565–574 (2006).
81. Lin, L. I.-K. A Concordance Correlation Coefficient to Evaluate Reproducibility. *Biometrics* **45**, 255–268 (1989).
82. D’Agostino, R. & Pearson, E. S. Tests for Departure from Normality. Empirical Results for the Distributions of b 2 and √b 1. *Biometrika* **60**, 613 (1973).
83. Harrell, F. E., Califf, R. M., Pryor, D. B., Lee, K. L. & Rosati, R. A. Evaluating the yield of medical tests. *JAMA* **247**, 2543–2546 (1982).
84. Uno, H., Cai, T., Pencina, M. J., D’Agostino, R. B. & Wei, L. J. On the C-statistics for evaluating overall adequacy of risk prediction procedures with censored survival data. *Stat. Med.* **30**, 1105–1117 (2011).
85. Uno, H., Cai, T., Tian, L. & Wei, L. J. Evaluating Prediction Rules for t-Year Survivors With Censored Regression Models. *J. Am. Stat. Assoc.* **102**, 527–537 (2007).
86. Hung, H. & Chiang, C.-T. Estimation methods for time-dependent AUC models with survival data. *Can. J. Stat.* **38**, 8–26 (2010).
87. Graf, E., Schmoor, C., Sauerbrei, W. & Schumacher, M. Assessment and comparison of prognostic classification schemes for survival data. *Stat. Med.* **18**, 2529–2545 (1999).
88. Crowson, C. S., Atkinson, E. J. & Therneau, T. M. Assessing calibration of prognostic risk scores. *Stat. Methods Med. Res.* **25**, 1692–1706 (2016).
89. Austin, P. C., Harrell Jr, F. E. & van Klaveren, D. Graphical calibration curves and the integrated calibration index (ICI) for survival models. *Stat. Med.* **39**, 2714–2742 (2020).
90. Akaike, H. A new look at the statistical model identification. *IEEE Trans. Autom. Control* **19**, 716–723 (1974).
91. Schwarz, G. Estimating the Dimension of a Model. *Ann. Stat.* **6**, 461–464 (1978).
92. Schoenfeld, D. Partial residuals for the proportional hazards regression model. *Biometrika* **69**, 239–241 (1982).
93. Grambsch, P. M. & Therneau, T. M. Proportional hazards tests and diagnostics based on weighted residuals. *Biometrika* **81**, 515–526 (1994).
94. Mantel, N. Evaluation of survival data and two new rank order statistics arising in its consideration. *Cancer Chemother Rep* **50**, 163–170 (1966).
95. Gehan, E. A. A generalized Wilcoxon test for comparing arbitrarily singly-censored samples. *Biometrika* **52**, 203–224 (1965).
96. Tarone, R. E. & Ware, J. On distribution-free tests for equality of survival distributions. *Biometrika* **64**, 156–160 (1977).
97. Rousseeuw, P. J. Silhouettes: A graphical aid to the interpretation and validation of cluster analysis. *J. Comput. Appl. Math.* **20**, 53–65 (1987).
98. Caliński, T. & Harabasz, J. A dendrite method for cluster analysis. *Commun. Stat.* **3**, 1–27 (1974).
99. Davies, D. L. & Bouldin, D. W. A Cluster Separation Measure. *IEEE Trans. Pattern Anal. Mach. Intell.* **PAMI-1**, 224–227 (1979).
100. Dunn, J. C. Well-Separated Clusters and Optimal Fuzzy Partitions. *J. Cybern.* **4**, 95–104 (1974).
101. Moulavi, D., Jaskowiak, P. A., Campello, R. J. G. B., Zimek, A. & Sander, J. Density-Based Clustering Validation. in *Proceedings of the 2014 SIAM International Conference on Data*

*Mining* 839–847 (Society for Industrial and Applied Mathematics, 2014). doi:10.1137/1.9781611973440.96.

102. Beer, A. *et al.* Internal Evaluation of Density-Based Clusterings with Noise. in *International Conference on Learning Representations* (2026).

103. Hubert, L. & Arabie, P. Comparing partitions. *J. Classif.* **2**, 193–218 (1985).

104. Strehl, A. & Ghosh, J. Cluster ensembles --- a knowledge reuse framework for combining multiple partitions. *J. Mach. Learn. Res.* **3**, 583–617 (2002).

105. Fowlkes, E. B. & Mallows, C. L. A Method for Comparing Two Hierarchical Clusterings. *J. Am. Stat. Assoc.* **78**, 553–569 (1983).

106. Efron, B. Bootstrap Methods: Another Look at the Jackknife. *Ann. Stat.* **7**, 1–26 (1979).

107. Lundberg, S. M. & Lee, S.-I. A unified approach to interpreting model predictions. in *Proceedings of the 31st International Conference on Neural Information Processing Systems* 4768–4777 (Curran Associates Inc., Red Hook, NY, USA, 2017).

108. Ribeiro, M. T., Singh, S. & Guestrin, C. ‘Why Should I Trust You?’: Explaining the Predictions of Any Classifier. in *Proceedings of the 22nd ACM SIGKDD International Conference on Knowledge Discovery and Data Mining* 1135–1144 (ACM, San Francisco California USA, 2016). doi:10.1145/2939672.2939778.

109. Goldstein, A., Kapelner, A., Bleich, J. & Pitkin, E. Peeking Inside the Black Box: Visualizing Statistical Learning With Plots of Individual Conditional Expectation. *J. Comput. Graph. Stat.* **24**, 44–65 (2015).

110. Krzyziński, M., Spytek, M., Baniecki, H. & Biecek, P. SurvSHAP(t): Time-dependent explanations of machine learning survival models. *Knowl.-Based Syst.* **262**, 110234 (2023).

111. Kovalev, M. S., Utkin, L. V. & Kasimov, E. M. SurvLIME: A method for explaining machine learning survival models. *Knowl.-Based Syst.* **203**, 106164 (2020).

112. van der Maaten, L. & Hinton, G. Visualizing Data using t-SNE. *J. Mach. Learn. Res.* **9**, 2579–2605 (2008).

113. McInnes, L., Healy, J. & Melville, J. UMAP: Uniform Manifold Approximation and Projection for Dimension Reduction. Preprint at https://doi.org/10.48550/arXiv.1802.03426 (2020).

114. Cleveland, W. S. Robust Locally Weighted Regression and Smoothing Scatterplots. *J. Am. Stat. Assoc.* **74**, 829–836 (1979).

115. Benjamini, Y. & Hochberg, Y. Controlling the False Discovery Rate: A Practical and Powerful Approach to Multiple Testing. *J. R. Stat. Soc. Ser. B Methodol.* **57**, 289–300 (1995).

116. McInnes, L., Healy, J. & Astels, S. hdbscan: Hierarchical density based clustering. *J Open Source Softw* **2**, 205 (2017).

117. Pedregosa, F. *et al.* Scikit-learn: Machine Learning in Python. *J. Mach. Learn. Res.* **12**, (2012).

118. Davidson-Pilon, C. lifelines: survival analysis in Python. *J. Open Source Softw.* **4**, 1317 (2019).

119. Kvamme, H., Borgan, Ø. & Scheel, I. Time-to-Event Prediction with Neural Networks and Cox Regression. *J. Mach. Learn. Res.* **20**, 1–30 (2019).

120. Gagolewski, M. genieclust: Fast and robust hierarchical clustering. *SoftwareX* **15**, 100722 (2021).

121. Harris, C. R. *et al.* Array programming with NumPy. *Nature* **585**, 357–362 (2020).

122. McKinney, W. Data Structures for Statistical Computing in Python. in *Proc. 9th Python in Science Conference* 56–61 (Austin, Texas, 2010). doi:10.25080/Majora-92bf1922-00a.

123. Virtanen, P. *et al.* SciPy 1.0: fundamental algorithms for scientific computing in Python. *Nat. Methods* **17**, 261–272 (2020).

124. Lemaître, G., Nogueira, F. & Aridas, C. K. Imbalanced-learn: A Python Toolbox to Tackle the Curse of Imbalanced Datasets in Machine Learning. *J. Mach. Learn. Res.* **18**, 1–5 (2017).

125. McInnes, L., Healy, J., Saul, N. & Großberger, L. UMAP: Uniform Manifold Approximation and Projection. *J. Open Source Softw.* **3**, 861 (2018).

126. Paszke, A. *et al.* PyTorch: An Imperative Style, High-Performance Deep Learning Library. in *Advances in Neural Information Processing Systems* (eds Wallach, H. et al.) vol. 32 (Curran Associates, Inc., 2019).
127. Hunter, J. D. Matplotlib: A 2D Graphics Environment. *Comput. Sci. Eng.* **9**, 90–95 (2007).
128. Waskom, M. L. seaborn: statistical data visualization. *J. Open Source Softw.* **6**, 3021 (2021).
129. Seabold, S. & Perktold, J. Statsmodels: Econometric and Statistical Modeling with Python. in *Proc. 9th Python in Science Conference* 92–96 (Austin, Texas, 2010). doi:10.25080/Majora-92bf1922-011.
130. Kelly, M., Longjohn, R. & Nottingham, K. The UCI Machine Learning Repository.
131. Vanschoren, J., Van Rijn, J. N., Bischl, B. & Torgo, L. OpenML: networked science in machine learning. *ACM SIGKDD Explor. Newsl.* **15**, 49–60 (2014).
132. Strack, B. *et al.* Impact of HbA1c Measurement on Hospital Readmission Rates: Analysis of 70,000 Clinical Database Patient Records. *BioMed Res. Int.* **2014**, 781670 (2014).
133. Fischer, S. F., Harutyunyan, L., Feurer, M. & Bischl, B. OpenML-CTR23 – A curated tabular regression benchmarking suite. in *AutoML Conference 2023 (Workshop)* (2023).
134. Johnson, R. W. Fitting Percentage of Body Fat to Simple Body Measurements. *J. Stat. Educ.* **4**, (1996).
135. Drysdale, E. SurvSet: An open-source time-to-event dataset repository. Preprint at https://doi.org/10.48550/arXiv.2203.03094 (2022).
136. Scheike, T. H. & Zhang, M.-J. Analyzing Competing Risk Data Using the R timereg Package. *J. Stat. Softw.* **38**, 1–15 (2011).
137. Therneau, T. M. *A Package for Survival Analysis in R*. (2026).
138. Arel-Bundock, V. *Rdatasets: A Collection of Datasets Originally Distributed in Various R Packages*. (2026).
139. Hosmer, D. W., Lemeshow, S. & May, S. *Applied Survival Analysis: Regression Modeling of Time-to-Event Data*. (Wiley, 2008). doi:10.1002/9780470258019.
140. Kvamme, H. & Borgan, Ø. Continuous and discrete-time survival prediction with neural networks. *Lifetime Data Anal.* **27**, 710–736 (2021).
141. Lenz, G. *et al.* Stromal Gene Signatures in Large-B-Cell Lymphomas. *N. Engl. J. Med.* **359**, 2313–2323 (2008).
142. Gagolewski, M. A framework for benchmarking clustering algorithms. *SoftwareX* **20**, 101270 (2022).
143. Gagolewski, M. A Benchmark Suite for Clustering Algorithms. Zenodo https://doi.org/10.5281/ZENODO.7088171 (2022).
144. Street, W. N., Wolberg, W. H. & Mangasarian, O. L. Nuclear feature extraction for breast tumor diagnosis. in (eds Acharya, R. S. & Goldgof, D. B.) 861–870 (San Jose, CA, 1993). doi:10.1117/12.148698.
145. Detrano, R. *et al.* International application of a new probability algorithm for the diagnosis of coronary artery disease. *Am. J. Cardiol.* **64**, 304–310 (1989).
146. Smith, J. W., Everhart, J. E., Dickson, W. C., Knowler, W. C. & Johannes, R. S. Using the ADAP Learning Algorithm to Forecast the Onset of Diabetes Mellitus. *Proc. Annu. Symp. Comput. Appl. Med. Care* 261–265 (1988).
147. Rubini, L., Soundarapandian, P. & Eswaran, P. Chronic Kidney Disease. UCI Machine Learning Repository https://doi.org/10.24432/C5G020 (2015).
148. Venkata Ramana, B., Babu, M. S. P. & Venkateswarlu, N. B. A Critical Study of Selected Classification Algorithms for Liver Disease Diagnosis. *Int. J. Database Manag. Syst.* **3**, 101–114 (2011).
149. Diaconis, P. & Efron, B. Computer-Intensive Methods in Statistics. *Sci. Am.* **248**, 116–131 (1983).
150. Ayres-de-Campos, D., Bernardes, J., Garrido, A., Marques-de-Sá, J. & Pereira-Leite, L. SisPorto 2.0: A Program for Automated Analysis of Cardiotocograms. *J. Matern. Fetal Med.* **9**, 311–318 (2000).
151. Güvenir, H. A., Demiröz, G. & İlter, N. Learning differential diagnosis of erythemato-squamous diseases using voting feature intervals. *Artif. Intell. Med.* **13**, 147–165 (1998).

152. Quinlan, R. Thyroid Disease. UCI Machine Learning Repository https://doi.org/10.24432/C5D010 (1986).
153. Antal, B. & Hajdu, A. An ensemble-based system for automatic screening of diabetic retinopathy. *Knowl.-Based Syst.* **60**, 20–27 (2014).
154. Barreto, G. & Neto, A. Vertebral Column. UCI Machine Learning Repository https://doi.org/10.24432/C5K89B (2005).
155. Guvenir, H. A., Acar, B., Demiroz, G. & Cekin, A. A supervised machine learning algorithm for arrhythmia analysis. in *Computers in Cardiology 1997* 433–436 (1997). doi:10.1109/CIC.1997.647926.
156. Fernandes, K., Cardoso, J. S. & Fernandes, J. Transfer Learning with Partial Observability Applied to Cervical Cancer Screening. in *Pattern Recognition and Image Analysis* (eds Alexandre, L. A., Salvador Sánchez, J. & Rodrigues, J. M. F.) vol. 10255 243–250 (Springer International Publishing, Cham, 2017).
157. Ahmed, M., Kashem, M. A., Rahman, M. & Khatun, S. Review and Analysis of Risk Factor of Maternal Health in Remote Area Using the Internet of Things (IoT). in *InECCE2019* (eds Kasruddin Nasir, A. N. et al.) vol. 632 357–365 (Springer Singapore, Singapore, 2020).
158. Michalski, R. S., Mozetic, I., Hong, J. & Lavrac, N. The multi-purpose incremental learning system AQ15 and its testing application to three medical domains. in *Proceedings of the Fifth AAAI National Conference on Artificial Intelligence* 1041–1045 (AAAI Press, Philadelphia, Pennsylvania, 1986).
159. Hoffmann, G., Bietenbeck, A., Lichtinghagen, R. & Klawonn, F. Using machine learning techniques to generate laboratory diagnostic pathways—a case study. *J. Lab. Precis. Med.* **3**, (2018).
160. Zięba, M., Tomczak, J. M., Lubicz, M. & Świątek, J. Boosted SVM for extracting rules from imbalanced data in application to prediction of the post-operative life expectancy in the lung cancer patients. *Appl. Soft Comput.* **14**, 99–108 (2014).
161. Kohavi, R. Scaling up the accuracy of Naive-Bayes classifiers: a decision-tree hybrid. in *Proceedings of the Second International Conference on Knowledge Discovery and Data Mining* 202–207 (AAAI Press, Portland, Oregon, 1996).
162. Hofmann, H. Statlog (German Credit Data). UCI Machine Learning Repository https://doi.org/10.24432/C5NC77 (1994).
163. Moro, S., Cortez, P. & Rita, P. A data-driven approach to predict the success of bank telemarketing. *Decis. Support Syst.* **62**, 22–31 (2014).
164. Hopkins, M., Reeber, E., Forman, G. & Suermondt, J. Spambase. UCI Machine Learning Repository https://doi.org/10.24432/C53G6X (1999).
165. Golovenkin, S. E. *et al.* Trajectories, bifurcations, and pseudo-time in large clinical datasets: applications to myocardial infarction and diabetes data. *GigaScience* **9**, giaa128 (2020).
166. Tasci, E., Zhuge, Y., Kaur, H., Camphausen, K. & Krauze, A. V. Hierarchical Voting-Based Feature Selection and Ensemble Learning Model Scheme for Glioma Grading with Clinical and Molecular Characteristics. *Int. J. Mol. Sci.* **23**, 14155 (2022).
167. Marcinkevičs, R. *et al.* Interpretable and intervenable ultrasonography-based machine learning models for pediatric appendicitis. *Med. Image Anal.* **91**, 103042 (2024).
168. Efron, B., Hastie, T., Johnstone, I. & Tibshirani, R. Least angle regression. *Ann. Stat.* **32**, 407–499 (2004).
169. Tsanas, A., Little, M. A., McSharry, P. E. & Ramig, L. O. Accurate Telemonitoring of Parkinson’s Disease Progression by Noninvasive Speech Tests. *IEEE Trans. Biomed. Eng.* **57**, 884–893 (2010).
170. Penrose, K. W., Nelson, A. G. & Fisher, A. G. Generalized Body Composition Prediction Equation for Men Using Simple Measurement Techniques. *Med. Sci. Sports Exerc.* **17**, 189 (1985).
171. Pace, R. K. & Barry, R. Sparse spatial autoregressions. *Stat. Probab. Lett.* **33**, 291–297 (1997).
172. Hamidieh, K. A data-driven statistical model for predicting the critical temperature of a superconductor. *Comput. Mater. Sci.* **154**, 346–354 (2018).

173. Rana, P. Physicochemical Properties of Protein Tertiary Structure. UCI Machine Learning Repository https://doi.org/10.24432/C5QW3H (2013).
174. Yeh, I.-C. Modeling of strength of high-performance concrete using artificial neural networks. *Cem. Concr. Res.* **28**, 1797–1808 (1998).
175. Cortez, P., Cerdeira, A., Almeida, F., Matos, T. & Reis, J. Modeling wine preferences by data mining from physicochemical properties. *Decis. Support Syst.* **47**, 547–553 (2009).
176. Moneyball (OpenML Dataset ID 41021). https://www.openml.org/d/41021 (2018).
177. Ordoni, E., Bach, J. & Fleck, A.-K. Analyzing and Predicting Verification of Data-Aware Process Models–A Case Study With Spectrum Auctions. *IEEE Access* **10**, 31699–31713 (2022).
178. Cortez, P. & Morais, A. A data mining approach to predict forest fires using meteorological data. *New Trends Artif. Intell. Proc. 13th EPIA* 512–523 (2007).
179. Zhou, F., Claire, Q. & King, R. D. Predicting the Geographical Origin of Music. in *2014 IEEE International Conference on Data Mining* 1115–1120 (IEEE, Shenzhen, China, 2014). doi:10.1109/ICDM.2014.73.
180. Nash, W. J., Sellers, T. L., Talbot, S. R., Cawthorn, A. J. & Ford, W. B. *The Population Biology of Abalone (Haliotis Species) in Tasmania. I. Blacklip Abalone (H. Rubra) from the North Coast and Islands of Bass Strait*. (1994).
181. Arzamasov, V., Bohm, K. & Jochem, P. Towards Concise Models of Grid Stability. in *2018 IEEE International Conference on Communications, Control, and Computing Technologies for Smart Grids (SmartGridComm)* 1–6 (IEEE, Aalborg, 2018). doi:10.1109/SmartGridComm.2018.8587498.
182. Deneke, T., Haile, H., Lafond, S. & Lilius, J. Video transcoding time prediction for proactive load balancing. in *2014 IEEE International Conference on Multimedia and Expo (ICME)* 1–6 (IEEE, Chengdu, China, 2014). doi:10.1109/ICME.2014.6890256.
183. Neshat, M., Wagner, M. & Alexander, B. Wave Energy Converters. UCI Machine Learning Repository https://doi.org/10.24432/C5831S (2018).
184. Vijayakumar, S. & Schaal, S. Locally weighted projection regression: An o (n) algorithm for incremental real time learning in high dimensional space. in *Proceedings of the seventeenth international conference on machine learning (ICML 2000)* vol. 1 288–293 (Stanford, CA, 2000).
185. Corke, P. I. A robotics toolbox for MATLAB. *IEEE Robot. Autom. Mag.* **3**, 24–32 (1996).
186. Biblarz, T. J. & Raftery, A. E. The Effects of Family Disruption on Social Mobility. *Am. Sociol. Rev.* **58**, 97–109 (1993).
187. kings_county (OpenML Dataset ID 44989). https://www.openml.org/d/44989 (2023).
188. Peeters, S., Melnikov, V. & Hüllermeier, E. Performance Prediction for Hardware-Software Configurations: A Case Study for Video Games. in *Advances in Intelligent Data Analysis XIX* (eds Abreu, P. H., Rodrigues, P. P., Fernández, A. & Gama, J.) vol. 12695 222–234 (Springer International Publishing, Cham, 2021).
189. Olson, C. A. A comparison of parametric and semiparametric estimates of the effect of spousal health insurance coverage on weekly hours worked by wives. *J. Appl. Econom.* **13**, 543–565 (1998).
190. Kuiper, S. Introduction to Multiple Regression: How Much Is Your Car Worth? *J. Stat. Educ.* **16**, (2008).
191. fifa (OpenML Dataset ID 45012). https://www.openml.org/d/45012 (2023).
192. Pace, R. K. & Barry, R. Quick Computation of Spatial Autoregressive Estimators. *Geogr. Anal.* **29**, 232–247 (1997).
193. Knaus, W. A. *et al.* The SUPPORT Prognostic Model: Objective Estimates of Survival for Seriously Ill Hospitalized Adults. *Ann. Intern. Med.* **122**, 191–203 (1995).
194. Curtis, C. *et al.* The genomic and transcriptomic architecture of 2,000 breast tumours reveals novel subgroups. *Nature* **486**, 346–352 (2012).
195. Schumacher, M. *et al.* Randomized 2 x 2 trial evaluating hormonal treatment and the duration of chemotherapy in node-positive breast cancer patients. German Breast Cancer Study Group. *J. Clin. Oncol.* **12**, 2086–2093 (1994).

196. Dispenzieri, A. *et al.* Use of Nonclonal Serum Immunoglobulin Free Light Chains to Predict Overall Survival in the General Population. *Mayo Clin. Proc.* **87**, 517–523 (2012).
197. Breslow, N. E. & Chatterjee, N. Design and analysis of two-phase studies with binary outcome applied to Wilms tumour prognosis. *J. R. Stat. Soc. Ser. C Appl. Stat.* **48**, 457–468 (1999).
198. Kalbfleisch, J. D. & Prentice, R. L. *The Statistical Analysis of Failure Time Data*. (Wiley, New York, 1980).
199. Fleming, T. R. & Harrington, D. P. *Counting Processes and Survival Analysis*. (Wiley, New York, 1991). doi:10.1002/9781118150672.
200. Jørgensen, H. S., Nakayama, H., Reith, J., Raaschou, H. O. & Olsen, T. S. Acute Stroke With Atrial Fibrillation. *Stroke* **27**, 1765–1769 (1996).
201. Loprinzi, C. L. *et al.* Prospective evaluation of prognostic variables from patient-completed questionnaires. North Central Cancer Treatment Group. *J. Clin. Oncol.* **12**, 601–607 (1994).
202. Moertel, C. G. *et al.* Levamisole and fluorouracil for adjuvant therapy of resected colon carcinoma. *N. Engl. J. Med.* **322**, 352–358 (1990).
203. Kyle, R. A. “Benign” Monoclonal Gammopathy—After 20 to 35 Years of Follow-Up. *Mayo Clin. Proc.* **68**, 26–36 (1993).
204. Byar, D. P. & Green, S. B. The choice of treatment for cancer patients based on covariate information. *Bull. Cancer (Paris)* **67**, 477–490 (1980).
205. Dupont, W. D. *Statistical Modeling for Biomedical Researchers: A Simple Introduction to the Analysis of Complex Data*. (Cambridge University Press, 2009). doi:10.1017/CBO9780511575884.
206. Connors, A. F. *et al.* The effectiveness of right heart catheterization in the initial care of critically ill patients. *JAMA* **276**, 889–897 (1996).
207. Venables, W. N. & Ripley, B. D. *Modern Applied Statistics with S*. (Springer New York, New York, NY, 2002). doi:10.1007/978-0-387-21706-2.
208. O’Shea, M., Savitz, D. A., Hage, M. L. & Feinstein, K. A. Prenatal events and the risk of subependymal/intraventricular haemorrhage in very low birthweight neonates. *Paediatr. Perinat. Epidemiol.* **6**, 352–362 (1992).
209. Hammer, S. M. *et al.* A Controlled Trial of Two Nucleoside Analogues plus Indinavir in Persons with Human Immunodeficiency Virus Infection and CD4 Cell Counts of 200 per Cubic Millimeter or Less. *N. Engl. J. Med.* **337**, 725–733 (1997).
210. Sá Carvalho, M., Henderson, R., Shimakura, S. & Sousa, I. P. S. C. Survival of hemodialysis patients: modeling differences in risk of dialysis centers. *Int. J. Qual. Health Care* **15**, 189–196 (2003).
211. Jensen, G. V. H. *et al.* Does in-hospital ventricular fibrillation affect prognosis after myocardial infarction? *Eur. Heart J.* **18**, 919–924 (1997).
212. Henderson, R., Shimakura, S. & Gorst, D. Modeling Spatial Variation in Leukemia Survival Data. *J. Am. Stat. Assoc.* **97**, 965–972 (2002).
213. Ahmad, T., Munir, A., Bhatti, S. H., Aftab, M. & Raza, M. A. Survival analysis of heart failure patients: A case study. *PLOS ONE* **12**, e0181001 (2017).
214. Rosenwald, A. *et al.* The Use of Molecular Profiling to Predict Survival after Chemotherapy for Diffuse Large-B-Cell Lymphoma. *N. Engl. J. Med.* **346**, 1937–1947 (2002).
215. Karkkainen, I. & Franti, P. Dynamic local search for clustering with unknown number of clusters. in *Object recognition supported by user interaction for service robots* vol. 2 240–243 (IEEE Comput. Soc, Quebec City, Que., Canada, 2002).
216. Gionis, A., Mannila, H. & Tsaparas, P. Clustering aggregation. *ACM Trans. Knowl. Discov. Data TKDD* **1**, 4-es (2007).
217. Zahn, C. T. Graph-Theoretical Methods for Detecting and Describing Gestalt Clusters. *IEEE Trans. Comput.* **C–20**, 68–86 (1971).
218. Veenman, C. J., Reinders, M. J. T. & Backer, E. A maximum variance cluster algorithm. *IEEE Trans. Pattern Anal. Mach. Intell.* **24**, 1273–1280 (2002).
219. Fu, L. & Medico, E. FLAME, a novel fuzzy clustering method for the analysis of DNA microarray data. *BMC Bioinformatics* **8**, 3 (2007).

220. Jain, A. K. & Law, M. H. C. Data Clustering: A User’s Dilemma. in *Pattern Recognition and Machine Intelligence* (eds Pal, S. K., Bandyopadhyay, S. & Biswas, S.) vol. 3776 1–10 (Springer Berlin Heidelberg, Berlin, Heidelberg, 2005).
221. Chang, H. & Yeung, D.-Y. Robust path-based spectral clustering. *Pattern Recognit.* **41**, 191–203 (2008).
222. Fränti, P. & Virmajoki, O. Iterative shrinking method for clustering problems. *Pattern Recognit.* **39**, 761–775 (2006).
223. Rezaei, M. & Fränti, P. Set Matching Measures for External Cluster Validity. *IEEE Trans. Knowl. Data Eng.* **28**, 2173–2186 (2016).
224. Fränti, P., Mariescu-Istodor, R. & Zhong, C. XNN Graph. in *Structural, Syntactic, and Statistical Pattern Recognition* (eds Robles-Kelly, A., Loog, M., Biggio, B., Escolano, F. & Wilson, R.) vol. 10029 207–217 (Springer International Publishing, Cham, 2016).
225. Aeberhard, S., Coomans, D. & de Vel, O. Comparative analysis of statistical pattern recognition methods in high dimensional settings. *Pattern Recognit.* **27**, 1065–1077 (1994).
226. Statlog (Image Segmentation). UCI Machine Learning Repository https://doi.org/10.24432/C5P01G (1990).
227. Hall, M. *et al.* The WEKA data mining software: an update. *ACM SIGKDD Explor. Newsl.* **11**, 10–18 (2009).
228. Thornton, C., Hutter, F., Hoos, H. H. & Leyton-Brown, K. Auto-WEKA: combined selection and hyperparameter optimization of classification algorithms. in *Proceedings of the 19th ACM SIGKDD international conference on Knowledge discovery and data mining* 847–855 (ACM, Chicago Illinois USA, 2013). doi:10.1145/2487575.2487629.
229. Kotthoff, L., Thornton, C., Hoos, H. H., Hutter, F. & Leyton-Brown, K. Auto-WEKA 2.0: Automatic model selection and hyperparameter optimization in WEKA. *J. Mach. Learn. Res.* **18**, 1–5 (2017).
230. Demšar, J. *et al.* Orange: data mining toolbox in Python. *J. Mach. Learn. Res.* **14**, 2349–2353 (2013).
231. Berthold, M. R. *et al.* KNIME - the Konstanz information miner: version 2.0 and beyond. *ACM SIGKDD Explor. Newsl.* **11**, 26–31 (2009).
232. Love, J. *et al.* **JASP** : Graphical Statistical Software for Common Statistical Designs. *J. Stat. Softw.* **88**, (2019).
233. LeDell, E. & Poirier, S. H2O AutoML: Scalable Automatic Machine Learning. in *7th ICML Workshop on Automated Machine Learning (AutoML)* (2020).
234. Song, Y. *et al.* FeAture Explorer (FAE): A tool for developing and comparing radiomics models. *PLOS ONE* **15**, e0237587 (2020).
235. Akshay, A. *et al.* Machine Learning Made Easy (MLme): a comprehensive toolkit for machine learning–driven data analysis. *GigaScience* **13**, giad111 (2024).
236. Abler, D. *et al.* QuantImage v2: a comprehensive and integrated physician-centered cloud platform for radiomics and machine learning research. *Eur. Radiol. Exp.* **7**, 16 (2023).
237. Salmanpour, M., Oveisi, M., Shiri, I. & Rahmim, A. Radiuma: A Unified Zero-Code Executable Graphical Workflow Generator for Reproducible and Shareable Medical Image Analysis and Machine Learning. Preprint at https://doi.org/10.48550/ARXIV.2605.24201 (2026).
238. Tomic, A. *et al.* SIMON: Open-Source Knowledge Discovery Platform. *Patterns* **2**, 100178 (2021).
239. Aguilar-Bejarano, E. *et al.* Helix 1.0: An open-source framework for reproducible and interpretable machine learning on tabular scientific data. *Patterns* **7**, 101536 (2026).
240. Feurer, M. *et al.* Efficient and robust automated machine learning. *Adv. Neural Inf. Process. Syst.* **28**, (2015).
241. Olson, R. S., Bartley, N., Urbanowicz, R. J. & Moore, J. H. Evaluation of a Tree-based Pipeline Optimization Tool for Automating Data Science. in *Proceedings of the Genetic and Evolutionary Computation Conference 2016* 485–492 (ACM, Denver Colorado USA, 2016). doi:10.1145/2908812.2908918.
242. Ali, M. PyCaret: An open source, low-code machine learning library in Python. *PyCaret Version* **2**, 514 (2020).

243. Urbanowicz, R., Zhang, R., Cui, Y. & Suri, P. STREAMLINE: A Simple, Transparent, End-To-End Automated Machine Learning Pipeline Facilitating Data Analysis and Algorithm Comparison. in *Genetic Programming Theory and Practice XIX* (eds Trujillo, L., Winkler, S. M., Silva, S. & Banzhaf, W.) 201–231 (Springer Nature Singapore, Singapore, 2023). doi:10.1007/978-981-19-8460-0_9.
244. Imrie, F., Cebere, B., McKinney, E. F. & Van Der Schaar, M. AutoPrognosis 2.0: Democratizing diagnostic and prognostic modeling in healthcare with automated machine learning. *PLOS Digit. Health* **2**, e0000276 (2023).
245. Lang, M. *et al.* mlr3: A modern object-oriented machine learning framework in R. *J. Open Source Softw.* **4**, 1903 (2019).
246. Kuhn, M. Building Predictive Models in *R* Using the **caret** Package. *J. Stat. Softw.* **28**, (2008).
247. Zaridis, D. I. *et al.* Simplatab: An Automated Machine Learning Framework for Radiomics-Based Bi-Parametric MRI Detection of Clinically Significant Prostate Cancer. *Bioengineering* **12**, 242 (2025).
248. García Peñalvo, F. J. *et al.* KoopaML: A Graphical Platform for Building Machine Learning Pipelines Adapted to Health Professionals. *Int. J. Interact. Multimed. Artif. Intell.* **8**, 112–119 (2024).
249. Stevens, L. *et al.* ML-MEDIC: A Preliminary Study of an Interactive Visual Analysis Tool Facilitating Clinical Applications of Machine Learning for Precision Medicine. *Appl. Sci.* **10**, 3309 (2020).
250. Zirem, Y., Ledoux, L., Fournier, I. & Salzet, M. Profiler: an open web platform for multi-omics analysis. *Bioinformatics* **42**, btaf644 (2026).
251. Degnan, D. J. *et al.* OmicsMLMentor: A Web Application for Guided Machine Learning Analysis of Omics Data. *J. Proteome Res.* **25**, 3168–3177 (2026).
252. Torun, F. M. *et al.* Transparent Exploration of Machine Learning for Biomarker Discovery from Proteomics and Omics Data. *J. Proteome Res.* **22**, 359–367 (2023).
253. Płońska, A. & Płoński, P. MLJAR AutoML: Transparent and Fairness-Aware AutoML for Tabular Data with Automatic Documentation. in *Proceedings of the Fifth International Conference on Automated Machine Learning (AutoML 2026)* (2026).